\documentclass[10pt]{article}
\usepackage[T1]{fontenc}
\usepackage[utf8]{inputenc}
\usepackage[letterpaper,textwidth=6.75in,textheight=9in]{geometry}
\usepackage{times}
\usepackage{microtype}
\usepackage{xcolor}
\usepackage{float}
\usepackage[font=small]{caption}
\usepackage[authoryear,round]{natbib}
\usepackage{amsmath,amssymb,amsthm,mathtools}
\usepackage{booktabs}
\usepackage{graphicx}
\usepackage{xcolor}
\usepackage{hyperref}
\usepackage{algorithm}
\usepackage{algorithmic}
\usepackage{cleveref}
\usepackage{enumitem}
\usepackage{float}
\usepackage{tcolorbox}
\tcbuselibrary{breakable}
\definecolor{takefill}{HTML}{F1F7FC}\definecolor{takeline}{HTML}{7FB2DD}\definecolor{taketitle}{HTML}{DDEBF7}
\newtcolorbox{takeaway}{colback=white,colframe=black,boxrule=0.5pt,arc=0pt,
  left=5pt,right=5pt,top=4pt,bottom=4pt,before upper={\textbf{Takeaway.}\ \ignorespaces}}

\newtheorem{theorem}{Theorem}
\newtheorem{corollary}{Corollary}

\theoremstyle{definition}

\newtheorem{assumption}{Assumption}
\theoremstyle{remark}

\theoremstyle{plain}
\newtheorem{atheorem}{Theorem}[section]
\newtheorem{alemma}[atheorem]{Lemma}
\newtheorem{aproposition}[atheorem]{Proposition}
\theoremstyle{definition}
\newtheorem{adefinition}[atheorem]{Definition}
\newtheorem{aassumption}[atheorem]{Assumption}
\newtheorem*{restatedthm}{Theorem~\ref{thm:main}}
\newtheorem*{restatedcor}{Corollary~\ref{cor:training}}
\newtheorem*{restatedcorsampling}{Corollary~\ref{cor:sampling}}
\crefname{atheorem}{Theorem}{Theorems}
\crefname{alemma}{Lemma}{Lemmas}
\crefname{aproposition}{Proposition}{Propositions}
\crefname{adefinition}{Definition}{Definitions}
\crefname{aassumption}{Assumption}{Assumptions}

\newcommand{\R}{\mathbb{R}}
\newcommand{\Hl}{H^{\ell}_{\theta}}

\makeatletter
\@ifpackageloaded{algorithm2e}{}{%
  \usepackage{algorithm}%
  \@ifpackageloaded{algorithmicx}{}{\usepackage{algorithmic}}}
\@ifpackageloaded{subfigure}{}{\@ifpackageloaded{subfig}{}{\usepackage{subcaption}}}
\newcommand{\defaultthm}[2]{\@ifundefined{#1}{\newtheorem{#1}{#2}}{}}
\theoremstyle{plain}
\defaultthm{theorem}{Theorem}
\defaultthm{lemma}{Lemma}
\defaultthm{proposition}{Proposition}
\defaultthm{corollary}{Corollary}
\theoremstyle{definition}
\defaultthm{definition}{Definition}
\defaultthm{assumption}{Assumption}
\theoremstyle{remark}
\defaultthm{remark}{Remark}
\let\cite\citep

\newif\ifnarrowfloats \narrowfloatstrue
\newif\if@innarrow
\def\@figname{figure}\def\@tabname{table}
\def\@startnarrow{\if@innarrow\else
  \ifnarrowfloats
    \ifx\@currenvir\@figname\@innarrowtrue\fi
    \ifx\@currenvir\@tabname\@innarrowtrue\fi
  \fi
  \if@innarrow\centering\minipage{3.25in}\fi\fi}
\AtBeginDocument{%
  \g@addto@macro\@floatboxreset{\@startnarrow}%
  \let\@origendfloatbox\@endfloatbox
  \def\@endfloatbox{\if@innarrow\endminipage\@innarrowfalse\fi\@origendfloatbox}}
\g@addto@macro\appendix{\clearpage\narrowfloatsfalse}

\let\@origvspace\@vspace
\let\@origvspacer\@vspacer
\def\@ifneg#1{\begingroup\setlength\@tempskipa{#1}%
  \ifdim\@tempskipa<\z@\endgroup\expandafter\@firstoftwo
  \else\endgroup\expandafter\@secondoftwo\fi}
\def\@vspace#1{\@ifneg{#1}{\ifvmode\else\@bsphack\@esphack\fi}{\@origvspace{#1}}}
\def\@vspacer#1{\@ifneg{#1}{\ifvmode\else\@bsphack\@esphack\fi}{\@origvspacer{#1}}}
\makeatother

\title{\textbf{Does Noise Hide the Prompt? Provable Injectivity and\\
  Prompt Recovery in Diffusion Language Models}}
\author{%
  \textbf{Simone Vigasio}\textsuperscript{1,2}\quad
  \textbf{Qiongxiu Li}\textsuperscript{2}\\[6pt]
  \small\textsuperscript{1}Politecnico di Milano, Italy\quad
  \small\textsuperscript{2}Aalborg University, Denmark\\
  \small simone.vigasio@mail.polimi.it\quad qili@es.aau.dk
  }
\date{}

\newcommand{\smallfig}{0.99\columnwidth}
\ifdefined\OneColumn\renewcommand{\smallfig}{3.6in}\fi
\makeatother
\hypersetup{colorlinks=true,allcolors=blue}
\begin{document}
\maketitle

\begin{abstract}
Hidden states of autoregressive language models are known to be injective: different prompts almost surely produce distinct representations, enabling prompt recovery. Diffusion language models appear to offer natural protection, as bidirectional attention typically mixes noise into prompt representations, suggesting that an observed hidden state might stem from alternative prompts under different noise. Resolving this ambiguity is challenging, as existing analyses are limited to fixed, noiseless inputs, whereas uniqueness must now hold across all possible noise. We address this challenge both theoretically and empirically. Theoretically, we prove that diffusion language models remain injective across both discrete models (e.g., LLaDA, Dream, SDAR, DiffusionGemma) and continuous ones (e.g., ELF): each hidden state almost surely determines a unique prompt, regardless of the noise, at every layer and denoising step. This guarantee extends to models trained with standard optimizers under suitable conditions, and is supported by empirical validation.  To demonstrate the practical risk, we further introduce two prompt recovery attacks that require no knowledge of the noise: \emph{NoiseFit}, which jointly optimizes over the prompt and noise, and \emph{TokenProbe}, a probe-based method that matches each hidden vector to its token in the full vocabulary. Across three continuous models, TokenProbe recovers at least 96\% of prompt tokens at every tested layer and step. Overall, our results show that noise in diffusion language models does not hide the prompt in hidden states, which should be protected given their high risk of prompt leakage.
\end{abstract}

\section{Introduction}
\label{sec:intro}

\begin{figure*}[t]
\centering
\includegraphics[width=0.88\textwidth]{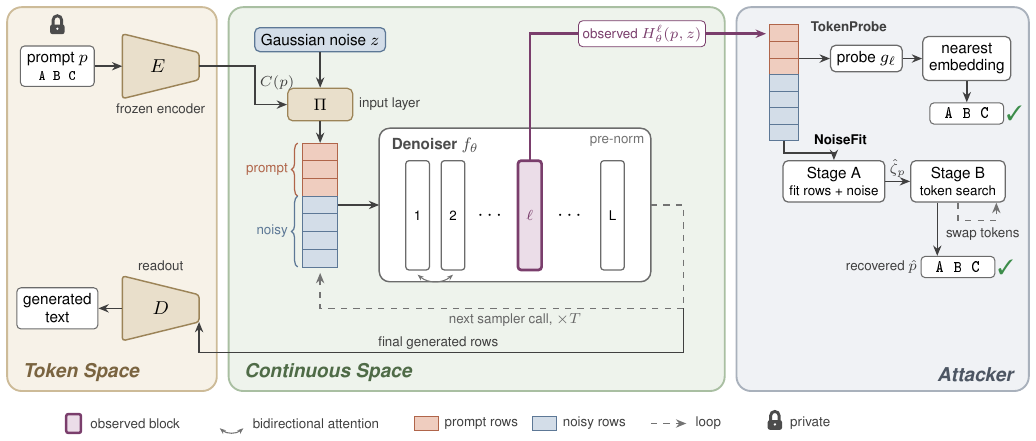}
\caption{Overview, for Gaussian noise. The prompt $p$ is encoded as $C(p)$, and the input layer $\Pi$ places it, clean, next to rows of noise. The denoiser $f_\theta$ mixes the two kinds of rows over many layers and sampler calls. An attacker observes the rows after block $\ell$. Theorem~\ref{thm:main} says that only one prompt can produce them. NoiseFit finds it by solving for the prompt and the noise together, TokenProbe by reading each prompt row with a probe $g_\ell$.}
\label{fig:pipeline}
\end{figure*}

Hidden states often leave the model that computes them. Split and collaborative inference send them from one party to another \citep{borzunov2023petals,kang2017neurosurgeon}, and safety audits and interpretability tools store and inspect them \citep{casper2024black,marks2025auditing,goldowsky2025detecting}. For autoregressive (AR) models, sharing these states is known to reveal the prompt: \citet{nikolaou2026injective} prove that different prompts almost surely produce different states, and recover the prompt exactly, one token at a time.

Diffusion language models appear to offer natural protection, because they process the prompt together with a noisy text: Gaussian vectors in continuous models such as ELF \citep{hu2026elf}, masks or random tokens in discrete models such as LLaDA \citep{nie2025llada}. Attention is often bidirectional, so the rows of the prompt read the noise at every layer and change with it. An observed state might therefore stem from another prompt under different noise.

However, establishing a similar injectivity guarantee for diffusion language models is non-trivial, particularly in the continuous case. For AR models, the proof fixes a pair of prompts and shows that their hidden states coincide only on a negligible set of model weights \citep{nikolaou2026injective}. Diffusion language models introduce an additional layer of complexity: uniqueness must hold across all the noises that each prompt might receive during the denoising process.

Despite this challenge, we prove that injectivity holds for both discrete and continuous diffusion language models: almost surely, no two distinct prompts can yield the same hidden state, regardless of the noise they receive. Our main result consists of two theorems, one for each class of models. Both theorems hold almost surely in the standard setting: at initialization, at every layer and every step of the usual samplers, and after training with SGD or Adam, for almost every learning rate (see \Cref{sec:injectivity} for details).

Injectivity guarantees that the hidden state uniquely determines the prompt, yet it does not imply that the prompt can be efficiently recovered in practice. To demonstrate the practical risk, we introduce two prompt recovery attacks (\Cref{fig:pipeline}). The first, NoiseFit, extends standard optimization-based attacks on AR models \citep{dong2025depth,qu2025prompt} by treating the unknown noise as an additional variable alongside the prompt, which requires inverting the diffusion network. To avoid this inversion, we further propose TokenProbe, inspired by the observation of \citet{brunner2020identifiability} that token representations in BERT largely preserve their identity across layers. We expect this to hold even in the presence of noise, and TokenProbe employs a trained probe to directly map each hidden vector to its token in the vocabulary. 

Our key contributions are as follows.
\begin{itemize}[leftmargin=*,itemsep=2pt,topsep=2pt]
\item \textbf{Provable injectivity of diffusion language models.} We present two theorems showing that diffusion language models are almost surely injective. For discrete models, the hidden state determines the prompt for every noise and attention mask, even for an observer who sees only the generated positions and none of the prompt (Theorem~\ref{thm:discrete-main}). For continuous models, where comparing fixed inputs is no longer sufficient, we introduce a counting argument that covers all noises at once: in standard pre-norm Transformers that process the prompt and the noise together, no other prompt can reproduce the state, even if its noise is chosen freely (Theorem~\ref{thm:main}). Experiments on ELF further validate this result.
\item \textbf{Prompt recovery attacks.} We introduce two inversion attacks that recover prompts from hidden states, NoiseFit (\Cref{sec:noisefit}) and TokenProbe (\Cref{sec:tokenprobe}), and show that both achieve high accuracy without knowing the noise. NoiseFit recovers nearly every prompt exactly on DiffuSeq. TokenProbe is accurate on all models that we test, and still recovers more than 98\% of the prompt tokens at the last layer of the ELF translation model, where NoiseFit fails.
\end{itemize}

\section{Background}
\label{sec:background}

A language model turns each token of its input into a vector, and every layer updates these vectors. The \emph{hidden state} $\Hl(x)$ is the matrix of the vectors after layer $\ell$, with one row for each token: it is the latent representation of the input $x$ inside a model with weights $\theta$. The model is \emph{injective} if two different inputs $x\neq y$ never have the same hidden state, $\Hl(x)\neq\Hl(y)$. If two prompts collide, nobody can tell from the state which one was used, and the state itself protects the prompt. If they never collide, the state contains the whole prompt, and the only protection left is the difficulty of finding it.

At first glance, such collisions might seem inevitable, as the standard components of a Transformer are not injective. Softmax does not change if we add a number to all the scores, $\mathrm{softmax}(1,2)=\mathrm{softmax}(11,12)$. LayerNorm has the same property, GELU takes some values twice, and attention replaces rows by averages. So it is tempting to think that the model forgets the exact words and keeps only what the task needs.

\paragraph{Injectivity of AR models.}
\citet{nikolaou2026injective} show that this intuition is wrong for AR models. They do not ask whether the model is injective for \emph{every} choice of the weights, which is false: if all the weights are zero, all the prompts give the same state. They ask how common the \emph{bad weights} are, that is, the weights for which two different prompts have the same hidden state, and the answer rests on one fact. A function is \emph{real-analytic} if around every point it is equal to its power series, as $e^x=1+x+\frac{x^2}{2}+\cdots$. Softmax, GELU, SiLU and normalization with $\varepsilon>0$ are real-analytic, and so is the whole network as a function of its weights. Such functions are rigid. A real-analytic function is zero everywhere, or it is zero only on a \emph{null set}, a set of measure zero \citep{mityagin2020zero}. For example, $\theta^2-1$ is zero only at $\theta=\pm1$. This gives a recipe in three steps.
\begin{enumerate}[leftmargin=*,itemsep=1pt,topsep=2pt]
  \item Fix two inputs $x\neq y$. The function $h(\theta)=\|\Hl(x)-\Hl(y)\|^2$ is real-analytic, and it is zero exactly where $x$ and $y$ collide.
  \item Find one choice of the weights, a \emph{witness}, with $h(\theta)\neq0$. Then the bad weights of this pair form a null set.
  \item The same construction gives a witness for \emph{any} two prompts, so every pair has a null set of bad weights. Prompts are sequences of tokens, so there are countably many pairs, and a countable union of null sets is null.
\end{enumerate}
Random weights with a density, such as Gaussian ones, fall into a null set with probability zero. The model is therefore injective with probability one, although its components are not.

\paragraph{The challenge in diffusion language models.}
In a diffusion model the input is a pair $(p,z)$, where $p$ is the prompt and $z$ is the noise, which the observer does not know. A collision now means that another prompt gives the same state with \emph{some} noise $z'$:
\begin{equation}
\label{eq:collision}
\Hl(p,z)=\Hl(q,z')\quad\text{for some } q\neq p,\ z'.
\end{equation}
For one fixed $z'$ the recipe works, and the bad weights form a null set $Z_{q,z'}$. But we have to avoid all these sets together, that is, their union
\begin{equation}
\label{eq:background-union}
\textstyle\bigcup_{q\neq p}\ \bigcup_{z'} Z_{q,z'} .
\end{equation}
If the noise is discrete, this union is countable, and it is still null. If the noise is Gaussian, $z'$ ranges over a continuum, and a union of a continuum of null sets can be everything, just as a line is a union of points. A witness shows that two \emph{given} noises do not collide, but the other prompt can always try one more noise.

For Gaussian noise, a different argument is required, and it rests on how the noise enters the model. Rather than being added on top of the prompt, the noise occupies its own token rows alongside the prompt, and the attention layers then mix the two throughout the network. In the next section, we prove that this mixing preserves injectivity: distinct prompts never produce the same hidden state, almost surely.

\section{Injectivity of Diffusion Language Models}
\label{sec:injectivity}
We say that a diffusion language model is injective in the prompt if two different prompts never produce the same hidden state, whatever noise each of them is paired with. The same prompt may produce many states, but each state then determines a unique prompt. Unless  otherwise stated, the hidden state contains the rows of the prompt and the generated rows. We prove this property for Gaussian noise (\Cref{sec:statement}), extend it to sampling and training (\Cref{sec:extensions}), and then introduce the discrete noise case (\Cref{sec:discrete-main}). 
\subsection{Models and Assumptions}
\label{sec:setting}

The core of a diffusion language model is the \emph{denoiser}, a classical Transformer that is called several times. At every call it reads the prompt, clean, and a noisy input $z$, which is pure noise at the first call and a partly denoised text later. We start from continuous models, where $z\in\R^{J\times d_z}$ is a real matrix and the noise is Gaussian; \Cref{sec:discrete-main} treats discrete ones. The Transformer sees one row for each token:

\begin{equation}
\label{eq:rows}
X^0(p,z)=\begin{bmatrix}A_p\\[1pt] \mathbf{1}_J b^\top + zM\end{bmatrix}
\begin{array}{l}\text{\small prompt rows, clean}\\[1pt] \text{\small generated rows, noisy}\end{array}
\end{equation}

Here $A_p$ is the embedding of the $P$ tokens of the prompt, different for different prompts, $J$ is the number of tokens to generate, and $M,b$ are the weights of the input layer. The hidden state $\Hl(p,z)\in\R^{(P+J)\times d}$ is the matrix of all these rows after $\ell$ blocks.\footnote{All the prompts have the same number $P$ of tokens, which the observer knows. This also covers models that pad their prompts to a common length. Rows that only carry control inputs, such as the time, take part in the computation but are not observed.}

\begin{assumption}
\label{ass:arch}
The denoiser is a standard pre-norm Transformer, and it reads the prompt as clean rows next to the noisy ones, as in \eqref{eq:rows}, with attention over all the rows.
\end{assumption}

Pre-norm means that every layer reads the normalized rows and adds its output to them, $X\mapsto X+f(\mathrm{Norm}(X))$. This is the default design today \citep{xiong2020layer}, shared by LLaMA, Diffusion Transformers and ELF \citep{touvron2023llama,peebles2023dit,hu2026elf}. The usual variants are all allowed: RMSNorm or LayerNorm, GELU, SiLU or SwiGLU, rotary positions, gates and adaLN modulation (\Cref{ass:model} gives the details). One property matters for us: a pre-norm layer never sees how large its input is. However large the noise, what the layer adds is bounded.

We draw the weights from a \emph{standard initialization}: the weight matrices come from a law with a density, such as a Gaussian, while biases and gates may start at zero and normalization gains at one.

\subsection{Injectivity under Gaussian Noise}
\label{sec:statement}

\begin{theorem}[Gaussian noise]
\label{thm:main}
Consider any continuous diffusion language model whose denoiser is a standard pre-norm Transformer (Assumption~\ref{ass:arch}), with weights drawn from a standard initialization. With probability one, at every denoising step and at every layer $\ell$, for almost every noisy input $z$,
\begin{equation}
\label{eq:main}
\Hl(p,z)\neq\Hl(q,z')\quad\text{for all } p\neq q\text{ and every } z'.
\end{equation}
In particular, \eqref{eq:main} holds with probability one if $z$ is random and has a density.
\end{theorem}

The theorem covers every comparison noise $z'$, including noises chosen after seeing the state and inputs that no sampler would produce. Even then, the other prompt still cannot reproduce the state. So an observer who sees only the state, and who knows nothing about the noise, has exactly one candidate left: the true prompt. The words ``almost every $z$'' cost nothing in practice, because Gaussian noise falls into a null set with probability zero.

\begin{figure}[t]
\centering
\includegraphics[width=\smallfig]{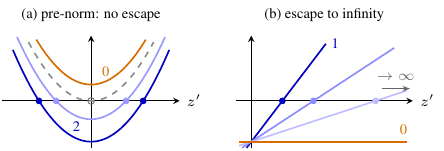}
\caption{How a solution can disappear. The solutions $z'$ of \eqref{eq:match} are the points where a curve crosses the axis. When $z$ changes, the curve moves. The numbers count the solutions. \textbf{(a)}~Two solutions meet and disappear together. \textbf{(b)}~One solution runs off to infinity and disappears alone. In a pre-norm network (b) cannot happen.}
\label{fig:parity}
\end{figure}

\begin{proof}[Sketch of proof (details in \Cref{app:proof})]

An observer sees a state $H$. It was made by a prompt $p$ with a noise $z$. Could another prompt $q$ produce the same state, with some other noise $z'$? This is an equation, and the unknown is $z'$:
\begin{equation}
\label{eq:match}
\Hl(q,z')=H,\qquad\text{where } H=\Hl(p,z).
\end{equation}
\Cref{thm:main} says that this equation has no solution. We cannot solve it directly, because $\Hl$ is a deep network. But we can find out whether the \emph{number of its solutions} is odd or even, and this is enough.

Fix the weights.
\begin{enumerate}[leftmargin=*,itemsep=2pt,topsep=2pt]
\item \emph{The state contains the noise.} Every pre-norm layer computes $X+f(\mathrm{Norm}(X))$. So the generated rows of $\Hl(p,z)$ are the noise that entered, plus the sum of all the terms $f$. We call this sum $r_p(z)$, and the generated rows are\footnote{Here $z$ stands for the noisy rows after the input layer, $\mathbf 1_Jb^\top+zM$ in \eqref{eq:rows}. This is all that the layers see of the noise.}
\[
z+r_p(z).
\]
The function $f$ reads normalized rows, so it does not see how large the noise is. For this reason $r_p(z)$ is bounded: it never exceeds a fixed size, however large $z$ is. (In a post-norm network the generated rows do not have this form, because every layer normalizes the whole sum.)
\item \emph{Solutions disappear in pairs.} Let $z$ change slowly. Then $H$ changes, and the solutions $z'$ of \eqref{eq:match} move. The network is real-analytic, so a solution cannot simply vanish. It can disappear in two ways only (\Cref{fig:parity}): it meets another solution, or it runs off to infinity. The second way is impossible here. If $z'$ is a solution, the generated rows of the two states are equal:
\begin{equation}
\label{eq:genmatch}
z'+r_q(z')=z+r_p(z).
\end{equation}
Both $r_p$ and $r_q$ are bounded, so $z'$ is never far from $z$. Therefore solutions can only disappear, or appear, two at a time. If their number is odd for one $z$, it is odd for almost every $z$, and the same is true for even \citep{mccrory1997algebraically}.\footnote{If there are infinitely many solutions, their Euler characteristic replaces their number.}
\item \emph{When the noise is very large, we can count the solutions.} Normalization forgets the size of the noise and keeps its direction. If $z$ is huge, every possible $z'$ is close to it and has almost the same direction, so $r_q(z')$ has almost the same value for all of them. Call this value $c$. Then \eqref{eq:genmatch} becomes $z'=z+r_p(z)-c$, so at most one $z'$ is possible. Is it really a solution?
\begin{itemize}[leftmargin=*,nosep]
\item If $q=p$, the prompt is the right one, and $z'=z$ is a solution. There is one solution, and one is \emph{odd}.
\item If $q\neq p$, the prompt is wrong. Even if the generated rows agree, the prompt rows must be equal too, and they are not. There are zero solutions, and zero is \emph{even}.
\end{itemize}
Why are the prompt rows not equal? Now $p$ and $q$ stand next to almost the same noise, so we are back to \Cref{sec:background}: we compare two inputs, and their rows are equal only for a null set of weights. The witness is a network whose layers add nothing, because there the prompt rows are the two prompts.
\item \emph{Conclusion.} Suppose that the same state $H$ comes from $p$ with $z$ and from $q$ with $z'$. How many noises produce $H$ with the prompt $q$? Since $H$ is a state of $p$, the number is even. Since $H$ is a state of $q$, the number is odd. No number is both, so such a state does not exist. The exceptions of point 2 form a null set, so this holds for almost every $z$. \qedhere
\end{enumerate}
\end{proof}

In short, no choice of noise can compensate for a wrong prompt, because the noise enters next to the prompt and not on top of it.

\subsection{Extension to Sampling and Training}
\label{sec:extensions}

Theorem~\ref{thm:main} covers a single denoiser call at initialization. We now extend it to every step of the sampler and to trained networks. 

We begin with the sampler. Let $y_t$ be the noisy text at denoising step $t$, that is, the noisy input that the denoiser receives at that step, and let $o_t$ be what the denoiser predicts from it, for instance the clean text. The usual samplers combine the two to obtain the input of the next step:
\begin{equation}
\label{eq:sampler}
y_{t+1}=a_t\,y_t+b_t\,o_t+c_t\,e_{t+1}.
\end{equation}
Here $y_0$ is pure noise, $e_{t+1}$ is new noise, if the sampler adds any, and the numbers $a_t,b_t,c_t$ come from the schedule. After the first call the input depends on the network, so it could always fall among the exceptional inputs of the theorem. It does not.

\begin{corollary}[Every step of the sampler]
\label{cor:sampling}
In the setting of Theorem~\ref{thm:main}, let the sampler have the form \eqref{eq:sampler} with $a_t$ and $c_t$ not both zero: every step keeps a part of the previous sample, or adds new noise, or both (\Cref{ass:sampler}). Then, with probability one over the initialization and for almost every noise of the sampler, \eqref{eq:main} holds at every call and at every layer.
\end{corollary}

Only the pair $(a_t,c_t)=(0,0)$ is excluded, because the next input would then be the output of the network alone. One of the two numbers may be zero. With $c_t=0$ the sampler is deterministic, and with $(a_t,c_t)=(0,1)$ it forgets the previous sample and draws new noise. So the corollary covers the Euler solver of flow matching \citep{lipman2023flow}, DDIM, DDPM and the sampler of ELF (\Cref{tab:samplers}). The proof is the recipe again, with the noise as the variable (\Cref{app:sampling}).

Training could in principle move the weights to bad ones. The next corollary shows that, for almost every learning rate, it does not.

\begin{corollary}[After training]
\label{cor:training}
In the setting of Theorem~\ref{thm:main}, train the weights for $T$ steps with an analytic loss, without gradient clipping, by SGD or, under \Cref{ass:firstgrad}, by Adam or AdamW. Let the learning rate of step $t$ be $\eta\,\omega_t$, with a fixed schedule $\omega$. Then, for almost every $\eta>0$, with probability one over the initialization, Theorem~\ref{thm:main} and \Cref{cor:sampling} hold for the trained weights.
\end{corollary}

Here the variable of the recipe is $\eta$. The trained weights are an analytic function of $\eta$, and at $\eta=0$ training does nothing, so the random initialization itself is the witness (\Cref{app:optimizers}). Gradient clipping and Muon are not covered. The released ELF models were trained with Muon, so we test them directly in \Cref{sec:collisions}. Under these conditions, the hidden state determines the prompt at initialization, during sampling and after training.

\subsection{Injectivity under Discrete Noise}
\label{sec:discrete-main}

Discrete models, such as MDLM \citep{sahoo2024simple} and LLaDA \citep{nie2025llada}, corrupt the text itself. Their noise $z$ is a sequence of $J$ symbols: masks, random tokens, or text generated so far. Here we can prove \emph{more} than in Theorem~\ref{thm:main}: the result holds for every noise and every attention pattern, with or without pre-norm, and even when the prompt rows are not observed.

\begin{theorem}[Discrete noise]
\label{thm:discrete-main}
Consider any discrete diffusion language model whose denoiser is a standard Transformer, pre-norm or post-norm, in which the generated rows read the prompt, with any attention mask (\Cref{ass:discrete}) and with weights drawn from a standard initialization. With probability one, at every denoising step, for all prompts $p\neq q$ and all noises $z,z'$:
\begin{enumerate}[label=(\alph*),leftmargin=*,nosep]
  \item at every layer, the prompt rows of the two states differ;
  \item after every block, the generated rows alone differ too, if the first attention layer is active at initialization.
\end{enumerate}
\end{theorem}

\begin{proof}[Sketch of proof (details in \Cref{sec:discrete})]
Fix two inputs $(p,z)$ and $(q,z')$. The distance between the rows that we observe is real-analytic in the weights, so one witness is enough. For (a), switch off every layer: up to normalization, the prompt rows are token embeddings, and they differ where $p$ and $q$ differ. For (b), keep a single attention head that asks one question, ``is this token at position $i$?''. The answer differs for $p$ and $q$, and the generated rows carry it. The pairs of inputs are finitely many, so one random draw avoids all their null sets.
\end{proof}

Part (b) shows that the generated rows alone determine the prompt, because attention has written information about the prompt into them. Pre-norm is not needed: in Theorem~\ref{thm:main} it stops the noise from running off to infinity, and here there are only finitely many noises. The theorem also holds after training, for almost every learning rate, and the proof extends to cross-attention (\Cref{sec:discrete}).

\begin{table}[t]
\centering
\small
\setlength{\tabcolsep}{3.5pt}
\caption{What we prove, with an example of a released model. \emph{Cached}: the prompt is processed before the noise and does not read it.}
\label{tab:compare}
\begin{tabular}{@{}lll@{}}
\toprule
 & Discrete noise & Gaussian noise \\
\midrule
\multicolumn{3}{@{}l}{\emph{How the denoiser reads the prompt}} \\
~~full attention & yes: LLaDA & yes: ELF \\
~~cached prompt & yes: SDAR & yes, as in AR \\
~~cross-attention & yes: Diffusion-NAT & yes, as in AR \\
\midrule
Normalization & pre- or post-norm & pre-norm \\
Holds for & every noise & almost every noise \\
Generated rows alone & enough & open \\
Main argument & finitely many noises & counting mod 2 \\
\bottomrule
\end{tabular}
\end{table}

\textbf{Scope of the two theorems.} Theorem~\ref{thm:main} is needed for Gaussian noise under full attention (\Cref{tab:compare}). When the prompt is cached or integrated via cross-attention, its rows never mix with the noise, and the standard AR argument applies directly. If an observer sees \emph{only the generated rows}, these still determine the prompt under discrete noise (\Cref{thm:discrete-main}(b)); the Gaussian case is left for future work. Overall, we show that noise can disturb the hidden state but cannot hide the prompt.

\section{Prompt Recovery Attacks}
\label{sec:attacks}

While injectivity guarantees that the hidden state determines the prompt, it does not yield an algorithmic procedure for recovery. We therefore introduce two attacks. NoiseFit inverts the full hidden state by jointly optimizing over the prompt and the noise, whereas TokenProbe examines whether a single row already reveals its token.

\textbf{Threat model.} We adopt the standard white-box setting of prompt inversion attacks on AR models \citep{qu2025prompt,dong2025depth}: the attacker sees the hidden state at one layer $\ell$ and knows the model weights, the layer and the prompt length. The inversion algorithm of \citet{nikolaou2026injective} requires the same access. This is the position of a party in split inference, or of anyone who can read the stored activations of an openly released model \citep{casper2024black,goldowsky2025detecting}. Our setting is harder in one respect: the attacker knows neither the noise nor the generated text and, in the hardest setting, not even the time of the call. Since the weights are known, the attacker can also run the model on texts of its choice, which TokenProbe uses to train its probe.

\subsection{NoiseFit: Joint Optimization over Prompt and Noise}
\label{sec:noisefit}
On AR models, the attacks that do not need causal attention find the prompt by optimization: first the rows that entered the network, then the tokens \citep{dong2025depth,qu2025prompt}. This serves as our starting point. A diffusion model has one more unknown, the noise, and NoiseFit solves for it together with the prompt. \emph{Stage A} looks for the rows that entered the denoiser. If $\zeta_p$ and $\zeta_g$ are the coordinates of the prompt rows and of the generated rows, and $\Phi^\ell_\theta(\zeta_p,\zeta_g)$ is the state that they produce, it solves
\begin{equation}
\label{eq:stagea}
\min_{\zeta_p,\,\zeta_g}\ \big\|\,\Phi^{\ell}_{\theta}(\zeta_p,\zeta_g)-H^{\ell}_{\mathrm{obs}}\big\|_F^2
\end{equation}
with the Levenberg--Marquardt method \citep{marquardt1963algorithm}. Theorem~\ref{thm:main} tells us what an exact solution means: a prompt that reproduces the state, with any noise, is the true prompt. \emph{Stage B} looks for the tokens whose encoding gives the prompt rows found by Stage A, by swapping one token at a time \citep{zou2023universal}. It never sees the noise, because Stage A has already removed it. \Cref{app:attacks} gives the algorithm.

\subsection{TokenProbe: Prompt Recovery via Token Identifiability}
\label{sec:tokenprobe}
While NoiseFit performs well at the first and middle layers of ELF, our experiments reveal that it can struggle at the final layer (\Cref{sec:results-noisefit}). This limitation reflects the difficulty of its objective: it must simultaneously invert the entire network and precisely recover the unknown noise realization, even though our ultimate goal is solely the prompt.

To overcome this limitation, we draw inspiration from token identifiability. \citet{brunner2020identifiability} showed that in BERT, which operates without noise, token representations remain largely identifiable: a linear map applied to a single token row at the final layer identifies the correct token among those of the same sentence in 93\% of cases. This suggests that attention mixes the token rows across layers without completely erasing their identity. We hypothesize that such identifiability remains even under noise. Accordingly, we introduce TokenProbe: rather than inverting the entire network, we train, for each layer, a probe that directly maps each hidden vector of the prompt back to its corresponding token in the vocabulary.

This hypothesis is motivated by a simple observation: each block adds to a row and does not overwrite it. After $\ell$ blocks, the row of the $i$-th prompt token is
\begin{equation}
\label{eq:intuition}
\underbrace{(A_p)_i}_{\text{the token, clean}}\;+\;\underbrace{\textstyle\sum_{k=1}^{\ell}\Delta_i^{k}}_{\text{context and noise}}
\end{equation}
where $\Delta_i^k$ is the contribution of block $k$. (A post-norm block also rescales the sum.) The token thus remains a term of its row, and a probe that has seen many rows can learn to recognize it. For each layer we train a small map $g_\ell$, linear or with one or two hidden layers, from a prompt row to the space of the token embeddings. At attack time, TokenProbe reads each prompt row independently, without any estimate of the noise, and returns the nearest token in the vocabulary (\Cref{app:tokenprobe}). 

\section{Experiments}
\label{sec:experiments}
We now present the experiments. We first validate Theorem~\ref{thm:main} empirically, then evaluate NoiseFit and TokenProbe, and finally discuss the implications and limitations.

\subsection{Models and Datasets}
\label{sec:setup}

We attack four released checkpoints. Two ELF models \citep{hu2026elf}, trained for German--English translation (De--En) and for XSum summarization, are the main test: they have the architecture of Theorem~\ref{thm:main}, and their prompt rows read the noise in all of the 12 blocks. DiffuSeq \citep{gong2023diffuseq} is post-norm, so it shows whether the conclusion survives outside the theorem. Cola DLM \citep{guo2026cola} processes the prompt before the generation, in blocks of 16 tokens, and the rows of a complete block never read the noise.  We also use ELF models with random weights, which the general form of Theorem~\ref{thm:main} covers (\Cref{app:step4}).

We test NoiseFit on 75 instructions from Dolly \citep{conover2023dolly}, 25 for each length of 10, 20 and 30 tokens. We test TokenProbe on 1{,}099 documents of 64 tokens that the probe has never seen. Of these, 499 come from the 14 sources on which we train it: the news of XSum \citep{narayan2018xsum}, Wikipedia, web pages, books, StackExchange, patents, court opinions, arXiv, PubMed articles and abstracts, PhilPapers, DeepMind Mathematics, the Enron e-mails and EuroParl. The other 600 come from three sources that we never use for training: HackerNews, GitHub and the grant abstracts of the NIH. All the sources except XSum are test sets collected by \citet{gao2020pile}. The states come from the sampler of each model, from pure noise to almost finished text. \Cref{app:impl} gives the details.

\subsection{Empirical Validation of Injectivity (Theorem~\ref{thm:main})}
\label{sec:collisions}

\begin{figure*}[t]
\centering
\includegraphics[width=0.93\textwidth]{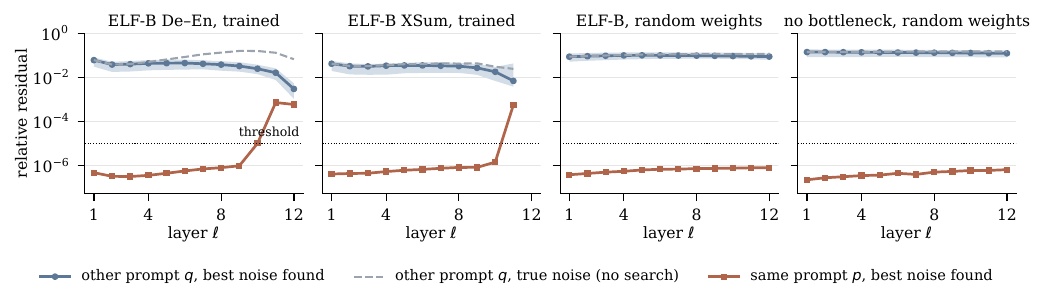}
\caption{Relative residual between the observed state and its best imitation, at every layer (lower is a better imitation). \textbf{Blue:} a prompt with one wrong token, median and 10th--90th percentile over 50 pairs. \textbf{Red:} the true prompt, with the same search. Between the two curves there are four to five orders of magnitude, except at the last layers of the trained models, where the search does not converge. Dashed: the wrong prompt with the true noise. Dotted: the threshold for a collision. The fourth panel is a variant of ELF-B without the bottleneck in its input layer and with a T5-base encoder. XSum has no runs at layer~12, and only two of its five prompts completed at layer~11 (\Cref{app:collisions}).}
\label{fig:collisions}
\end{figure*}

The theorem covers standard initialization and training with SGD or Adam, while the released ELF models were trained with Muon. So we test the checkpoints directly, and we give a wrong prompt its best chance. We take a prompt $p$ and its state, change a single token to obtain $q$, and then optimize the noise of $q$ until it imitates the state of $p$ as closely as possible. We measure the relative residual
\begin{equation}
\label{eq:collision-residual}
\rho_q(z')=\big\|\Hl(q,z')-\Hl(p,z)\big\|_F\,/\,\big\|\Hl(p,z)\big\|_F.
\end{equation}
As a control, we run the same search with the true prompt, for which a perfect imitation exists.

No noise that we find compensates for one wrong token (\Cref{fig:collisions}). Up to layer~9 of the trained models, the search with the true prompt matches the state to about one part in a million. With one wrong token, the best noise that we find still misses it by 3--6\%, more than ten thousand times worse. On random weights the picture is the same at every layer.

At the last two or three layers of the trained models the limit is the optimizer. It does not reach the state even with the true prompt, for which a perfect imitation exists. On De--En, TokenProbe shows below that the prompt is still in these states (\Cref{sec:results-tokenprobe}).

\subsection{Performance Evaluation of NoiseFit}
\label{sec:results-noisefit}

\begin{figure*}[t]
\centering
\includegraphics[width=\textwidth]{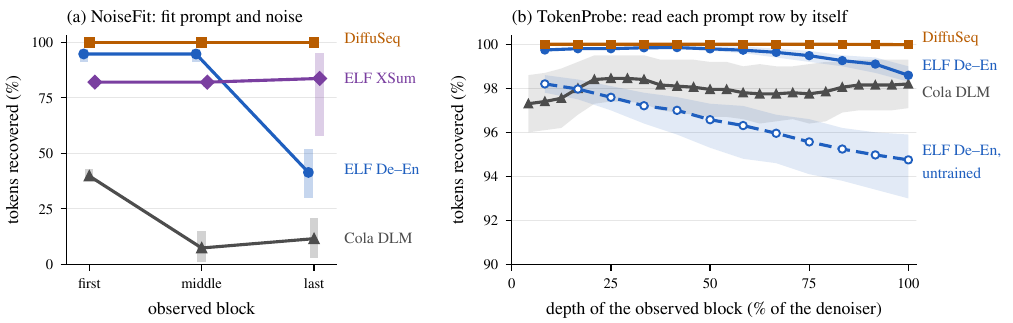}
\caption{Share of prompt tokens recovered. \textbf{(a)}~NoiseFit, on prompts of 10--30 tokens. Points are averages over denoising steps, prompt lengths and known or hidden time; bars go from the worst to the best setting. \textbf{(b)}~TokenProbe, on documents of 64 tokens. Lines are averages and bands go from the worst to the best case over six denoising steps and two test sets (Cola DLM: two test sets). The axis starts at 90\%. NoiseFit fails at the last block of ELF De--En and on Cola DLM, and TokenProbe still reads the tokens there. All the numbers are in \Cref{app:extra}.}
\label{fig:results}
\end{figure*}

NoiseFit recovers most of the prompt tokens at the first and middle blocks of ELF without knowing the noise. It returns 91--97\% of the tokens on De--En and 80--84\% on XSum (\Cref{fig:results}a). On De--En, 72--88\% of the prompts are recovered without a single error (\Cref{tab:noisefit-full}). On DiffuSeq, to which Theorem~\ref{thm:main} does not apply, it recovers every token in nearly every prompt. At these two blocks, the accuracy is identical at every denoising step, at both depths, and with or without knowledge of the time step. All the settings of a prompt use the same random starts, and Stage B depends only on the prompt rows returned by Stage A. Identical results therefore indicate that Stage A recovers the same prompt rows in every setting, whether the input is pure noise or almost finished text, and that the remaining errors come from the token search.

NoiseFit fails in two places. At the last block of ELF De--En it returns only 30--52\% of the tokens, and on Cola DLM at most 43\% and no complete prompt (\Cref{tab:noisefit-full}). These failures do not show that the prompt is absent from the state, which motivates TokenProbe. 

On ELF, what limits NoiseFit at the first and middle blocks is not the noise but the token search. The input bottleneck makes this search harder, because it compresses each prompt row from 512 to 128 numbers before the denoiser. No trained ELF exists without it, so we compare two ELF models with random weights (\Cref{tab:bottleneck}). NoiseFit returns 52--70\% of the tokens with the bottleneck and 90--96\% without it, at every block and at every step. Compression thus makes the search harder, but it is not a protection either: more than half of the tokens still come back.

\subsection{Performance Evaluation of TokenProbe}
\label{sec:results-tokenprobe}

TokenProbe recovers at least 96\% of the prompt tokens at every tested layer and step (\Cref{fig:results}b), including at the last block of ELF De--En and on Cola DLM, where NoiseFit fails. On ELF De--En, it recovers at least 98.3\% of the tokens at every layer and step, which is about one wrong token in a prompt of 64. On DiffuSeq it recovers at least 99.9\% (\Cref{tab:tokenprobe}). On Cola DLM it recovers 96.0--99.5\%, on the same model on which NoiseFit never returns a complete prompt (\Cref{tab:tokenprobe-ref}).
Three observations tell us what these numbers mean.
\begin{itemize}[leftmargin=*,itemsep=2pt,topsep=2pt]
  \item \emph{The architecture is enough, even without training.} We repeat the test on ELF with an untrained denoiser. The probe still recovers 93.0--98.6\% of the tokens during denoising. This agrees with the hypothesis of \Cref{sec:tokenprobe}: the token remains a term of its row before any training. Training does not teach the model to hide its prompt. It does the opposite: the trained model is more readable than the untrained one at every layer and step.
  \item \emph{A very simple probe is enough.} We only try small probes: linear and affine maps, and networks with one or two hidden layers. On the trained ELF the best one is an affine map at every layer, while on the untrained model it has one or two hidden layers (\Cref{app:tokenprobe}). So the token is easy to read, and training makes it even easier.
  \item \emph{Noise and depth hardly matter.} The prompt rows that enter the first block contain no noise. On ELF De--En, TokenProbe recovers 99.6--99.7\% of the tokens from these rows, and still at least 98.3\% after 12 blocks of attention to noisy rows (\Cref{tab:tokenprobe}).
\end{itemize}

\subsection{Discussion}
\label{sec:discussion}

\textbf{Implications.} These results have direct consequences for how hidden states are handled. Hidden states should be stored and shared as if they were the prompt itself: deleting the prompt from a log is useless if the states remain, which concerns split inference, monitoring and the release of activations. The noise at the input does not change this. It enters the model together with the prompt, but it does not make two prompts indistinguishable. Moreover, one unsuccessful attack does not show that a state is safe: TokenProbe still reads the tokens where NoiseFit fails, so a defense should be tested against more than one attack.

\textbf{Limitations.} The theorems assume exact arithmetic and give no lower bound on the distance between the states of two different prompts. Furthermore, they concern the noise at the model's input and do not cover noise added to a state before release, as is common in differential privacy \citep{dwork2014algorithmic}. Our attacks are white-box and require access to the model weights.

\textbf{Future work.} The main open case is Gaussian noise when only the generated rows are observed, as in models that cache the prompt or read it by cross-attention. Two further questions are whether an attack with guarantees exists for bidirectional models, and what an effective defense looks like. Such a defense has to remove information from the state rather than add noise at the input, and information-theoretic defenses are a starting point \citep{noorbakhsh2026defense}.

\section{Related Work}
\label{sec:related}

\textbf{Injectivity of language models.} \citet{nikolaou2026injective} prove that causal Transformers are injective at initialization and after training, and recover prompts one position at a time. \citet{thomas2025permutation} match hidden states with the vocabulary, position by position. Both rely on causal attention and on states without noise.

\textbf{Memorization and privacy of language models.} 
Language models can leak both their training data and their inputs. Memorized training data can be extracted from the outputs of AR models \citep{carlini2021extracting}, and \citet{luo2026memorization} study this risk for discrete diffusion language models. Input text can be recovered from sentence embeddings \citep{morris2023text}, from output distributions \citep{morris2024language,nazir2025better}, and from the hidden states of AR models via optimization \citep{dong2025depth,qu2025prompt,slowikowski2026recovering}.   TokenProbe builds on the token identifiability of \citet{brunner2020identifiability}. 
To the best of our knowledge, we are the first to recover prompts from the hidden states of a continuous diffusion language model.

\textbf{Diffusion language models.} Continuous diffusion language models denoise word embeddings \citep{li2022diffusionlm,gong2023diffuseq,gulrajani2023likelihood,chen2026langflow} or the latent space of an encoder \citep{lovelace2023latent,hu2026elf,guo2026cola}. Discrete models corrupt tokens \citep{austin2021structured,lou2024discrete,sahoo2024simple,nie2025llada,ye2025dream}. \citet{du2026decoder} study how well a token-wise affine readout reproduces the decisions of the ELF decoder on generated states; we study what the states reveal about the prompt.

\section{Conclusion}
\label{sec:conclusion}

We showed that noise in diffusion language models does not hide the prompt in hidden states. Each hidden state almost surely determines a unique prompt, for both discrete and continuous models, at every layer and denoising step, and under suitable conditions also after training. We further proposed two attacks that require no knowledge of the noise, which achieve high accuracy in prompt recovery. Our results suggest hidden states of diffusion language models should  be protected like the prompts themselves.

\section*{Impact Statement}
This paper shows that the intermediate states of diffusion language models reveal their prompts, and gives attacks that recover them. Such attacks could be used to read private prompts from logged or transmitted activations. We publish them so that system designers do not treat sampler noise as a privacy mechanism and protect these states as sensitive data. All experiments use public datasets and released checkpoints; no private user data was collected.

\bibliography{refs}

@inproceedings{nikolaou2026injective,
  title     = {Language Models are Injective and Hence Invertible},
  author    = {Nikolaou, Giorgos and Mencattini, Tommaso and Crisostomi, Donato and Santilli, Andrea and Panagakis, Yannis and Rodol{\`a}, Emanuele},
  booktitle = {International Conference on Learning Representations (ICLR)},
  year      = {2026},
  note      = {arXiv:2510.15511}
}

@inproceedings{thomas2025permutation,
  title     = {Hidden No More: Attacking and Defending Private Third-Party {LLM} Inference},
  author    = {Thomas, Rahul and Zahran, Louai and Choi, Erica and Potti, Akilesh and Goldblum, Micah and Pal, Arka},
  booktitle = {Proceedings of the 42nd International Conference on Machine Learning (ICML)},
  year      = {2025}
}

@inproceedings{dong2025depth,
  title     = {Depth Gives a False Sense of Privacy: {LLM} Internal States Inversion},
  author    = {Dong, Tian and Meng, Yan and Li, Shaofeng and Chen, Guoxing and Liu, Zhen and Zhu, Haojin},
  booktitle = {USENIX Security Symposium},
  year      = {2025},
  note      = {arXiv:2507.16372}
}

@inproceedings{qu2025prompt,
  title     = {Prompt Inversion Attack against Collaborative Inference of Large Language Models},
  author    = {Qu, Wenjie and Zhou, Yuguang and Wu, Yongji and Xiao, Tingsong and Yuan, Binhang and Li, Yiming and Zhang, Jiaheng},
  booktitle = {IEEE Symposium on Security and Privacy (S\&P)},
  year      = {2025},
  note      = {arXiv:2503.09022}
}

@article{slowikowski2026recovering,
  title   = {Recovering Input Text from Hidden States: Study of Gradient-Based Inversion of Decoder-Only Language Models},
  author  = {S{\l}owikowski, Miko{\l}aj and Majewski, Maciej Witold},
  journal = {arXiv preprint arXiv:2607.00852},
  year    = {2026}
}

@inproceedings{morris2023text,
  title     = {Text Embeddings Reveal (Almost) As Much As Text},
  author    = {Morris, John X. and Kuleshov, Volodymyr and Shmatikov, Vitaly and Rush, Alexander M.},
  booktitle = {Proceedings of the 2023 Conference on Empirical Methods in Natural Language Processing (EMNLP)},
  pages     = {12448--12460},
  year      = {2023},
  doi       = {10.18653/v1/2023.emnlp-main.765}
}

@inproceedings{morris2024language,
  title     = {Language Model Inversion},
  author    = {Morris, John X. and Zhao, Wenting and Chiu, Justin T. and Shmatikov, Vitaly and Rush, Alexander M.},
  booktitle = {International Conference on Learning Representations (ICLR)},
  year      = {2024},
  note      = {arXiv:2311.13647}
}

@inproceedings{nazir2025better,
  title     = {Better Language Model Inversion by Compactly Representing Next-Token Distributions},
  author    = {Nazir, Murtaza and Finlayson, Matthew and Morris, John X. and Ren, Xiang and Swayamdipta, Swabha},
  booktitle = {Advances in Neural Information Processing Systems (NeurIPS)},
  year      = {2025}
}

@inproceedings{hu2026elf,
  title     = {{ELF}: Embedded Language Flows},
  author    = {Hu, Keya and Qiu, Linlu and Lu, Yiyang and Zhao, Hanhong and Li, Tianhong and Kim, Yoon and Andreas, Jacob and He, Kaiming},
  booktitle = {Advances in Neural Information Processing Systems (NeurIPS)},
  year      = {2026},
}

@inproceedings{luo2026memorization,
  title     = {Characterizing Memorization in Diffusion Language Models: Generalized Extraction and Sampling Effects},
  author    = {Luo, Xiaoyu and Yu, Wenrui and Li, Qiongxiu and Bjerva, Johannes},
  booktitle = {Advances in Neural Information Processing Systems (NeurIPS)},
  year      = {2026},
}

@inproceedings{carlini2021extracting,
  title     = {Extracting Training Data from Large Language Models},
  author    = {Carlini, Nicholas and Tram{\`e}r, Florian and Wallace, Eric and Jagielski, Matthew and Herbert-Voss, Ariel and Lee, Katherine and Roberts, Adam and Brown, Tom and Song, Dawn and Erlingsson, {\'U}lfar and Oprea, Alina and Raffel, Colin},
  booktitle = {30th USENIX Security Symposium (USENIX Security 21)},
  pages     = {2633--2650},
  year      = {2021}
}

@article{du2026decoder,
  title   = {What Simple Readouts Miss in Continuous Language Diffusion},
  author  = {Du, Zhicheng and Ma, Lan},
  journal = {arXiv preprint arXiv:2606.08810},
  year    = {2026}
}

@inproceedings{gong2023diffuseq,
  title     = {{DiffuSeq}: Sequence to Sequence Text Generation with Diffusion Models},
  author    = {Gong, Shansan and Li, Mukai and Feng, Jiangtao and Wu, Zhiyong and Kong, Lingpeng},
  booktitle = {International Conference on Learning Representations (ICLR)},
  year      = {2023},
  note      = {arXiv:2210.08933}
}

@inproceedings{li2022diffusionlm,
  title     = {Diffusion-{LM} Improves Controllable Text Generation},
  author    = {Li, Xiang Lisa and Thickstun, John and Gulrajani, Ishaan and Liang, Percy and Hashimoto, Tatsunori B.},
  booktitle = {Advances in Neural Information Processing Systems (NeurIPS)},
  year      = {2022},
  note      = {arXiv:2205.14217}
}

@inproceedings{lovelace2023latent,
  title     = {Latent Diffusion for Language Generation},
  author    = {Lovelace, Justin and Kishore, Varsha and Wan, Chao and Shekhtman, Eliot and Weinberger, Kilian Q.},
  booktitle = {Advances in Neural Information Processing Systems (NeurIPS)},
  year      = {2023},
  note      = {arXiv:2212.09462}
}

@inproceedings{gulrajani2023likelihood,
  title     = {Likelihood-Based Diffusion Language Models},
  author    = {Gulrajani, Ishaan and Hashimoto, Tatsunori B.},
  booktitle = {Advances in Neural Information Processing Systems (NeurIPS)},
  year      = {2023},
  note      = {arXiv:2305.18619}
}

@inproceedings{nie2025llada,
  title     = {Large Language Diffusion Models},
  author    = {Nie, Shen and Zhu, Fengqi and You, Zebin and Zhang, Xiaolu and Ou, Jingyang and Hu, Jun and Zhou, Jun and Lin, Yankai and Wen, Ji-Rong and Li, Chongxuan},
  booktitle = {Advances in Neural Information Processing Systems (NeurIPS)},
  year      = {2025},
  note      = {arXiv:2502.09992}
}

@inproceedings{lipman2023flow,
  title     = {Flow Matching for Generative Modeling},
  author    = {Lipman, Yaron and Chen, Ricky T. Q. and Ben-Hamu, Heli and Nickel, Maximilian and Le, Matt},
  booktitle = {International Conference on Learning Representations (ICLR)},
  year      = {2023},
  note      = {arXiv:2210.02747}
}

@inproceedings{peebles2023dit,
  title     = {Scalable Diffusion Models with Transformers},
  author    = {Peebles, William and Xie, Saining},
  booktitle = {IEEE/CVF International Conference on Computer Vision (ICCV)},
  pages     = {4195--4205},
  year      = {2023}
}

@article{mityagin2020zero,
  title   = {The Zero Set of a Real Analytic Function},
  author  = {Mityagin, Boris S.},
  journal = {Mathematical Notes},
  volume  = {107},
  number  = {3},
  pages   = {529--530},
  year    = {2020},
  doi     = {10.1134/S0001434620030189}
}

@article{mccrory1997algebraically,
  title   = {Algebraically Constructible Functions},
  author  = {McCrory, Clint and Parusi{\'n}ski, Adam},
  journal = {Annales Scientifiques de l'{\'E}cole Normale Sup{\'e}rieure},
  volume  = {30},
  number  = {4},
  pages   = {527--552},
  year    = {1997},
  doi     = {10.1016/S0012-9593(97)89930-2}
}

@article{marquardt1963algorithm,
  title   = {An Algorithm for Least-Squares Estimation of Nonlinear Parameters},
  author  = {Marquardt, Donald W.},
  journal = {Journal of the Society for Industrial and Applied Mathematics},
  volume  = {11},
  number  = {2},
  pages   = {431--441},
  year    = {1963},
  doi     = {10.1137/0111030}
}

@article{zou2023universal,
  title   = {Universal and Transferable Adversarial Attacks on Aligned Language Models},
  author  = {Zou, Andy and Wang, Zifan and Carlini, Nicholas and Nasr, Milad and Kolter, J. Zico and Fredrikson, Matt},
  journal = {arXiv preprint arXiv:2307.15043},
  year    = {2023}
}

@inproceedings{brunner2020identifiability,
  title     = {On Identifiability in Transformers},
  author    = {Brunner, Gino and Liu, Yang and Pascual, Dami{\'a}n and Richter, Oliver and Ciaramita, Massimiliano and Wattenhofer, Roger},
  booktitle = {International Conference on Learning Representations (ICLR)},
  year      = {2020},
  note      = {arXiv:1908.04211}
}

@article{noorbakhsh2026defense,
  title   = {Defense Against Prompt Inversion Attacks: An Information-Theoretic Approach for {LLM} Collaborative Inference},
  author  = {Noorbakhsh, Sayedeh Leila and Khalili, Hossein and Sehatbakhsh, Nader},
  journal = {arXiv preprint arXiv:2606.11592},
  year    = {2026}
}

@inproceedings{xiong2020layer,
  title     = {On Layer Normalization in the Transformer Architecture},
  author    = {Xiong, Ruibin and Yang, Yunchang and He, Di and Zheng, Kai and Zheng, Shuxin and Xing, Chen and Zhang, Huishuai and Lan, Yanyan and Wang, Liwei and Liu, Tieyan},
  booktitle = {Proceedings of the 37th International Conference on Machine Learning (ICML)},
  series    = {PMLR},
  volume    = {119},
  pages     = {10524--10533},
  year      = {2020}
}

@article{touvron2023llama,
  title   = {{LLaMA}: Open and Efficient Foundation Language Models},
  author  = {Touvron, Hugo and Lavril, Thibaut and Izacard, Gautier and Martinet, Xavier and Lachaux, Marie-Anne and Lacroix, Timoth{\'e}e and Rozi{\`e}re, Baptiste and Goyal, Naman and Hambro, Eric and Azhar, Faisal and Rodriguez, Aurelien and Joulin, Armand and Grave, Edouard and Lample, Guillaume},
  journal = {arXiv preprint arXiv:2302.13971},
  year    = {2023}
}

@inproceedings{guo2026cola,
  title     = {Continuous Latent Diffusion Language Model},
  author    = {Guo, Hongcan and Zhao, Qinyu and Zhao, Yian and Nie, Shen and Zhu, Rui and Guo, Qiushan and Wang, Feng and Yang, Tao and Zhao, Hengshuang and Wei, Guoqiang and Zeng, Yan},
  booktitle = {Advances in Neural Information Processing Systems (NeurIPS)},
  year      = {2026},
  note      = {arXiv:2605.06548}
}

@article{chen2026langflow,
  title   = {{LangFlow}: Continuous Diffusion Rivals Discrete in Language Modeling},
  author  = {Chen, Yuxin and Liang, Chumeng and Sui, Hangke and Guo, Ruihan and Cheng, Chaoran and You, Jiaxuan and Liu, Ge},
  journal = {arXiv preprint arXiv:2604.11748},
  year    = {2026}
}

@article{kang2017neurosurgeon,
  title={Neurosurgeon: Collaborative intelligence between the cloud and mobile edge},
  author={Kang, Yiping and Hauswald, Johann and Gao, Cao and Rovinski, Austin and Mudge, Trevor and Mars, Jason and Tang, Lingjia},
  journal={ACM SIGARCH Computer Architecture News},
  volume={45},
  number={1},
  pages={615--629},
  year={2017},
  publisher={ACM, New York, NY, USA}
}

@inproceedings{borzunov2023petals,
  title={Petals: Collaborative inference and fine-tuning of large models},
  author={Borzunov, Alexander and Baranchuk, Dmitry and Dettmers, Tim and Riabinin, Maksim and Belkada, Younes and Chumachenko, Artem and Samygin, Pavel and Raffel, Colin},
  booktitle={Proceedings of the 61st Annual Meeting of the Association for Computational Linguistics (Volume 3: System Demonstrations)},
  pages={558--568},
  year={2023}
}

@inproceedings{casper2024black,
  title={Black-box access is insufficient for rigorous ai audits},
  author={Casper, Stephen and Ezell, Carson and Siegmann, Charlotte and Kolt, Noam and Curtis, Taylor Lynn and Bucknall, Benjamin and Haupt, Andreas and Wei, Kevin and Scheurer, J{\'e}r{\'e}my and Hobbhahn, Marius and others},
  booktitle={Proceedings of the 2024 ACM Conference on Fairness, Accountability, and Transparency},
  pages={2254--2272},
  year={2024}
}

@article{marks2025auditing,
  title={Auditing language models for hidden objectives},
  author={Marks, Samuel and Treutlein, Johannes and Bricken, Trenton and Lindsey, Jack and Marcus, Jonathan and Mishra-Sharma, Siddharth and Ziegler, Daniel and Ameisen, Emmanuel and Batson, Joshua and Belonax, Tim and others},
  journal={arXiv preprint arXiv:2503.10965},
  year={2025}
}

@inproceedings{goldowsky2025detecting,
  title={Detecting strategic deception with linear probes},
  author={Goldowsky-Dill, Nicholas and Chughtai, Bilal and Heimersheim, Stefan and Hobbhahn, Marius},
  booktitle={Forty-second International Conference on Machine Learning},
  year={2025}
}

@book{evans2015measure,
  title     = {Measure Theory and Fine Properties of Functions},
  author    = {Evans, Lawrence C. and Gariepy, Ronald F.},
  edition   = {Revised},
  publisher = {CRC Press},
  year      = {2015}
}

@book{axler2020mira,
  title     = {Measure, Integration \& Real Analysis},
  author    = {Axler, Sheldon},
  series    = {Graduate Texts in Mathematics},
  volume    = {282},
  publisher = {Springer},
  year      = {2020}
}

@book{axler2024ladr,
  title     = {Linear Algebra Done Right},
  author    = {Axler, Sheldon},
  edition   = {4th},
  series    = {Undergraduate Texts in Mathematics},
  publisher = {Springer},
  year      = {2024}
}

@book{abbott2015understanding,
  title     = {Understanding Analysis},
  author    = {Abbott, Stephen},
  edition   = {2nd},
  series    = {Undergraduate Texts in Mathematics},
  publisher = {Springer},
  year      = {2015}
}

@book{rudin1976principles,
  title     = {Principles of Mathematical Analysis},
  author    = {Rudin, Walter},
  edition   = {3rd},
  publisher = {McGraw-Hill},
  year      = {1976}
}

@book{rudin1987real,
  title     = {Real and Complex Analysis},
  author    = {Rudin, Walter},
  edition   = {3rd},
  publisher = {McGraw-Hill},
  year      = {1987}
}

@book{munkres2000topology,
  title     = {Topology},
  author    = {Munkres, James R.},
  edition   = {2nd},
  publisher = {Prentice Hall},
  year      = {2000}
}

@book{lee2011topological,
  title     = {Introduction to Topological Manifolds},
  author    = {Lee, John M.},
  edition   = {2nd},
  series    = {Graduate Texts in Mathematics},
  volume    = {202},
  publisher = {Springer},
  year      = {2011}
}

@book{krantz2002primer,
  title     = {A Primer of Real Analytic Functions},
  author    = {Krantz, Steven G. and Parks, Harold R.},
  edition   = {2nd},
  publisher = {Birkh{\"a}user},
  year      = {2002}
}

@article{bierstone1988semianalytic,
  title   = {Semianalytic and Subanalytic Sets},
  author  = {Bierstone, Edward and Milman, Pierre D.},
  journal = {Publications Math{\'e}matiques de l'IH{\'E}S},
  volume  = {67},
  pages   = {5--42},
  year    = {1988}
}

@article{hardt1975stratification,
  title   = {Stratification of Real Analytic Mappings and Images},
  author  = {Hardt, Robert M.},
  journal = {Inventiones Mathematicae},
  volume  = {28},
  pages   = {193--208},
  year    = {1975}
}

@article{lojasiewicz1964triangulation,
  title   = {Triangulation of Semi-Analytic Sets},
  author  = {{\L}ojasiewicz, Stanis{\l}aw},
  journal = {Annali della Scuola Normale Superiore di Pisa, Classe di Scienze (3)},
  volume  = {18},
  number  = {4},
  pages   = {449--474},
  year    = {1964}
}

@book{hatcher2002algebraic,
  title     = {Algebraic Topology},
  author    = {Hatcher, Allen},
  publisher = {Cambridge University Press},
  year      = {2002}
}

@article{oord2018representation,
  title   = {Representation Learning with Contrastive Predictive Coding},
  author  = {van den Oord, Aaron and Li, Yazhe and Vinyals, Oriol},
  journal = {arXiv preprint arXiv:1807.03748},
  year    = {2018}
}

@article{sahoo2024simple,
  title={Simple and effective masked diffusion language models},
  author={Sahoo, Subham S and Arriola, Marianne and Schiff, Yair and Gokaslan, Aaron and Marroquin, Edgar and Chiu, Justin T and Rush, Alexander and Kuleshov, Volodymyr},
  journal={Advances in Neural Information Processing Systems},
  volume={37},
  pages={130136--130184},
  year={2024}
}

@inproceedings{austin2021structured,
  title     = {Structured Denoising Diffusion Models in Discrete State-Spaces},
  author    = {Austin, Jacob and Johnson, Daniel D. and Ho, Jonathan and Tarlow, Daniel and van den Berg, Rianne},
  booktitle = {Advances in Neural Information Processing Systems (NeurIPS)},
  year      = {2021}
}

@inproceedings{lou2024discrete,
  title     = {Discrete Diffusion Modeling by Estimating the Ratios of the Data Distribution},
  author    = {Lou, Aaron and Meng, Chenlin and Ermon, Stefano},
  booktitle = {International Conference on Machine Learning (ICML)},
  year      = {2024},
  note      = {arXiv:2310.16834}
}

@article{ye2025dream,
  title   = {Dream 7B: Diffusion Large Language Models},
  author  = {Ye, Jiacheng and Xie, Zhihui and Zheng, Lin and Gao, Jiahui and Wu, Zirui and Jiang, Xin and Li, Zhenguo and Kong, Lingpeng},
  journal = {arXiv preprint arXiv:2508.15487},
  year    = {2025}
}

@inproceedings{arriola2025block,
  title     = {Block Diffusion: Interpolating Between Autoregressive and Diffusion Language Models},
  author    = {Arriola, Marianne and Gokaslan, Aaron and Chiu, Justin T. and Yang, Zhihan and Qi, Zhixuan and Han, Jiaqi and Sahoo, Subham Sekhar and Kuleshov, Volodymyr},
  booktitle = {International Conference on Learning Representations (ICLR)},
  year      = {2025},
  note      = {arXiv:2503.09573}
}

@article{he2022diffusionbert,
  title   = {DiffusionBERT: Improving Generative Masked Language Models with Diffusion Models},
  author  = {He, Zhengfu and Sun, Tianxiang and Wang, Kuanning and Huang, Xuanjing and Qiu, Xipeng},
  journal = {arXiv preprint arXiv:2211.15029},
  year    = {2022}
}

@article{cheng2025sdar,
  title   = {SDAR: A Synergistic Diffusion-AutoRegression Paradigm for Scalable Sequence Generation},
  author  = {Cheng, Shuang and Bian, Yihan and Liu, Dawei and Zhang, Linfeng and Yao, Qian and Tian, Zhongbo and Wang, Wenhai and Guo, Qipeng and Chen, Kai and Qi, Biqing and Zhou, Bowen},
  journal = {arXiv preprint arXiv:2510.06303},
  year    = {2025}
}

@article{diffusiongemma2026,
  title   = {DiffusionGemma Technical Report},
  author  = {{DiffusionGemma Team}},
  journal = {arXiv preprint arXiv:2608.00146},
  year    = {2026}
}

@article{zheng2023rdm,
  title   = {A Reparameterized Discrete Diffusion Model for Text Generation},
  author  = {Zheng, Lin and Yuan, Jianbo and Yu, Lei and Kong, Lingpeng},
  journal = {arXiv preprint arXiv:2302.05737},
  year    = {2023},
  note    = {COLM 2024}
}

@article{zhou2023diffusionnat,
  title   = {Diffusion-NAT: Self-Prompting Discrete Diffusion for Non-Autoregressive Text Generation},
  author  = {Zhou, Kun and Li, Yifan and Zhao, Wayne Xin and Wen, Ji-Rong},
  journal = {arXiv preprint arXiv:2305.04044},
  year    = {2023}
}

@article{tae2025tess2,
  title   = {TESS 2: A Large-Scale Generalist Diffusion Language Model},
  author  = {Tae, Jaesung and Ivison, Hamish and Kumar, Sachin and Cohan, Arman},
  journal = {arXiv preprint arXiv:2502.13917},
  year    = {2025},
  note    = {ACL 2025}
}

@article{han2022ssdlm,
  title   = {SSD-LM: Semi-autoregressive Simplex-based Diffusion Language Model for Text Generation and Modular Control},
  author  = {Han, Xiaochuang and Kumar, Sachin and Tsvetkov, Yulia},
  journal = {arXiv preprint arXiv:2210.17432},
  year    = {2022},
  note    = {ACL 2023}
}

@article{gao2022difformer,
  title   = {Empowering Diffusion Models on the Embedding Space for Text Generation},
  author  = {Gao, Zhujin and Guo, Junliang and Tan, Xu and Zhu, Yongxin and Zhang, Fang and Bian, Jiang and Xu, Linli},
  journal = {arXiv preprint arXiv:2212.09412},
  year    = {2022},
  note    = {NAACL 2024}
}

@article{ye2023dinoiser,
  title   = {DINOISER: Diffused Conditional Sequence Learning by Manipulating Noises},
  author  = {Ye, Jiasheng and Zheng, Zaixiang and Bao, Yu and Qian, Lihua and Wang, Mingxuan},
  journal = {arXiv preprint arXiv:2302.10025},
  year    = {2023},
  note    = {TACL}
}

@article{yuan2022seqdiffuseq,
  title   = {SeqDiffuSeq: Text Diffusion with Encoder-Decoder Transformers},
  author  = {Yuan, Hongyi and Yuan, Zheng and Tan, Chuanqi and Huang, Fei and Huang, Songfang},
  journal = {arXiv preprint arXiv:2212.10325},
  year    = {2022}
}

@article{dwork2014algorithmic,
  title   = {The Algorithmic Foundations of Differential Privacy},
  author  = {Dwork, Cynthia and Roth, Aaron},
  journal = {Foundations and Trends in Theoretical Computer Science},
  volume  = {9},
  number  = {3--4},
  pages   = {211--407},
  year    = {2014}
}

@article{gao2020pile,
  title   = {The {P}ile: An 800{GB} Dataset of Diverse Text for Language Modeling},
  author  = {Gao, Leo and Biderman, Stella and Black, Sid and Golding, Laurence and Hoppe, Travis and Foster, Charles and Phang, Jason and He, Horace and Thite, Anish and Nabeshima, Noa and Presser, Shawn and Leahy, Connor},
  journal = {arXiv preprint arXiv:2101.00027},
  year    = {2020}
}

@inproceedings{narayan2018xsum,
  title     = {Don't Give Me the Details, Just the Summary! {T}opic-Aware Convolutional Neural Networks for Extreme Summarization},
  author    = {Narayan, Shashi and Cohen, Shay B. and Lapata, Mirella},
  booktitle = {Proceedings of the 2018 Conference on Empirical Methods in Natural Language Processing},
  pages     = {1797--1807},
  year      = {2018}
}

@misc{conover2023dolly,
  title        = {Free {D}olly: Introducing the World's First Truly Open Instruction-Tuned {LLM}},
  author       = {Conover, Mike and Hayes, Matt and Mathur, Ankit and Xie, Jianwei and Wan, Jun and Shah, Sam and Ghodsi, Ali and Wendell, Patrick and Zaharia, Matei and Xin, Reynold},
  howpublished = {Databricks blog, April 12, 2023},
  year         = {2023},
  url          = {https://www.databricks.com/blog/2023/04/12/dolly-first-open-commercially-viable-instruction-tuned-llm}
}
\bibliographystyle{plainnat}

\newpage
\appendix
\onecolumn
\raggedbottom

\paragraph{Appendix overview.}
The appendix is almost self-contained: every non-trivial step is proved, and only results found in reference textbooks and in a few research articles are cited. \Cref{app:prelim} fixes the conventions and collects the tools. \Cref{app:proof} proves Theorem~\ref{thm:main}, following the ideas of the sketch in \Cref{sec:statement}. \Cref{app:training} extends it to every call of a sampler and to trained weights, and proves \Cref{cor:sampling,cor:training}. \Cref{app:models} describes the attacked models, \Cref{app:impl} gives the details of the experiments and additional results, and \Cref{sec:discrete} proves Theorem~\ref{thm:discrete-main}, on discrete noise.

\paragraph{Conventions.}
A set $S\subseteq\R^m$ is \emph{null} if it is contained in a Borel set of Lebesgue measure zero; ``almost every'' means outside a null set. Lebesgue measure $\mathcal L$ is complete, so every subset of a null set is measurable and null. This definition is equivalent to having outer measure zero, that is, to being covered, for every $\epsilon>0$, by countably many open boxes of total volume less than $\epsilon$. Indeed, if $S$ has outer measure zero, let $O_n$ be the union of such a cover of total volume less than $1/n$; each $O_n$ is open and contains $S$, so $S'=\bigcap_nO_n$ is a Borel set containing $S$ with $\mathcal L(S')\le\mathcal L(O_n)<1/n$ for every $n$, hence $\mathcal L(S')=0$. Conversely, a subset of a Borel set of measure zero has outer measure zero by monotonicity \citep[2.2, 2.71]{axler2020mira}. Matrix norms are Frobenius norms, and $\R^{J\times s}$ is identified with $\R^k$, $k=Js$. A random vector has a \emph{density} if its law is absolutely continuous with respect to $\mathcal L$.

\begin{center}
\small
\begin{tabular}{@{}ll@{}}
\toprule
Symbol & Meaning \\
\midrule
$p,q,a,b\in\mathcal P$ & prompts with $P$ tokens, from a countable set with distinct encodings \\
$P,\ J$ & number of prompt rows and of generated rows \\
$d,\ d_z$ & width of the denoiser and of the noisy input \\
$z,\ z'\in\R^{J\times d_z}$ & reference and comparison noisy inputs of the observed call \\
$A_p,\ M,\ b$ & prompt rows, and the matrix and bias that carry $z$ into the denoiser, \eqref{eq:rows} \\
$s,\ k$ & rank of $M$ (in \Cref{app:training}, its generic value); $k=Js$ \\
$\theta=(\theta_{\mathrm{in}},\lambda)$ & all trainable weights: input layer and the rest, $\lambda\in\R^m$ \\
$\Hl(p,z)$ & prompt and generated rows after $\ell$ blocks of the observed call \\
$u,\ u'\in\R^{J\times s}$ & reduced noisy inputs (\Cref{lem:reduction}) \\
$F_a,\ D_{ab}$ & hidden state as a function of $u$ (\Cref{def:state}); sets of matching noises (\Cref{thm:fixed}) \\
$V,\ \Phi_a(V)$ & direction of the noise; prompt rows of the frozen network (\Cref{def:direction,def:frozen}) \\
$E_{ab}$ & null sets off which the parity of $\chi(D_{ab})$ is constant (proof of \Cref{thm:fixed}) \\
$w,\ \eta,\ \theta_{\mathrm{end}}$ & random initial weights; base learning rate; trained weights (\Cref{app:optimizers}) \\
$\mathcal L,\ \chi$ & Lebesgue measure; Euler characteristic \\
\bottomrule
\end{tabular}
\end{center}

\section{Tools}
\label{app:prelim}

This section collects the tools used in \Cref{app:proof,app:training}. Definitions and theorems without a proof are cited from the literature; the others are proved here.

\subsection{Real-analytic functions}

\begin{adefinition}[Real-analytic functions, {\citealp[§2.2]{krantz2002primer}}]
\label{def:analytic}
Let $U\subseteq\R^n$ be open. A function $f:U\to\R$ is \emph{real-analytic} if every $x_0\in U$ has a neighbourhood on which $f$ equals a convergent power series centred at $x_0$. A map with values in $\R^k$ is real-analytic if each of its components is.
\end{adefinition}

\begin{alemma}[Closure and Transformer building blocks]
\label{prop:closure}
(a) Sums, products and compositions of real-analytic functions are real-analytic, and so are quotients whose denominator does not vanish. Polynomials, $\exp$, $\tanh$, $\operatorname{erf}$ and $x\mapsto x^{-1/2}$ on $(0,\infty)$ are real-analytic \citep[§1.1, §2.2]{krantz2002primer}.
(b) Consequently, the following are real-analytic: softmax on $\R^n$; RMSNorm and LayerNorm with $\varepsilon>0$, as functions of the input and the parameters; SiLU and GELU.
\end{alemma}
\begin{proof}[Proof of (b)]
Every claim follows from (a), and a map with values in a product space is analytic when each component is, so it suffices to check one component at a time.

\emph{Softmax.} For $x\in\R^n$, $\operatorname{softmax}_i(x)=e^{x_i}/\sum_{j=1}^ne^{x_j}$. The numerator is $\exp$ composed with the linear map $x\mapsto x_i$, hence analytic. The denominator is a finite sum of such functions, hence analytic, and it is strictly positive on all of $\R^n$ because every term is. By (a) the quotient is analytic on $\R^n$.

\emph{RMSNorm.} With gain $\gamma\in\R^d$ and $\varepsilon>0$, the $i$-th component is $\gamma_ix_ih(x)$, where $h=\varphi\circ r$, $r(x)=\|x\|_2^2/d+\varepsilon$ and $\varphi(t)=t^{-1/2}$. The map $r$ is a polynomial with values in $[\varepsilon,\infty)\subset(0,\infty)$, because $\varepsilon>0$. Since $\varphi$ is analytic on the open set $(0,\infty)$, $h$ is analytic on $\R^d$, and so is $\gamma_ix_ih(x)$ in $(x,\gamma)$. The hypothesis $\varepsilon>0$ cannot be dropped: for $\varepsilon=0$, $r(0)=0$, and $x\mapsto x/\|x\|$ is not even continuous at $0$.

\emph{LayerNorm.} Let $P_0=I-\frac1d\mathbf 1\mathbf 1^\top$, the linear map that subtracts the mean. With parameters $\gamma,\beta\in\R^d$, the $i$-th component is $\gamma_i(P_0x)_i\,\varphi(\|P_0x\|^2/d+\varepsilon)+\beta_i$. The argument of $\varphi$ is a polynomial with values in $[\varepsilon,\infty)$, so the argument for RMSNorm applies verbatim.

\emph{SiLU and GELU.} $\operatorname{SiLU}(x)=x\sigma(x)$ with $\sigma(x)=1/(1+e^{-x})$; the denominator is analytic and at least one, so $\sigma$ and SiLU are analytic on $\R$. $\operatorname{GELU}(x)=x\Phi(x)$ with $\Phi(x)=\frac12(1+\operatorname{erf}(x/\sqrt2))$; $\operatorname{erf}$ is analytic, its Taylor series at $0$ having infinite radius of convergence, so $\Phi$ and GELU are analytic on $\R$. The $\tanh$ approximation of GELU, $\frac12x\big(1+\tanh(\sqrt{2/\pi}(x+0.044715x^3))\big)$, is analytic by the same argument. Applied entrywise to a vector or a matrix, these activations remain analytic, since each output coordinate depends on one input coordinate only.

\emph{ReLU is not analytic.} If $\operatorname{ReLU}(x)=\max(x,0)$ were analytic on the connected open set $\R$, its zero set would contain $(-\infty,0]$, which is not null, so by \Cref{thm:zeroset} it would vanish identically, contradicting $\operatorname{ReLU}(1)=1$. This is why a frozen encoder with ReLU, such as that of T5, must enter the model only through the fixed datum $C(p)$ (\Cref{prop:analytic}).
\end{proof}

\begin{atheorem}[Zero sets of analytic functions, {\citealp{mityagin2020zero}}]
\label{thm:zeroset}
Let $U\subseteq\R^n$ be open and connected, and let $f:U\to\R$ be real-analytic and not identically zero. Then $\{f=0\}$ is null.
\end{atheorem}

\noindent In practice it suffices to exhibit a \emph{witness}: one point at which $f\neq0$.

\subsection{Null sets under smooth maps}

\begin{alemma}[Lipschitz maps and null sets, {\citealp[§2.4]{evans2015measure}; \citealp[ch.~7]{rudin1987real}}]
\label{lem:lipschitz}
Let $U,V\subseteq\R^N$ be open, in the same dimension $N$, and let $\Psi:U\to V$ be locally Lipschitz. If $S\subseteq U$ is null, then $\Psi(S)$ is null.
\end{alemma}

\begin{alemma}[$C^1$ maps are locally Lipschitz]
\label{lem:c1lip}
If $\Psi:U\to\R^N$ is $C^1$ on an open set $U$, then for every closed ball $\bar B\subseteq U$ there is $M<\infty$ with $\|\Psi(x)-\Psi(y)\|\le M\|x-y\|$ for all $x,y\in\bar B$.
\end{alemma}
\begin{proof}
By the Heine--Borel theorem \citep[2.41]{rudin1976principles}, $\bar B$ is compact. Since $\Psi$ is $C^1$, $x\mapsto D\Psi(x)$ is continuous, and so is $x\mapsto\|D\Psi(x)\|$, the operator norm being continuous. By the extreme value theorem \citep[4.16]{rudin1976principles} this function attains a maximum $M<\infty$ on $\bar B$.

Let $x_0$ and $r$ be the centre and the radius of $\bar B$, let $x,y\in\bar B$ and $t\in[0,1]$. By the triangle inequality and $t,1-t\ge0$,
\[
\|(1-t)x+ty-x_0\|\le(1-t)\|x-x_0\|+t\|y-x_0\|\le r,
\]
so the segment from $x$ to $y$ lies in $\bar B$: the ball is convex. Let $\gamma(t)=x+t(y-x)$ and $g(t)=\Psi(\gamma(t))$ for $t\in[0,1]$. By the chain rule, $g'(t)=D\Psi(\gamma(t))(y-x)$, which is continuous in $t$. By the fundamental theorem of calculus \citep[7.5.1]{abbott2015understanding}, applied to each component, and since the integral of a vector-valued function is defined componentwise \citep[6.23]{rudin1976principles},
\[
\Psi(y)-\Psi(x)=\int_0^1g'(t)\,dt .
\]
For every $t$, $\gamma(t)\in\bar B$ by convexity, so $\|g'(t)\|\le\|D\Psi(\gamma(t))\|\,\|y-x\|\le M\|y-x\|$. By \citet[6.25]{rudin1976principles},
\[
\|\Psi(y)-\Psi(x)\|=\Big\|\int_0^1g'(t)\,dt\Big\|\le\int_0^1\|g'(t)\|\,dt\le M\|y-x\| .
\]
Every $x_0\in U$ has a closed ball $\bar B(x_0,r)\subseteq U$, because $U$ is open, so $\Psi$ is locally Lipschitz.
\end{proof}

\begin{alemma}[Preimages where $\det\neq0$]
\label{lem:preimage-open}
Let $\Psi:U\to\R^N$ be $C^1$ on an open set $U$, and let $W\subseteq U$ be open with $\det D\Psi\neq0$ on $W$. Then $\Psi$ has local $C^1$ inverses on $W$, and $\Psi^{-1}(S)\cap W$ is null for every null set $S\subseteq\R^N$.
\end{alemma}
\begin{proof}
Fix $a\in W$. Since $\det D\Psi(a)\neq0$, the inverse function theorem \citep[9.24]{rudin1976principles} gives open sets $U_a\ni a$ and $V_a\ni\Psi(a)$ such that $\Psi:U_a\to V_a$ is bijective with a $C^1$ inverse $\Phi_a:V_a\to U_a$. We may assume $U_a\subseteq W$: otherwise replace $U_a$ by $U_a\cap W$, $V_a$ by $\Psi(U_a\cap W)=\Phi_a^{-1}(U_a\cap W)$, which is open as the preimage of an open set under a continuous map, and $\Phi_a$ by its restriction.

Let $S\subseteq\R^N$ be null. If $x\in U_a$ and $\Psi(x)\in S$, then $\Psi(x)\in S\cap V_a$ and $x=\Phi_a(\Psi(x))$; conversely, if $y\in S\cap V_a$, then $\Phi_a(y)\in U_a$ and $\Psi(\Phi_a(y))=y\in S$. Hence
\[
\Psi^{-1}(S)\cap U_a=\Phi_a(S\cap V_a).
\]
The set $S\cap V_a\subseteq S$ is null \citep[2.5]{axler2020mira}, and $\Phi_a$ is $C^1$, hence locally Lipschitz (\Cref{lem:c1lip}), so $\Phi_a(S\cap V_a)$ is null by \Cref{lem:lipschitz}.

It remains to pass from the sets $U_a$ to $W$ with countably many of them. The balls $B(q,\rho)$ with $q\in\mathbb Q^N$ and rational $\rho>0$ form a countable family. Let $x\in W$, and let $\epsilon>0$ with $B(x,\epsilon)\subseteq U_x$. Choose a rational $\rho\in(0,\epsilon/2)$ and, coordinate by coordinate \citep[1.4.3]{abbott2015understanding}, $q\in\mathbb Q^N$ with $\|q-x\|<\rho$. Then $x\in B(q,\rho)$, and for $y\in B(q,\rho)$, $\|y-x\|\le\|y-q\|+\|q-x\|<2\rho<\epsilon$, so $B(q,\rho)\subseteq U_x$. Let $\mathcal B$ be the countable family of rational balls contained in at least one $U_a$, and for each $B\in\mathcal B$ choose one such $U_{a(B)}$. Enumerating $\mathcal B$ as $B_1,B_2,\dots$ and writing $a_k=a(B_k)$, the sets $U_{a_k}$ cover $W$ and are contained in it, so
\[
\Psi^{-1}(S)\cap W=\bigcup_{k\ge1}\big(\Psi^{-1}(S)\cap U_{a_k}\big)
\]
is a countable union of null sets, hence null \citep[2.8]{axler2020mira}.
\end{proof}

\begin{alemma}[Preimages when $\det\neq0$ almost everywhere]
\label{lem:preimage}
Let $G\subseteq\R^m$ be open with null complement, and let $\Psi:G\to\R^m$ be $C^1$ with $\det D\Psi\neq0$ almost everywhere on $G$. Then $\Psi^{-1}(S)$ is null for every null set $S\subseteq\R^m$. If $x$ is a random vector in $\R^m$ with a density, then $\Pr\big(x\in G,\ \Psi(x)\in S\big)=0$.
\end{alemma}
\begin{proof}
Let $W=\{x\in G:\det D\Psi(x)\neq0\}$. The map $x\mapsto\det D\Psi(x)$ is continuous, since $D\Psi$ is continuous and the determinant is a polynomial in the entries, so $W$ is open. Now
\[
\Psi^{-1}(S)\subseteq\big(\Psi^{-1}(S)\cap W\big)\cup\{x\in G:\det D\Psi(x)=0\}.
\]
The first set is null by \Cref{lem:preimage-open}, applied with $U=G$, and the second by hypothesis, so $\Psi^{-1}(S)$ is null \citep[2.5, 2.8]{axler2020mira}. For the probability, $S$ need not be Borel, but it is contained in a Borel set $S'$ with $\mathcal L(S')=0$. Since $\Psi$ is continuous on the open set $G$, $\Psi^{-1}(S')$ is Borel, and it is null by the first part. If $x$ has density $h$,
\[
\Pr\big(x\in G,\ \Psi(x)\in S\big)\le\Pr\big(x\in\Psi^{-1}(S')\big)=\int_{\Psi^{-1}(S')}h\,d\mathcal L=0,
\]
because the integral over a null set is zero.
\end{proof}

\subsection{Topology and Euler characteristic}

\begin{adefinition}[Homeomorphism, {\citealp[§18]{munkres2000topology}}]
\label{def:homeo}
Let $X$ and $Y$ be subsets of Euclidean spaces. A map $h:X\to Y$ is a \emph{homeomorphism} if it is bijective, continuous, and its inverse is continuous. For example, $x\mapsto x^3$ is a homeomorphism of $\R$; the map $t\mapsto(\cos t,\sin t)$ from $[0,2\pi)$ onto the unit circle is a continuous bijection but not a homeomorphism, because its inverse is not continuous at $(1,0)$.
\end{adefinition}

\begin{adefinition}[Proper map, {\citealp[ch.~4]{lee2011topological}}]
\label{def:proper}
A continuous map $f:Z\to X$ is \emph{proper} if $f^{-1}(K)$ is compact for every compact set $K\subseteq X$.
\end{adefinition}

\begin{adefinition}[Real analytic submanifold; nonsingular space, {\citealp[§2.7]{krantz2002primer}}]
\label{def:manifold}
A set $\mathcal M\subseteq\R^N$ is a \emph{real analytic submanifold} of dimension $n$ if near each of its points it is the image of an open set $V\subseteq\R^n$ under a real-analytic map $\phi$ that is a homeomorphism onto that image and has injective derivative. These two conditions exclude crossings and cusps; a space without such singular points is called \emph{nonsingular}. For example, $\R^n$, its open subsets and the unit circle are nonsingular, while the cross $\{xy=0\}$ and the cusp $\{y^2=x^3\}$ are singular at the origin.
\end{adefinition}

\begin{adefinition}[Analytic set, {\citealp[§6.3]{krantz2002primer}}]
\label{def:analyticset}
An \emph{analytic set} is the zero set $\{x\in\R^N:F(x)=0\}$ of a real-analytic map $F:\R^N\to\R^p$. It is closed, because $F$ is continuous.
\end{adefinition}

\begin{adefinition}[Semianalytic set, {\citealp[Def.~2.1]{bierstone1988semianalytic}}]
\label{def:semianalytic}
A set $A\subseteq\R^N$ is \emph{semianalytic} if near each point it is a finite union of sets of the form $\{f_1=\dots=f_r=0,\ g_1>0,\dots,g_s>0\}$ with real-analytic $f_i,g_j$. Analytic sets are the case with equations only.
\end{adefinition}

\begin{adefinition}[Subanalytic set, dimension, {\citealp[Def.~3.1, 3.3, Rem.~3.5]{bierstone1988semianalytic}}]
\label{def:subanalytic}
A set $A\subseteq\R^N$ is \emph{subanalytic} if near each point it is the projection of a bounded semianalytic set under a projection $\R^{N+p}\to\R^N$. The projection of a semianalytic set need not be semianalytic. Boundedness matters: without it the projection need not even be subanalytic. For example, $\{(x,t):xt=1,\ \sin\pi t=0\}$ is analytic, but its projection on the $x$-axis is the set of points $1/n$, $n$ a non-zero integer, which accumulates at $0$ and is not subanalytic there. Every semianalytic set is subanalytic. A subanalytic set splits into countably many \emph{strata}, each a connected real analytic submanifold, and every bounded region meets only finitely many of them \citep{hardt1975stratification}. The \emph{dimension} $\dim A$ is the largest dimension of a stratum.
\end{adefinition}

\begin{adefinition}[Euler characteristic, {\citealp{lojasiewicz1964triangulation}; \citealp[§2.1--2.2]{hatcher2002algebraic}}]
\label{def:euler}
A compact semianalytic set $K$ is homeomorphic to a finite union of points, segments, triangles and their higher-dimensional analogues, glued along whole faces (Łojasiewicz's triangulation theorem). Its Euler characteristic $\chi(K)$ is the number of vertices, minus the number of edges, plus the number of triangles, and so on. It does not depend on the triangulation, and homeomorphic sets have the same $\chi$, because $\chi$ equals the alternating sum of the Betti numbers, which are topological invariants \citep[Thm.~2.44]{hatcher2002algebraic}.
\end{adefinition}

\noindent The proof uses only $\chi(\emptyset)=0$, $\chi(\text{point})=1$ and the invariance under homeomorphisms. For a finite set $\chi$ is the number of points, so the parity of $\chi$ extends the parity of a count to sets that are curves or surfaces. \Cref{prop:mp} is stated with the Euler characteristic with compact supports, which coincides with $\chi$ on compact sets.

\begin{atheorem}[Parity of fibres, {\citealp[Prop.~5.1]{mccrory1997algebraically}}]
\label{prop:mp}
Let $Z\subseteq\R^N$ be an analytic set, $X\subseteq\R^n$ open and connected, and $f:Z\to X$ a proper map that is the restriction of a real-analytic map. Then there is a subanalytic set $Y\subset X$ with $\dim Y<n$ such that
\[
\chi\big(f^{-1}(x)\big)\equiv\chi\big(f^{-1}(x')\big)\pmod 2\qquad\text{for all }x,x'\in X\setminus Y.
\]
\end{atheorem}

\noindent Each fibre $f^{-1}(x)$ is compact, because $f$ is proper, and is an analytic subset of $Z$, so its Euler characteristic is defined by \Cref{def:euler}.

\begin{alemma}[Lower-dimensional subanalytic sets are null]
\label{lem:subanalytic-null}
If $Y\subseteq\R^n$ is subanalytic with $\dim Y<n$, then $Y$ is null.
\end{alemma}
\begin{proof}
By \Cref{def:subanalytic}, $Y$ is the union of countably many strata, each a connected real analytic submanifold of dimension at most $\dim Y<n$. A countable union of null sets is null \citep[2.8]{axler2020mira}, so it suffices to show that a real analytic submanifold $S\subseteq\R^n$ of dimension $d\le n-1$ is null.

\emph{Step 1: a hyperplane is null.} Let $H=\R^{n-1}\times\{0\}$ and $H_k=[-k,k]^{n-1}\times\{0\}$. For every $\epsilon>0$, $H_k$ lies in the box $[-k,k]^{n-1}\times[-\epsilon,\epsilon]$, of volume $(2k)^{n-1}\cdot2\epsilon$, so $\mathcal L(H_k)=0$. Hence $H=\bigcup_kH_k$ is null, and it is closed, hence Borel.

\emph{Step 2: a piece of $S$ is null.} Fix $x\in S$. By \Cref{def:manifold} there are an open set $V\subseteq\R^d$ and a real-analytic map $\phi:V\to\R^n$ such that $U=\phi(V)$ is a neighbourhood of $x$ in $S$, that is, $U=S\cap O$ for some open $O\subseteq\R^n$. To apply \Cref{lem:lipschitz}, which needs the same dimension on both sides, add $n-d$ dummy variables: $\Phi:V\times\R^{n-d}\to\R^n$, $\Phi(x',y)=\phi(x')$. The domain is open in $\R^n$, and $\Phi$ is $C^1$, hence locally Lipschitz (\Cref{lem:c1lip}). Since $d\le n-1$, $V\times\{0\}\subseteq H$ is null by Step 1, and $\Phi(V\times\{0\})=U$. So $U$ is null by \Cref{lem:lipschitz}.

\emph{Step 3: countably many pieces cover $S$.} For every $x\in S$ take $U_x=S\cap O_x$ as in Step 2, and a rational ball $B_x$ with $x\in B_x\subseteq O_x$, as in the proof of \Cref{lem:preimage-open}. Then $S\cap B_x\subseteq U_x$ is null. There are countably many rational balls, so $S$ is a countable union of null sets $S\cap B_j$, hence null. The case $d=0$ is included: then each piece is a single point.
\end{proof}

\begin{atheorem}[Fubini for null sets, {\citealp[5.6, 5.28, 5.39, 5.40]{axler2020mira}}]
\label{thm:fubini}
Let $N\subseteq\R^a\times\R^b$ be a Borel set. Then $N$ is null if and only if, for almost every $x\in\R^a$, the section $\{y:(x,y)\in N\}$ is null.
\end{atheorem}

\noindent This is Tonelli's theorem applied to the indicator function of $N$: the Borel sets of $\R^{a+b}$ form the product $\sigma$-algebra of the Borel sets of $\R^a$ and $\R^b$, Lebesgue measure on them is the product of Lebesgue measures, and sections of sets in a product $\sigma$-algebra are measurable. Every use below is for a Borel set; for a Lebesgue-measurable set the statement would need the completed product measure.

\section{Proof of Theorem~\ref{thm:main}}
\label{app:proof}

This section proves Theorem~\ref{thm:main}. \Cref{ass:model,prop:analytic} fix the model and show that its hidden state is real-analytic. \Cref{lem:rank,lem:reduction} show that distinct prompts have distinct prompt rows for almost all input-layer weights, and reduce the noisy input to what the network sees of it. \Cref{app:fixed} is the core of the proof: for one fixed network, it makes the noise very large, counts the noises that reproduce a given hidden state, and shows that the count excludes collisions (\Cref{thm:fixed}). This needs one condition on the weights, and \Cref{app:separate} shows that standard initializations satisfy it. \Cref{app:step4} puts the two results together.

\subsection{Model and analyticity}
\label{app:model}

We fix one denoiser call. All prompts in $\mathcal P$ have the same number $P$ of tokens (\Cref{sec:injectivity}), so all the hidden states have the same shape. The input $X^0(p,z)$ has three kinds of rows: the prompt rows $A_p$, the generated rows $\mathbf 1_Jb^\top+zM$, and the control rows $R$, which encode fixed inputs such as the time and the guidance scale. The weights are $\theta=(\theta_{\mathrm{in}},\lambda)$, where $\theta_{\mathrm{in}}$ are those of the input layer and $\lambda\in\R^m$ the remaining ones. We write $X^\ell(p,z)$ for the matrix after $\ell$ blocks, and $\Hl(p,z)$ for its prompt and generated rows.

\begin{aassumption}[Model; Assumption~\ref{ass:arch} in full]
\label{ass:model}
\leavevmode
\begin{enumerate}[leftmargin=*,nosep]
\item Every block is pre-norm, $X\mapsto X+g\odot f\big(\mathrm{Norm}(X)\odot(1+a)+c\big)$, with $\mathrm{Norm}$ RMSNorm or LayerNorm with $\varepsilon>0$, and $f$ softmax attention or a feed-forward layer with real-analytic activations. Attention is bidirectional over all rows. The gate $g$ and the modulation vectors $a,c$ are trainable weights or real-analytic functions of the weights and of the time step (as in adaLN); like the control rows $R$, they do not depend on the noisy input $z$.
\item Every residual branch ends with a trainable linear map or a trainable gate $g$.
\item The input layer is affine, $\Pi(x)=xW+b^\top$, and builds both kinds of rows: $A_p=\Pi(C(p))$ and $\mathbf 1_Jb^\top+zM$. $W$ may be a product of factors (a bottleneck) or a sum of channels (self-conditioning); a time-dependent scalar factor of the call is absorbed into $M$. With self-conditioning, the input of a generated row is $z=[y,\,y_{\mathrm{sc}}]$, the noisy state and the self-conditioning channel, so $M=[W_x;\,W_s]$ stacks the two channels; a prompt row enters as $[C(p),C(p)]$ or $[C(p),0]$, so $A_p=C(p)(W_x+W_s)+\mathbf 1_Pb^\top$ or $C(p)W_x+\mathbf 1_Pb^\top$.
\item The prompt sits as encoded rows in the same sequence as the generated rows, and distinct prompts have distinct encodings.
\item The set $\mathcal P$ of prompts is countable.
\end{enumerate}
\end{aassumption}

\paragraph{Three consequences.} The following facts are not new assumptions; each follows from \Cref{ass:model}.
\begin{enumerate}[label=(\roman*),leftmargin=*,nosep]
\item The entries of $A_p$, $b$ and $M$ are polynomials in the weights, and the control rows $R$ are real-analytic in them. Indeed $A_p=C(p)W+\mathbf 1_Pb^\top$ and $M=W$ are polynomial in $b$ and in the factors or channels of $W$ (item 3), and the control rows are trainable embeddings of fixed inputs, possibly passed through a small network with analytic activations.
\item For every $p\neq q$ there is a weight setting with $A_p\neq A_q$. Some row $\delta$ of $C(p)-C(q)$ is non-zero (item 4), and $A_p-A_q=(C(p)-C(q))W$. Take $W$ with first column $\delta^\top$: the corresponding row of $A_p-A_q$ has first entry $\|\delta\|^2\neq0$. With a bottleneck $W=W_1W_2$, take $W_1$ with first column $\delta^\top$ and $W_2$ with a single one in its top-left entry. With self-conditioning, take $W_s=0$ and choose $W_x$ as above.
\item There is a weight setting at which every residual branch outputs zero: set to zero, all at once, the final linear map or the gate of every branch (item 2). These are weights of the blocks, not of the input layer, so this setting $\lambda_0$ of the remaining weights can be combined with any input-layer weights $\theta_{\mathrm{in}}$. \Cref{lem:init-separates} uses this setting.
\end{enumerate}

\paragraph{Distinct encodings.} The only assumption on the prompts is therefore that distinct prompts, as token sequences, have distinct encodings, $C(p)\neq C(q)$. This is an assumption on the frozen encoder; we now show that it holds for almost every choice of the encoder weights. For an encoder with real-analytic components it holds for almost every choice of the encoder weights $\theta_E$, by the argument of \citet{nikolaou2026injective} for decoder-only models. When $C(p)$ is the whole sequence of hidden states of a bidirectional encoder, the argument is shorter: for $p\neq q$, $\theta_E\mapsto C(p)-C(q)$ is real-analytic and non-zero at weights where every residual branch is zero and the token embeddings point in distinct directions, so it vanishes only on a null set (\Cref{thm:zeroset}), and a countable union over pairs is null.

\paragraph{Encoders with ReLU.} The same conclusion holds when the encoder uses ReLU, as the T5 encoder of ELF does. Fix an activation pattern $\sigma$, with one entry $\sigma_i\in\{0,1\}$ for each ReLU unit, and replace each $\operatorname{ReLU}(y)$ by $\sigma_iy$. The resulting network $F_\sigma$ is real-analytic in $\theta_E$ on the whole weight space. For every $\theta_E$, let $\sigma$ be the pattern actually taken, with $\sigma_i=1$ exactly when the pre-activation of unit $i$ is non-negative; then $C(p)=F_\sigma(\theta_E,p)$, by induction over the layers. Hence the set of weights with $C(p)=C(q)$ is contained in the union, over the finitely many pairs of patterns $(\sigma,\sigma')$, of the sets $\{\theta_E:F_\sigma(\theta_E,p)=F_{\sigma'}(\theta_E,q)\}$. Each is null by \Cref{thm:zeroset}, because $F_\sigma(\cdot,p)-F_{\sigma'}(\cdot,q)$ is real-analytic and non-zero at one point. The witness need not lie in the region where the pattern is taken, because $F_\sigma$ is analytic everywhere, and one witness serves every pair: where every residual branch is zero the pattern no longer matters, and $C(p)$ is the sequence of normalized token embeddings, which differs for $p\neq q$. The argument uses that the prompt ranges over a discrete set, and it does not extend to ReLU inside the denoiser: there the noise crosses the regions of the activation patterns, the sets $Z_{ab}$ in Step 1 of \Cref{thm:fixed} become semianalytic rather than analytic, and \Cref{prop:mp} no longer applies. For a given pretrained encoder, all of this is a probability-one statement about how its weights were obtained, not a certificate.

\begin{aproposition}[The hidden state is analytic]
\label{prop:analytic}
For every prompt $p$ and layer $\ell$, the map $(\theta,z)\mapsto\Hl(p,z)$ is real-analytic on the whole Euclidean space of $(\theta,z)$.
\end{aproposition}
\begin{proof}
Fix $p$ and the call, so that its time, guidance scale and other control inputs are fixed numbers. We argue by induction on $\ell$, using \Cref{prop:closure}.

\emph{Layer 0.} The prompt rows $A_p=C(p)W+\mathbf 1_Pb^\top$ and the generated rows $\mathbf 1_Jb^\top+zM$ are polynomial in $(\theta,z)$ (consequence (i)). $C(p)$ is a fixed matrix, so the encoder enters only as data and need not be analytic. The control rows are real-analytic in $\theta$. Hence $(\theta,z)\mapsto X^0(p,z)$ is real-analytic.

\emph{From $\ell-1$ to $\ell$.} Suppose $(\theta,z)\mapsto X=X^{\ell-1}(p,z)$ is real-analytic. The next block computes $X^\ell=X+g\odot f(Y)$ with $Y=\mathrm{Norm}(X)\odot(1+a)+c$.
\begin{itemize}[leftmargin=*,nosep]
\item \emph{Normalization.} $\mathrm{Norm}$ acts row by row; RMSNorm and LayerNorm with $\varepsilon>0$ are real-analytic on all of $\R^d$ (\Cref{prop:closure}), and their gain and bias enter polynomially.
\item \emph{Modulation.} $a$, $c$ and $g$ are constants or analytic functions of the fixed inputs, so for a fixed call they are analytic functions of the weights alone. Hence $Y$ is real-analytic.
\item \emph{Attention.} $YW_Q$, $YW_K$ and $YW_V$ are polynomial. Normalized queries and keys apply RMSNorm row by row; rotary positions multiply each row by a fixed rotation, and learned positions add trainable vectors. The scores are polynomial, and softmax is applied to each row, whose denominator is positive because every row has at least one key. The output is a product of analytic maps, and the heads are concatenated, which is linear.
\item \emph{Feed-forward.} $Y\mapsto\phi(YW_1+\mathbf 1b_1^\top)W_2+\mathbf 1b_2^\top$ with $\phi$ SiLU or GELU applied entrywise; a gated variant multiplies two such terms entrywise.
\item \emph{Residual sum.} $g\odot f(Y)$ and its sum with $X$ are products and sums of analytic maps.
\end{itemize}
So $(\theta,z)\mapsto X^\ell(p,z)$ is real-analytic. Finally, $\Hl(p,z)$ keeps the prompt and generated rows of $X^\ell$, a linear projection. No denominator above vanishes, since softmax denominators are positive and normalization denominators are at least $\sqrt\varepsilon$, so every map is defined on the whole Euclidean space of $(\theta,z)$, which is connected, as \Cref{thm:zeroset} requires.
\end{proof}

\subsection{Noise reduction}
\label{app:step1}

\begin{alemma}[Rank and distinct prompt rows]
\label{lem:rank}
Let $s$ be the generic rank of $M$, the largest rank that $M(\theta_{\mathrm{in}})$ attains over all input-layer weights. Then for almost every $\theta_{\mathrm{in}}$, $\operatorname{rank}M(\theta_{\mathrm{in}})=s$ and $A_p\neq A_q$ for every pair $p\neq q$ in $\mathcal P$.
\end{alemma}
\noindent Both properties fail only where some polynomial in $\theta_{\mathrm{in}}$ vanishes, and each of these polynomials is non-zero at one point.
\begin{proof}
\emph{Rank.} Choose $\theta^*_{\mathrm{in}}$ with $\operatorname{rank}M(\theta^*_{\mathrm{in}})=s$. Then $M(\theta^*_{\mathrm{in}})$ has an $s\times s$ submatrix $M_{I,J}$ with non-zero determinant. The function $m(\theta_{\mathrm{in}})=\det M_{I,J}(\theta_{\mathrm{in}})$ is a polynomial (consequence (i)), hence real-analytic on a connected space, and $m(\theta^*_{\mathrm{in}})\neq0$, so its zero set $N_0$ is null (\Cref{thm:zeroset}). Outside $N_0$ the submatrix is invertible, so $\operatorname{rank}M\ge s$, and $\operatorname{rank}M\le s$ by definition of $s$.

\emph{Distinct prompt rows.} Fix $p\neq q$. Consequence (ii) gives $\theta^*_{\mathrm{in}}$ at which some entry $e_{pq}(\theta_{\mathrm{in}})=(A_p-A_q)_{ij}$ is non-zero. This entry is a polynomial in $\theta_{\mathrm{in}}$, so its zero set $N_{pq}$ is null, and $A_p\neq A_q$ outside it.

\emph{Conclusion.} There are countably many pairs, so $N_0\cup\bigcup N_{pq}$ is null, and both properties hold outside it.
\end{proof}

\begin{alemma}[Noise reduction]
\label{lem:reduction}
Fix the weights, with $M\neq0$, let $s=\operatorname{rank}M$, and let the rows of $Q\in\R^{s\times d}$ be an orthonormal basis of the row space of $M$. Then $zM=uQ$ with $u=zMQ^\top$, the map $z\mapsto u$ is linear and onto $\R^{J\times s}=\R^k$, and $\Hl(p,z)$ depends on $z$ only through $u$.
\end{alemma}
\noindent The noisy input enters only through $zM$, whose rows lie in the $s$-dimensional row space of $M$. Writing each row in an orthonormal basis of that space gives $s$ coordinates per row, and these coordinates are all that the network sees of $z$.
\begin{proof}
Here $z\in\R^{J\times d_z}$ and $M\in\R^{d_z\times d}$. The row space $\mathcal R$ of $M$ has dimension $\operatorname{rank}M=s$; choose an orthonormal basis of it \citep[ch.~6]{axler2024ladr} and put its vectors as the rows of $Q$, which depends only on $\theta_{\mathrm{in}}$.

\emph{Step 1: $QQ^\top=I_s$}, since the $(i,j)$ entry is the inner product of rows $i$ and $j$ of $Q$.

\emph{Step 2: $MQ^\top Q=M$.} The matrix $Q^\top Q$ is the orthogonal projection onto $\mathcal R$, acting on row vectors by $x\mapsto xQ^\top Q=\sum_i\langle x,q_i\rangle q_i$, where $q_i$ are the rows of $Q$. Every row of $M$ lies in $\mathcal R$ and is fixed.

\emph{Step 3: $zM=uQ$}, since $zM=zMQ^\top Q=(zMQ^\top)Q$. The map $z\mapsto u$ is right multiplication by the fixed matrix $MQ^\top$.

\emph{Step 4: $z\mapsto u$ is onto.} $MQ^\top\in\R^{d_z\times s}$ has rank at most $s$, because it has $s$ columns, and at least $\operatorname{rank}(MQ^\top Q)=\operatorname{rank}M=s$. So $x\mapsto xMQ^\top$ is onto $\R^s$, and applying it to each row, $z\mapsto u$ is onto $\R^{J\times s}$.

\emph{Step 5.} In $X^0(p,z)$ the prompt rows and the control rows do not depend on $z$, and the generated rows are $\mathbf 1_Jb^\top+uQ$. So $X^0(p,z)$, and hence $\Hl(p,z)$, is a function of $(\theta,u)$.
\end{proof}

\subsection{One fixed network}
\label{app:fixed}

\begin{takeaway}
We fix one network and make the noise very large. The network then becomes simple enough to count the noises that reproduce a given hidden state, and this count shows that two prompts cannot share a state.
\end{takeaway}

\paragraph{Setup.}
Fix one call of the denoiser, a layer $\ell$, and all the weights $\theta$, with $M\neq0$. Only the prompt and the noise can change.

The denoiser uses pre-norm transformer blocks, so up to layer $\ell$ it is a sequence of $m$ residual steps
\[
X_i=X_{i-1}+f_i\big(\mathrm{Norm}_i(X_{i-1})\big),\qquad i=1,\dots,m .
\]
Here $X_i$ is the matrix of all the rows after $i$ steps, and $f_i$ is everything that follows the normalization in step $i$: attention or a feed-forward layer, with its modulation, its final linear map and its gate, when present. If every block has an attention step and a feed-forward step, as in ELF, then $m=2\ell$.

$\mathrm{Norm}_i$ normalizes every row separately. For a row $x$, let $\tilde x=x$ if the model uses RMSNorm, and $\tilde x=xP_0$ if it uses LayerNorm, where $P_0=I-\frac1d\mathbf 1\mathbf 1^\top$ subtracts the mean of the row. Then
\[
\mathrm{Norm}_i(x)=\gamma_i\odot\frac{\tilde x}{\sqrt{\|\tilde x\|^2/d+\varepsilon}}\qquad(+\,\beta_i\text{ for LayerNorm}).
\]

\paragraph{Input.}
The denoiser receives three kinds of rows, stacked together:
\[
X_0=\begin{bmatrix}R\\ A_a\\ B+y\end{bmatrix}
\qquad
\begin{array}{l}\text{control rows}\\ \text{prompt rows}\\ \text{generated rows.}\end{array}
\]
The control rows $R$ encode fixed inputs, such as the time and the guidance scale. The matrix $A_a\in\R^{P\times d}$ contains the prompt rows of the prompt $a\in\mathcal P$. In the generated rows, $y=zM\in\R^{J\times d}$ is the contribution of the noise, and $B=\mathbf 1_Jb^\top$ is the bias added by the input layer.

Let $s=\operatorname{rank}M$. By \Cref{lem:reduction}, $y=zM=uQ$, where the rows of $Q\in\R^{s\times d}$ are an orthonormal basis of the row space of $M$, and $u=zMQ^\top\in\R^{J\times s}$. The network sees $z$ only through $u$, and every $u$ comes from some $z$, so we can study $u$ instead of $z$.

\begin{adefinition}[Hidden state and collision]
\label{def:state}
For a prompt $a\in\mathcal P$ and $y\in\R^{J\times d}$, let $\hat F_a(y)\in\R^{(P+J)\times d}$ be the prompt rows and the generated rows of $X_m$. For an actual noise we write
\[
F_a(u)=\hat F_a(uQ),\qquad u\in\R^{J\times s}.
\]
This is the hidden state $\Hl(a,z)$ for every $z$ with $zMQ^\top=u$. A \emph{collision} is an equality $F_p(u)=F_q(u')$ with $p\neq q$ in $\mathcal P$ and $u,u'\in\R^{J\times s}$.
\end{adefinition}

\begin{takeaway}
The noise can be huge, but every step reads only normalized rows. So the network adds a bounded amount to the generated rows, whatever the noise is. We use this to show that a matching noise cannot escape to infinity.
\end{takeaway}

\begin{alemma}[Bounded increments]
\label{lem:bounded}
There is a constant $c_0$ such that, for every prompt $a\in\mathcal P$, every $y\in\R^{J\times d}$ and every step $i=0,\dots,m$, the generated rows of $X_i$ satisfy
\[
\|(X_i)_{\mathrm{gen}}-(B+y)\|\le c_0 .
\]
\end{alemma}
\begin{proof}
We prove that every component of the network turns a bounded input into a bounded output. So every step adds a bounded amount to the generated rows, and there are finitely many steps.

\begin{enumerate}[leftmargin=*,itemsep=3pt,topsep=4pt]
\item Normalized rows are bounded. For a row $x\in\R^d$ with $\tilde x\neq0$,
\[
\Big\|\frac{\tilde x}{\sqrt{\|\tilde x\|^2/d+\varepsilon}}\Big\|
\le\frac{\|\tilde x\|}{\sqrt{\|\tilde x\|^2/d}}
=\frac{\|\tilde x\|}{\|\tilde x\|\,\frac{1}{\sqrt d}}
=\sqrt d ,
\]
and for $\tilde x=0$ the left-hand side is zero. Multiplying by the gain and adding the LayerNorm bias,
\[
\|\mathrm{Norm}_i(x)\|\le\sqrt d\,\max_k|(\gamma_i)_k|\;(+\,\|\beta_i\|)=:R_i .
\]
We call $R_i$ the \emph{reading bound} of step $i$. It depends on the weights, not on $x$.

\item Attention is bounded. Let $n_1,n_2,\dots$ be the rows of $N=\mathrm{Norm}_i(X_{i-1})$, which attention reads. By the previous point $\|n_j\|\le R_i$. One head computes
\[
\mathrm{Attn}(N)=\operatorname{softmax}\Big(\frac{(NW_Q)(NW_K)^\top}{\sqrt{d_k}}\Big)\,NW_V .
\]
Row $q$ of the output is a convex combination of the value vectors $n_jW_V$:
\[
\mathrm{Attn}(N)_q=\sum_j\alpha_{qj}\,n_jW_V,\qquad\alpha_{qj}\ge0,\quad\sum_j\alpha_{qj}=1,
\]
where the $\alpha_{qj}$ are row $q$ of the softmax. Hence
\[
\|\mathrm{Attn}(N)_q\|\le\sum_j\alpha_{qj}\|n_jW_V\|\le\max_j\|n_jW_V\|\le\|W_V\|\,R_i .
\]

\item The feed-forward layer is bounded. It acts on each row separately as a continuous function. Its input lies in the ball $\{n\in\R^d:\|n\|\le R_i\}$, which is closed and bounded, hence compact \citep[2.41]{rudin1976principles}. A continuous function on a compact set is bounded \citep[4.16]{rudin1976principles}.

\item The whole step is bounded. The function $f_i$ can also contain a modulation, several heads, a final linear map and a gate. The argument used for the feed-forward layer covers all of them at once. Let $r$ be the number of control rows. The matrix $\mathrm{Norm}_i(X_{i-1})$ always lies in the compact set
\[
\mathcal K_i=\{N\in\R^{(r+P+J)\times d}:\text{ every row of }N\text{ has length at most }R_i\},
\]
and $f_i$ is continuous (proof of \Cref{prop:analytic}). So there is $\kappa_i<\infty$ such that every row of $f_i(N)$ has length at most $\kappa_i$, for every $N\in\mathcal K_i$. We call $\kappa_i$ the \emph{step bound}.

\item The sum of the steps is bounded. We unroll the residual steps:
\begin{align*}
X_i&=X_{i-1}+f_i\big(\mathrm{Norm}_i(X_{i-1})\big)\\
&=X_{i-2}+f_{i-1}\big(\mathrm{Norm}_{i-1}(X_{i-2})\big)+f_i\big(\mathrm{Norm}_i(X_{i-1})\big)\\
&\;\;\vdots\\
&=X_0+\sum_{k=1}^{i}f_k\big(\mathrm{Norm}_k(X_{k-1})\big).
\end{align*}
The generated rows of $X_0$ are $B+y$. By the triangle inequality, each of the $J$ generated rows of $X_i$ differs from the corresponding row of $B+y$ by at most $\kappa_1+\dots+\kappa_m$. Hence
\[
\|(X_i)_{\mathrm{gen}}-(B+y)\|\le\sqrt J\,(\kappa_1+\dots+\kappa_m)=:c_0 .
\]
\end{enumerate}
We call $c_0$ the \emph{increment bound}. No constant depends on the prompt $a$ or on $y$.
\end{proof}

\noindent This is where pre-norm is needed. In a post-norm block, $X\mapsto\mathrm{Norm}(X+f(X))$, the output stays bounded while $y$ grows, so its distance from $B+y$ grows without bound and no constant $c_0$ exists.

\paragraph{Very large noise.}
We make the noise large without changing where it points.

\begin{adefinition}[Direction]
\label{def:direction}
A \emph{direction} is a matrix $V\in\R^{J\times d}$ with rows $v_1,\dots,v_J$ such that
\begin{enumerate}[label=(\roman*),leftmargin=*,nosep]
\item every row $v_j$ lies in the row space of $M$;
\item $\tilde v_j\neq0$ for every $j$.
\end{enumerate}
\end{adefinition}
\noindent By (i), $V=u_0Q$ for some $u_0\in\R^{J\times s}$, so $\rho V$ is the contribution of an actual noise, for every $\rho>0$. By (ii), no row vanishes when the normalization subtracts its mean, so every normalized row has a limit when the noise grows. This limit depends only on where the rows $\tilde v_j$ point, not on their length, hence the name.

\noindent Consider the noise $y=\rho V$, and let $\rho\to\infty$. Before step $i$, the generated row $j$ is $\rho v_j+w$, where $w$ collects the bias $b$ and what the previous steps have added to the row. By \Cref{lem:bounded}, $w$ is bounded by a constant that does not depend on $\rho$. We show that what step $i$ reads, $\mathrm{Norm}_i(\rho v_j+w)$, converges to a value that does not depend on $w$. The map $x\mapsto\tilde x$ is linear, so
\[
\mathrm{Norm}_i(\rho v_j+w)
=\gamma_i\odot\frac{\rho\tilde v_j+\tilde w}{\sqrt{\|\rho\tilde v_j+\tilde w\|^2/d+\varepsilon}}
\qquad(+\,\beta_i).
\]
Since $\rho$ is a positive number, $\|\rho x\|=\rho\|x\|$. Dividing the numerator and the denominator by $\rho$ gives
\[
\mathrm{Norm}_i(\rho v_j+w)
=\gamma_i\odot\frac{\tilde v_j+\tilde w/\rho}{\sqrt{\|\tilde v_j+\tilde w/\rho\|^2/d+\varepsilon/\rho^2}}
\qquad(+\,\beta_i).
\]
Since $w$ is bounded, $\tilde w/\rho\to0$ and $\varepsilon/\rho^2\to0$. Since $\tilde v_j\neq0$, the limit exists and is
\[
n_{i,j}:=\lim_{\rho\to\infty}\mathrm{Norm}_i(\rho v_j+w)
=\gamma_i\odot\frac{\tilde v_j}{\frac{1}{\sqrt d}\|\tilde v_j\|}
=\gamma_i\odot\sqrt d\,\frac{\tilde v_j}{\|\tilde v_j\|}\quad(+\,\beta_i)\qquad\in\R^d ,
\]
where $i$ is the index of the step and $j$ the index of the row. Let $N_i\in\R^{J\times d}$ be the matrix with rows $n_{i,1},\dots,n_{i,J}$. It depends only on $V$ and on the gain (and bias) of $\mathrm{Norm}_i$. It does not depend on the prompt, on $\rho$ or on the previous steps. The additions $w$ are still present in the generated rows; they disappear only from what the next steps read.

\begin{takeaway}
When the noise is very large, the steps read only its direction. If we replace what they read by this limit, we get a simpler network, which tells us where the prompt rows end up.
\end{takeaway}

\begin{adefinition}[Frozen network]
\label{def:frozen}
Fix a prompt $a\in\mathcal P$ and a direction $V$. The \emph{frozen network} is the same network with one change: where step $i$ would read the normalized generated rows, we give it $N_i$, the value that these rows have for infinitely large noise. Formally, $X_0=[R;\,A_a]$ and
\[
X_i=X_{i-1}+\Big[f_i\Big(\begin{bmatrix}\mathrm{Norm}_i(X_{i-1})\\ N_i\end{bmatrix}\Big)\Big]_{\text{control and prompt rows}},\qquad i=1,\dots,m .
\]
We write $\Phi_a(V)\in\R^{P\times d}$ for the prompt rows of $X_m$.
\end{adefinition}

\noindent The generated rows still influence the prompt rows, through $V$. The frozen network is only a tool for the proof.

\begin{takeaway}
This is the only property of the weights that the proof of \Cref{thm:fixed} needs. It is a condition on one given weight setting, not on almost all of them, so it also makes sense for trained weights.
\end{takeaway}

\begin{adefinition}[Weights that separate prompts]
\label{def:separates}
The weights $\theta$ \emph{separate prompts} if for all $p\neq q$ in $\mathcal P$ there is a direction $V$ (\Cref{def:direction}) with
\[
\Phi_p(V)\neq\Phi_q(V).
\]
\end{adefinition}
\noindent Two different prompts that read the same generated rows must end up with different prompt rows, for at least one direction.

\paragraph{Three facts about large noise.}
We write the generated rows of the hidden state as
\[
\hat F_a(y)_{\mathrm{gen}}=\underbrace{B+y}_{\text{input}}+\underbrace{r_a(y)}_{\text{added by the steps}},
\]
where $r_a(y)$ is everything that the $m$ steps have added to the input. For a given $y$ with rows $y_1,\dots,y_J$, let $\operatorname{size}(y)=\min_{1\le j\le J}\|\tilde y_j\|$. The minimum is over the $J$ rows of this $y$, not over all possible $y$: it is the length of the shortest row. We call it the \emph{noise size}. For example, $\operatorname{size}(\rho V)=\rho\,\operatorname{size}(V)$ grows with $\rho$.

\begin{takeaway}
With large noise, (1) the steps add a bounded amount, (2) moving the noise barely changes what they add, and (3) the prompt rows follow the frozen network. This lets us count matching noises.
\end{takeaway}

\begin{alemma}[Large noise]
\label{lem:large}
Let $c_0$ be the constant of \Cref{lem:bounded}. There are constants $c_1$ and $L$ such that, for every prompt $a\in\mathcal P$:
\begin{enumerate}[label=(\arabic*),leftmargin=*,nosep]
\item \textup{(bounded increments)} $\|r_a(y)\|\le c_0$ for every $y\in\R^{J\times d}$;
\item \textup{(low sensitivity)} $\Big\|\dfrac{\partial r_a}{\partial y}\Big\|\le\dfrac{L}{\operatorname{size}(y)}$ for every $y$ with $\operatorname{size}(y)\ge c_1$, where $\partial r_a/\partial y$ is the Jacobian matrix and the norm is the operator norm;
\item \textup{(frozen limit)} if $\rho_n\to\infty$, $V_n\to V$ for a direction $V$, and $y_n=\rho_nV_n+w_n$ with $w_n$ bounded, then the prompt rows of $\hat F_a(y_n)$ converge to $\Phi_a(V)$.
\end{enumerate}
\end{alemma}
\begin{proof}
\textbf{(1)} This is \Cref{lem:bounded} with $i=m$.

\textbf{(2)} We differentiate the network step by step with the chain rule. Matrices are read as long vectors, so every derivative below is a Jacobian matrix.

\begin{enumerate}[leftmargin=*,itemsep=3pt,topsep=4pt]
\item We compute the derivative of the normalization. Let
\[
h(x)=\frac{\tilde x}{\tau},\qquad\tau=\sqrt{\frac{\|\tilde x\|^2}{d}+\varepsilon}=\sqrt{\frac{\tilde x_1^2+\dots+\tilde x_d^2}{d}+\varepsilon},
\qquad\text{so that}\qquad\mathrm{Norm}_i(x)=\gamma_i\odot h(x)\;(+\,\beta_i).
\]
By the chain rule,
\begin{align*}
\frac{\partial\tau}{\partial\tilde x_l}
&=\frac12\Big(\frac{\tilde x_1^2+\dots+\tilde x_d^2}{d}+\varepsilon\Big)^{\frac12-1}\cdot\frac{\partial}{\partial\tilde x_l}\Big[\frac{\tilde x_1^2+\dots+\tilde x_d^2}{d}+\varepsilon\Big]\\
&=\frac{1}{2\tau}\Big(\frac1d\,\frac{\partial}{\partial\tilde x_l}\big[\tilde x_1^2+\dots+\tilde x_d^2\big]+\frac{\partial\varepsilon}{\partial\tilde x_l}\Big)
=\frac{1}{2\tau}\cdot\frac{2\tilde x_l}{d}
=\frac1d\cdot\frac{\tilde x_l}{\tau}.
\end{align*}
By the quotient rule, with $\mathbf 1[k=l]$ equal to $1$ if $k=l$ and to $0$ otherwise,
\begin{align*}
\frac{\partial h_k}{\partial\tilde x_l}
=\frac{\partial}{\partial\tilde x_l}\Big[\frac{\tilde x_k}{\tau}\Big]
&=\frac{\frac{\partial\tilde x_k}{\partial\tilde x_l}\,\tau-\tilde x_k\cdot\frac1d\cdot\frac{\tilde x_l}{\tau}}{\tau^2}\\
&=\Big(\mathbf 1[k=l]\,\tau-\frac{\tilde x_k\tilde x_l}{d\,\tau}\Big)\frac{1}{\tau^2}
=\frac{\mathbf 1[k=l]}{\tau}-\frac{\tilde x_k\tilde x_l}{d\,\tau^3}.
\end{align*}
The numbers $\tilde x_k\tilde x_l$ are the entries of the matrix $\tilde x^\top\tilde x\in\R^{d\times d}$, so
\[
\frac{\partial h}{\partial\tilde x}=\frac1\tau\,I_d-\frac1d\cdot\frac{1}{\tau^3}\,\tilde x^\top\tilde x .
\]

\item We bound its norm. The first matrix has norm $\|\frac1\tau I_d\|=1/\tau$. For the second matrix we use two facts. By the Cauchy--Schwarz inequality,
\[
\|\tilde x^\top\tilde x\|\le\|\tilde x\|\cdot\|\tilde x\|=\|\tilde x\|^2 .
\]
By the definition of $\tau$,
\[
\tau^2=\frac{\|\tilde x\|^2}{d}+\varepsilon\quad\Longrightarrow\quad\tau^2\ge\frac{\|\tilde x\|^2}{d}\quad\Longleftrightarrow\quad\|\tilde x\|^2\le d\,\tau^2 .
\]
Hence
\[
\Big\|\frac{1}{d\,\tau^3}\,\tilde x^\top\tilde x\Big\|
=\frac{1}{d\,\tau^3}\,\|\tilde x^\top\tilde x\|
\le\frac{1}{d\,\tau^3}\,\|\tilde x\|^2
\le\frac{1}{d\,\tau^3}\,d\,\tau^2=\frac1\tau ,
\qquad\text{so}\qquad
\Big\|\frac{\partial h}{\partial\tilde x}\Big\|\le\frac1\tau+\frac1\tau=\frac2\tau .
\]

\item We pass from $h$ to $\mathrm{Norm}_i$. The map $x\mapsto\tilde x$ is the identity or the projection $P_0$. In the first case $\|\partial\tilde x/\partial x\|=\|I_d\|=1$. In the second case $\|\partial\tilde x/\partial x\|=\|P_0\|\le1$, because $P_0$ is an orthogonal projection. Let $g_i=\max_k|(\gamma_i)_k|$. Since $\mathrm{Norm}_i(x)=\gamma_i\odot h(x)\;(+\,\beta_i)$, and since $\tau\ge\|\tilde x\|/\sqrt d$ and $\tau\ge\sqrt\varepsilon$,
\begin{equation}
\label{eq:dnorm}
\Big\|\frac{\partial\,\mathrm{Norm}_i}{\partial x}\Big\|\le\frac{2g_i}{\tau}\le 2g_i\min\Big(\frac{\sqrt d}{\|\tilde x\|},\ \frac1{\sqrt\varepsilon}\Big).
\end{equation}

\item We differentiate the network. Let $Y_k=\mathrm{Norm}_k(X_{k-1})$ be what step $k$ reads. By the proof of \Cref{lem:bounded},
\[
X_i=X_0+\Delta_i,\qquad\Delta_i=\sum_{k=1}^{i}f_k(Y_k),\qquad
X_0=\begin{bmatrix}R\\ A_a\\ B+y\end{bmatrix},
\]
where $\Delta_i$ is what the first $i$ steps have added. The derivative with respect to $y$ is
\begin{equation}
\label{eq:dx}
\frac{\partial X_i}{\partial y}
=\underbrace{\frac{\partial X_0}{\partial y}}_{\substack{0\text{ on control and prompt rows}\\ I\text{ on generated rows}}}
+\;\frac{\partial\Delta_i}{\partial y}.
\end{equation}
The generated rows of $\Delta_m$ are $r_a(y)$, so it is enough to bound $\partial\Delta_m/\partial y$.

\item We state what we want to prove. Let $c_1=\max\{1,\,2(\|b\|+c_0)\}$; we call it the \emph{large-noise threshold}. There are constants $L_0,\dots,L_m$ such that
\[
\Big\|\frac{\partial\Delta_i}{\partial y}\Big\|\le\frac{L_i}{\operatorname{size}(y)}\qquad\text{whenever }\operatorname{size}(y)\ge c_1 .
\]
For $i=m$ this is (2), with $L=L_m$, which we call the \emph{sensitivity constant}. We use induction on $i$. For $i=0$ we have $\Delta_0=0$, so $L_0=0$. Suppose that the claim holds for $i-1$.
Since $\Delta_i=\Delta_{i-1}+f_i(Y_i)$, the chain rule gives
\begin{equation}
\label{eq:chain}
\frac{\partial\Delta_i}{\partial y}
=\underbrace{\frac{\partial\Delta_{i-1}}{\partial y}}_{\substack{\le\,L_{i-1}/\operatorname{size}(y)\\ \text{by induction}}}
+\;\underbrace{\frac{\partial f_i}{\partial Y_i}}_{\substack{\le\,S_i\\ \text{continuous on a compact set}}}
\cdot\underbrace{\frac{\partial Y_i}{\partial y}}_{\substack{\le\,M_i/\operatorname{size}(y)\\ \text{shown below}}} .
\end{equation}

\item We bound the factor $\partial f_i/\partial Y_i$. The function $f_i$ is real-analytic (proof of \Cref{prop:analytic}), so its derivative is continuous. By the proof of \Cref{lem:bounded}, $Y_i$ always lies in the compact set $\mathcal K_i$. So the derivative is bounded on $\mathcal K_i$ by some $S_i<\infty$ \citep[4.16]{rudin1976principles}, the \emph{slope bound}.

\item We bound the factor $\partial Y_i/\partial y$. Normalization acts on each row $x$ of $X_{i-1}$ separately, so each row of $Y_i$ has derivative $\frac{\partial\,\mathrm{Norm}_i}{\partial x}\cdot\frac{\partial x}{\partial y}$. There are two cases.
\begin{itemize}[leftmargin=*,itemsep=2pt,topsep=2pt]
\item For the generated row $j$ we have $x=y_j+b^\top+\delta_j$, where $\delta_j$ is what the first $i-1$ steps have added to the row. By \eqref{eq:dx}, the induction hypothesis and $\operatorname{size}(y)\ge c_1\ge1$,
\[
\Big\|\frac{\partial x}{\partial y}\Big\|\le1+\frac{L_{i-1}}{\operatorname{size}(y)}\le1+L_{i-1}.
\]
By \Cref{lem:bounded}, $\|\delta_j\|\le c_0$. By the definition of $c_1$, $\|b\|+c_0\le\frac12c_1$, and $c_1\le\operatorname{size}(y)$. Hence
\[
\|\tilde x\|\ge\|\tilde y_j\|-\|b\|-c_0\ge\operatorname{size}(y)-\tfrac12c_1\ge\tfrac12\operatorname{size}(y).
\]
So \eqref{eq:dnorm} gives
\[
\Big\|\frac{\partial\,\mathrm{Norm}_i}{\partial x}\Big\|\le\frac{2g_i\sqrt d}{\|\tilde x\|}\le\frac{4g_i\sqrt d}{\operatorname{size}(y)} .
\]

\item For the control and prompt rows, \eqref{eq:dx} and the induction hypothesis give $\|\partial x/\partial y\|\le L_{i-1}/\operatorname{size}(y)$, and \eqref{eq:dnorm} gives $\|\partial\,\mathrm{Norm}_i/\partial x\|\le2g_i/\sqrt\varepsilon$.

\end{itemize}
In both cases the product is at most a constant divided by $\operatorname{size}(y)$. There are $r+P+J$ rows, so
\[
\Big\|\frac{\partial Y_i}{\partial y}\Big\|\le\frac{M_i}{\operatorname{size}(y)},\qquad
M_i=(r+P+J)\,g_i\max\Big(4\sqrt d\,(1+L_{i-1}),\ \frac{2L_{i-1}}{\sqrt\varepsilon}\Big).
\]

\item We conclude. By \eqref{eq:chain}, $\|\partial\Delta_i/\partial y\|\le(L_{i-1}+S_iM_i)/\operatorname{size}(y)$, so the claim holds for $i$ with $L_i=L_{i-1}+S_iM_i$. No constant depends on $a$ or on $y$.
\end{enumerate}

\textbf{(3)} When the noise grows along $V$, the generated rows that the steps read converge to the rows of $N_i$. So the prompt rows stabilize, and their limit is given by the frozen network.

Let $X_i^{(n)}$ be the rows of the real network after step $i$ with noise $y_n$, and let $X_i^{\mathrm{fr}}$ be the control and prompt rows of the frozen network after step $i$. We write $[\,\cdot\,]_{\mathrm{cp}}$ for the control and prompt rows of a matrix. We show by induction on $i$ that
\[
[X_i^{(n)}]_{\mathrm{cp}}\longrightarrow X_i^{\mathrm{fr}}\qquad(n\to\infty).
\]
For $i=m$, the prompt rows give (3).

\begin{enumerate}[leftmargin=*,itemsep=3pt,topsep=4pt]
\item For $i=0$ both sides are equal to $[R;\,A_a]$, for every $n$.

\item Suppose that the claim holds for $i-1$. We look at what step $i$ reads.
\begin{itemize}[leftmargin=*,nosep]
\item The control and prompt rows converge by the induction hypothesis. $\mathrm{Norm}_i$ is continuous, so their normalized versions converge to those of the frozen network.
\item The generated row $j$ is equal to $\rho_nv_{n,j}+w'_{n,j}$, where $v_{n,j}$ is the row $j$ of $V_n$ and $w'_{n,j}$ collects the row $j$ of $w_n$, the bias $b$ and what the previous steps have added. By \Cref{lem:bounded}, $w'_{n,j}$ is bounded. Dividing by $\rho_n$ as before,
\[
\mathrm{Norm}_i(\rho_nv_{n,j}+w'_{n,j})
=\gamma_i\odot\frac{\tilde v_{n,j}+\tilde w'_{n,j}/\rho_n}{\sqrt{\|\tilde v_{n,j}+\tilde w'_{n,j}/\rho_n\|^2/d+\varepsilon/\rho_n^2}}\;(+\,\beta_i)
\;\longrightarrow\;\gamma_i\odot\sqrt d\,\frac{\tilde v_j}{\|\tilde v_j\|}\;(+\,\beta_i)=n_{i,j},
\]
because $\tilde v_{n,j}\to\tilde v_j\neq0$ and $\tilde w'_{n,j}/\rho_n\to0$.
\end{itemize}
So the matrix that step $i$ reads converges to $\begin{bmatrix}\mathrm{Norm}_i(X_{i-1}^{\mathrm{fr}})\\ N_i\end{bmatrix}$, which is what step $i$ of the frozen network reads. Since $f_i$ is continuous, its output converges too. Taking the control and prompt rows and adding $[X_{i-1}^{(n)}]_{\mathrm{cp}}\to X_{i-1}^{\mathrm{fr}}$, we get the claim for $i$. \qedhere
\end{enumerate}
\end{proof}

\begin{takeaway}
If the weights separate prompts, a hidden state obtained with a random noise belongs to one prompt only. We count the noises that reproduce the state: the count is odd for the prompt that produced it and even for any other prompt. If two prompts shared the state, the same count would be both odd and even.
\end{takeaway}

\begin{aproposition}[No collisions when the weights separate prompts]
\label{thm:fixed}
If $\theta$ separates prompts (\Cref{def:separates}), then for almost every noisy input $z$ no prompt $p\in\mathcal P$ collides with another prompt:
\[
\Hl(p,z)\neq\Hl(q,z')\qquad\text{for all }p\neq q\text{ in }\mathcal P\text{ and all }z'.
\]
\end{aproposition}
\noindent For prompts $a,b\in\mathcal P$ and a noise $u$ let
\[
D_{ab}(u)=\{u'\in\R^{J\times s}:F_b(u')=F_a(u)\}
\]
be the set of \emph{matching noises}: those with which $b$ reproduces the state of $a$. We count it with the Euler characteristic $\chi$ (\Cref{def:euler}). If $D_{ab}(u)$ is a finite set, $\chi(D_{ab}(u))$ is the number of its points.
\begin{proof}
\textbf{Step 1: the parity of the count is constant.} If $F_b(u')=F_a(u)$, the generated rows are equal too:
\[
F_a(u)_{\mathrm{gen}}=F_b(u')_{\mathrm{gen}}=B+u'Q+r_b(u'Q),
\qquad\text{so}\qquad
u'Q=F_a(u)_{\mathrm{gen}}-B-r_b(u'Q).
\]
The rows of $Q$ are orthonormal, so $\|u'\|=\|u'Q\|$. By \Cref{lem:large}(1),
\[
\|u'\|=\|u'Q\|\le\|F_a(u)_{\mathrm{gen}}-B\|+c_0 .
\]
So $u'$ cannot escape to infinity while $u$ stays bounded. Let
\[
Z_{ab}=\{(u,u'):F_a(u)=F_b(u')\},\qquad\pi(u,u')=u .
\]
By \Cref{prop:analytic}, $F_a$ and $F_b$ are real-analytic, so $Z_{ab}$ is an analytic set. The map $\pi:Z_{ab}\to\R^{J\times s}$ is proper (\Cref{def:proper}): if $u$ stays in a compact set $K$, then $F_a(u)_{\mathrm{gen}}$ is bounded, because $F_a$ is continuous, and $u'$ is bounded by the inequality above. So $\pi^{-1}(K)$ is closed and bounded, hence compact.

The points of $Z_{ab}$ above $u$ are the pairs $(u,u')$ with $u'\in D_{ab}(u)$. By \Cref{prop:mp,lem:subanalytic-null} there is a null set $E_{ab}$ such that
\[
\chi(D_{ab}(u))\bmod 2\ \text{ is the same for all }u\notin E_{ab}.
\]
We call the noises in $E_{ab}$ \emph{exceptional}. It remains to find the parity, odd or even, for $D_{qq}$ and for $D_{pq}$ with $p\neq q$. A null set contains no non-empty open set, so it is enough to count on one non-empty open set of noises.

\textbf{Step 2: the same prompt, odd.} Let $F_q(u')=F_q(u)$, and put $y=uQ$ and $y'=u'Q$. The generated rows are equal, so $y+r_q(y)=y'+r_q(y')$, that is,
\begin{equation}
\label{eq:diff}
y'-y=r_q(y)-r_q(y').
\end{equation}
By \Cref{lem:large}(1), $\|y'-y\|\le2c_0$, so $y'$ is close to $y$. Let $c_1$ and $L$ be the large-noise threshold and the sensitivity constant of \Cref{lem:large}. We define the \emph{uniqueness threshold}
\[
c_2=2c_0+\max\{c_1,2L\},
\]
and suppose that $\operatorname{size}(y)\ge c_2$.

\begin{enumerate}[label=(\alph*),leftmargin=*,itemsep=3pt,topsep=4pt]
\item The whole segment from $y$ to $y'$ is large. Its points are $y_t=y+t(y'-y)$ with $t\in[0,1]$. Since
\[
\|y_t-y\|=t\,\|y'-y\|\le2c_0,
\]
each row of $y_t$ is at most $2c_0$ shorter than the same row of $y$. Hence
\[
\operatorname{size}(y_t)\ge\operatorname{size}(y)-2c_0\ge\max\{c_1,2L\}.
\]
\item So the derivative is at most $\frac12$ on the segment. Since $\operatorname{size}(y_t)\ge c_1$, \Cref{lem:large}(2) applies at $y_t$. Since also $\operatorname{size}(y_t)\ge2L$,
\[
\Big\|\frac{\partial r_q}{\partial y}(y_t)\Big\|\le\frac{L}{\operatorname{size}(y_t)}\le\frac{L}{2L}=\frac12 .
\]
\item So $r_q$ changes by at most half of the displacement. By the mean value inequality along the segment \citep[5.19]{rudin1976principles},
\[
\|r_q(y)-r_q(y')\|\le\tfrac12\,\|y'-y\|.
\]
\item So $y'=y$. By \eqref{eq:diff}, $\|r_q(y)-r_q(y')\|=\|y'-y\|$. Hence
\[
\|y'-y\|\le\tfrac12\,\|y'-y\|\iff y'=y\iff u'=y'Q^\top=yQ^\top=u .
\]
\end{enumerate}
So $D_{qq}(u)=\{u\}$ and $\chi(D_{qq}(u))=1$ for every $u$ with $\operatorname{size}(uQ)>c_2$. These $u$ form an open set. It is not empty: if $V=u_0Q$ is a direction, it contains $\rho u_0$ for every large $\rho$. By Step 1, $\chi(D_{qq}(u))$ is odd for every $u\notin E_{qq}$.

\textbf{Step 3: a different prompt, even.} Let $p\neq q$. By \Cref{def:separates} there is a direction $V$ with $\Phi_p(V)\neq\Phi_q(V)$. Write $V=u_0Q$. We claim that, for some large $\rho$, there is no matching noise near $\rho u_0$: $D_{pq}(\rho u)=\emptyset$ for all $u$ close enough to $u_0$.

We argue by contradiction. If the claim is false, matching noises exist for larger and larger noise: there are $\rho_n\to\infty$, $u_n\to u_0$ and $u_n'$ with
\[
F_q(u_n')=F_p(\rho_nu_n)\qquad\text{for every }n.
\]
\begin{enumerate}[label=(\alph*),leftmargin=*,itemsep=3pt,topsep=4pt]
\item The matching noise has the same direction. The generated rows of the two sides are equal. By \Cref{lem:large}(1), on each side they are $B$ plus the noise plus at most $c_0$. So
\[
u_n'Q=\rho_nu_nQ+w_n,\qquad\|w_n\|\le2c_0 .
\]
\item The prompt rows converge. Since $u_nQ\to V$, \Cref{lem:large}(3) applies to both sides: the prompt rows of $F_p(\rho_nu_n)$ converge to $\Phi_p(V)$, and those of $F_q(u_n')$ converge to $\Phi_q(V)$. The two sides are equal for every $n$, so $\Phi_p(V)=\Phi_q(V)$. This contradicts the choice of $V$.

\end{enumerate}
So $D_{pq}$ is empty on a non-empty open set of noises, where $\chi(D_{pq})=\chi(\emptyset)=0$. By Step 1, $\chi(D_{pq}(u))$ is even for every $u\notin E_{pq}$.

\textbf{Step 4: a collision needs an exceptional noise.} Let $p\neq q$ and suppose that there is a collision $F_p(u)=F_q(u')$. Then
\[
D_{pq}(u)=\{w:F_q(w)=F_p(u)\}=\{w:F_q(w)=F_q(u')\}=D_{qq}(u'),
\]
so $\chi(D_{pq}(u))=\chi(D_{qq}(u'))$. If $u\notin E_{pq}$ and $u'\notin E_{qq}$, this number is even by Step 3 and odd by Step 2, which is impossible. Hence
\[
u\in E_{pq}\qquad\text{or}\qquad u'\in E_{qq}.
\]

\textbf{Step 5: in both cases $u$ lies in a null set.} In the first case, $E_{pq}$ is null by Step 1. In the second case the exceptional noise is $u'$, and we have to show that $u$ lies in a null set too. Let
\[
G_a(u)=\big(F_a(u)_{\mathrm{gen}}-B\big)Q^\top=u+r_a(uQ)\,Q^\top\ \in\R^{J\times s}
\]
be the generated rows of the prompt $a$, without the bias and in the same coordinates as $u$. The two states are equal, so $G_p(u)=G_q(u')$ with $u'\in E_{qq}$, that is,
\[
u\in G_p^{-1}\big(G_q(E_{qq})\big).
\]
It remains to show that this set is null.
\begin{enumerate}[label=(\alph*),leftmargin=*,itemsep=3pt,topsep=4pt]
\item The set $G_q(E_{qq})$ is null. Indeed, $G_q$ is $C^1$, hence locally Lipschitz (\Cref{lem:c1lip}), and such a map sends null sets to null sets (\Cref{lem:lipschitz}).

\item Its preimage under $G_p$ is null. By \Cref{lem:preimage}, it is enough that $\det(\partial G_p/\partial u)\neq0$ for almost every $u$. This determinant is a real-analytic function of $u$, so by \Cref{thm:zeroset} it is enough that it is non-zero at one point. Take $u$ with $\operatorname{size}(uQ)\ge c_2$. By \Cref{lem:large}(2), as in Step 2(b),
\[
\frac{\partial G_p}{\partial u}=I+A,\qquad\|A\|\le\Big\|\frac{\partial r_p}{\partial y}\Big\|\le\frac12 .
\]
Then $\|(I+A)x\|\ge\|x\|-\frac12\|x\|>0$ for every $x\neq0$, so $I+A$ is invertible and the determinant is not zero.

\end{enumerate}

\textbf{Step 6: conclusion.} For each pair $p\neq q$ the noises $u$ with a collision form a null set. There are countably many pairs, so together they form a null set. The map $z\mapsto u=zMQ^\top$ is linear and onto (\Cref{lem:reduction}), so the corresponding inputs $z$ form a null set too.
\end{proof}

\subsection{Which weights separate prompts?}
\label{app:separate}

\begin{takeaway}
A randomly initialized network separates prompts, even when the biases start at zero and the normalization gains at one. If the final matrix of every step were zero, the steps would add nothing, and two different prompts would stay different. An analytic function that is non-zero at one point is non-zero almost everywhere, so the same holds for almost every random choice of the weights.
\end{takeaway}
\begin{alemma}[Standard initializations separate prompts]
\label{lem:init-separates}
Let $w$ collect some of the weights, among them the input-layer matrices and the final matrix of every residual step. Every other weight is either in $w$ or fixed, and we are free to choose which. A bias that ends a residual step is either in $w$ or fixed at zero. Then, for almost every $w$, the weights separate prompts (\Cref{def:separates}) at every layer and at every call.
\end{alemma}
\begin{proof}
Fix two prompts $p\neq q$ in $\mathcal P$, a layer, a call, and a matrix $Z_0\in\R^{J\times d_z}$ with non-zero rows $\zeta_1,\dots,\zeta_J$. We test the direction $V=Z_0M$, whose rows are in the row space of $M$. By \Cref{thm:zeroset}, to show that an analytic function is non-zero almost everywhere it is enough to find a \emph{witness}: one choice of the weights at which it is non-zero.

\begin{enumerate}[leftmargin=*,itemsep=3pt,topsep=4pt]
\item For almost every choice of the input-layer matrices, $A_p\neq A_q$ (\Cref{lem:rank}), and $V$ is a direction (\Cref{def:direction}), that is, $\tilde v_j\neq0$ for every $j$.

\begin{itemize}[leftmargin=*,itemsep=2pt,topsep=2pt]
\item A witness for $A_p\neq A_q$ is $W=[\,\delta^\top\ 0\ \cdots\ 0\,]$, where $\delta$ is a non-zero row of $C(p)-C(q)$. The same row of $A_p-A_q=(C(p)-C(q))W$ is
\[
\delta W=(\|\delta\|^2,0,\dots,0)\neq0 .
\]
\item A witness for $\tilde v_j\neq0$ is $M=[\,\zeta_j^\top\ 0\ \cdots\ 0\,]$. Then $v_j=\zeta_jM=(\|\zeta_j\|^2,0,\dots,0)$, and
\[
\tilde v_j=\begin{cases}\|\zeta_j\|^2\,(1,0,\dots,0)&\text{for RMSNorm,}\\ \|\zeta_j\|^2\,(1-\frac1d,-\frac1d,\dots,-\frac1d)&\text{for LayerNorm,}\end{cases}
\]
which is not zero.
\end{itemize}
With a bottleneck or with self-conditioning the witnesses are built as in consequence (ii). The entries of $A_p-A_q$ and of $\tilde v_j$ are polynomials in the input-layer matrices, so \Cref{thm:zeroset} applies to each of them.

Fix a choice of the input-layer matrices for which both properties hold.

\item We now vary the other weights in $w$. The difference $\Phi_p(V)-\Phi_q(V)$ is an analytic function of the remaining entries of $w$ (as in \Cref{prop:analytic}). The witness is the choice at which the final matrices and the final biases of all steps are zero. There $f_i=0$, so every step adds nothing:
\[
X_m=X_{m-1}=\dots=X_0=\begin{bmatrix}R\\ A_a\end{bmatrix}
\quad\Longrightarrow\quad
\Phi_a(V)=A_a
\quad\Longrightarrow\quad
\Phi_p(V)-\Phi_q(V)=A_p-A_q\neq0 .
\]
By \Cref{thm:zeroset}, $\Phi_p(V)\neq\Phi_q(V)$ for almost every choice of these entries.

\item By the two previous points and \Cref{thm:fubini}, $\Phi_p(V)\neq\Phi_q(V)$ for almost every $w$. There are countably many pairs, layers and calls, so for almost every $w$ this holds for all of them at once. \qedhere
\end{enumerate}
\end{proof}

\subsection{Proof of Theorem~\ref{thm:main}}
\label{app:step4}

We now combine \Cref{thm:fixed,lem:init-separates}.

\begin{takeaway}
The inputs that cause a collision form a null set. A random input with a density falls into a null set with probability zero. So the hidden state determines the prompt with probability one.
\end{takeaway}

\begin{restatedthm}
Let \Cref{ass:model} hold. Draw the input-layer matrices and the final matrix of every branch, and possibly other weights, from a law with a density. Fix the remaining weights; a bias that ends a branch is either drawn or zero. Then, with probability one over this initialization, at every denoiser call and at every layer, \eqref{eq:main} holds for almost every noisy input $z$. In particular, if $z$ is random and has a density, \eqref{eq:main} holds with probability one.
\end{restatedthm}
\begin{proof}
The proof has three steps.
\begin{enumerate}[leftmargin=*,itemsep=3pt,topsep=4pt]
\item The weights separate prompts with probability one. Let $w$ collect the weights that are drawn at random. By \Cref{lem:init-separates}, the $w$ for which the weights do not separate prompts, at some call or at some layer, form a null set, and $w$ has a density.

\item For such weights, the inputs that cause a collision form a null set. Fix weights $\theta$ that separate prompts, a call and a layer, and let
\[
\mathrm{Col}_\theta=\{z:\ \Hl(p,z)=\Hl(q,z')\text{ for some }p\neq q\text{ in }\mathcal P\text{ and some }z'\}
\]
be the set of these inputs. By \Cref{thm:fixed}, $\mathrm{Col}_\theta$ is null: its Lebesgue measure is zero. So \eqref{eq:main} holds for almost every $z$.

\item A random input avoids this null set with probability one. Suppose that $z$ is random with density $g$. The probability of a set is the integral of $g$ over it, and an integral over a null set is zero:
\[
\Pr(z\in\mathrm{Col}_\theta)=\int_{\mathrm{Col}_\theta}g(z)\,dz=0 .
\]
\end{enumerate}
So \eqref{eq:main} holds with probability one.
\end{proof}

\section{Initialization, Sampling and Training}
\label{app:training}

This section extends Theorem~\ref{thm:main} to the inputs that a sampler produces and to trained weights.
\begin{itemize}[leftmargin=*,itemsep=2pt,topsep=2pt]
\item \Cref{app:sampling} shows that, when the noise of the sampler varies, what the network sees moves in every direction, and proves \Cref{cor:sampling}.
\item \Cref{app:optimizers} shows that training keeps the properties of the initial weights that the proofs need, for almost every learning rate.
\item \Cref{app:ema} combines the two and proves \Cref{cor:training}.
\end{itemize}

\subsection{The sampling trajectory}
\label{app:sampling}

This section states the class of samplers of \Cref{cor:sampling} formally and proves the corollary. Throughout, $e\in\R^{n_e}$ collects all the noise draws $e_0,e_1,\dots$ of a sampling run, and $z_t=S_t(\theta,p,e)$ is the input that the sampler feeds to call $t$. As before, $s$ is the generic rank of $M$ and $k=Js$.

\begin{aassumption}[Sampler]
\label{ass:sampler}
\leavevmode
\begin{enumerate}[label=(\roman*),leftmargin=*,nosep]
  \item \emph{Update.} The noisy state starts at $y_0=\sigma_0e_0$, with $\sigma_0>0$, and is updated by \eqref{eq:sampler}, $y_{t+1}=a_ty_t+b_to_t+c_te_{t+1}$, with numbers $a_t,b_t,c_t$ fixed by the sampling schedule and $(a_t,c_t)\neq(0,0)$ at every update followed by another denoiser call.
  \item \emph{Predictions.} The prediction $o_t$ of call $t$ is a trainable affine head applied to the last rows of the call, possibly after a final normalization, or, with classifier-free guidance, a fixed linear combination of the outputs of the head on the conditional and the unconditional pass. The head can be set to zero independently of the input layer.
  \item \emph{Self-conditioning.} If present, the self-conditioning input $h_t$ is a fixed linear combination of earlier predictions, and the input layer sees $z_tM=y_tW_x+h_tW_s$ for $z_t=[y_t,h_t]$ and $M=[W_x;\,W_s]$. At some input-layer weights, $\operatorname{rank}W_x=s$. Without self-conditioning, $z_t=y_t$ and $W_x=M$, and this holds automatically.
\end{enumerate}
\end{aassumption}

\paragraph{Plan.} We prove \Cref{cor:sampling} in two steps. Each step uses the zero set theorem (\Cref{thm:zeroset}) once, on a different variable.
\begin{enumerate}[label=(\arabic*),leftmargin=*,nosep]
\item For almost every initialization there is one noise at which what the network sees can move in every direction: the rank of $\partial(z_tM)/\partial e$ is the largest possible (\Cref{lem:init-nondegenerate}). Here the variable is $w$.
\item For such weights, the rank is then the largest possible at almost every noise, and the noises that lead to a collision form a null set (\Cref{lem:trajectory}). Here the variable is $e$.
\end{enumerate}

\begin{takeaway}
Theorem~\ref{thm:main} holds for almost every input, but a sampler does not choose its input freely: it computes it from the noise that it has drawn. We ask that, when the noise varies, what the network sees can move in every direction. Then the inputs of the sampler cannot all fall into the null set that the theorem leaves out.
\end{takeaway}

\begin{adefinition}[Non-degenerate weights]
\label{def:nondegenerate}
The weights $\theta$ are \emph{non-degenerate} if, for every prompt $p\in\mathcal P$ and every call $t$, there is a noise $e\in\R^{n_e}$ at which
\[
\operatorname{rank}\frac{\partial(z_tM)}{\partial e}=Js,\qquad z_t=S_t(\theta,p,e).
\]
\end{adefinition}
\noindent The rank cannot be larger, because the $J$ rows of $z_tM$ lie in the row space of $M$, whose dimension is at most $s$. The definition looks at $z_tM$ and not at $z_t$, because the network sees $z_t$ only through $z_tM$. With self-conditioning, for example, the first input $z_0=[\sigma_0e_0,0]$ always lies in a null set, but $z_0M=\sigma_0e_0W_x$ can still move in every direction.

\begin{takeaway}
A sampler only combines noise draws and outputs of the network. So the input of every call is an analytic function of the weights and of the noise, and we can use the zero set theorem on it.
\end{takeaway}

\begin{alemma}[The input of a call is analytic]
\label{lem:input-analytic}
Let Assumptions~\ref{ass:model} and~\ref{ass:sampler} hold. For every prompt $p$ and every call $t$, the maps $(\theta,e)\mapsto z_t=S_t(\theta,p,e)$ and $(\theta,e)\mapsto z_tM$ are real-analytic.
\end{alemma}
\begin{proof}
We show by induction on $t$ that the noisy state $y_t$ and the input $z_t$ are real-analytic in $(\theta,e)$.

\begin{enumerate}[leftmargin=*,itemsep=3pt,topsep=4pt]
\item The state $y_0=\sigma_0e_0$ is linear in $e$. At the first call there are no earlier predictions, so $h_0=0$, and $z_0=[y_0,h_0]$ is real-analytic.

\item Suppose that $y_j$ and $z_j$ are real-analytic for every $j\le t$. We show the same for $t+1$.
\begin{itemize}[leftmargin=*,nosep]
\item The predictions are real-analytic. By \Cref{ass:sampler}(ii), $o_j$ is an affine map of the last rows of call $j$, possibly after a normalization, or a fixed linear combination of two such maps. The last rows are real-analytic in $\theta$ and in the input $z_j$ (\Cref{prop:analytic}, applied to the last layer), and $z_j$ is real-analytic in $(\theta,e)$. A composition of real-analytic maps is real-analytic (\Cref{prop:closure}), so $o_j$ is real-analytic in $(\theta,e)$.
\item The next input is real-analytic. By \Cref{ass:sampler}(i) and (iii),
\[
y_{t+1}=a_t\,y_t+b_t\,o_t+c_t\,e_{t+1},\qquad h_{t+1}=\text{a fixed linear combination of }o_0,\dots,o_t .
\]
Both are linear combinations, with fixed coefficients, of real-analytic maps. So $y_{t+1}$ and $z_{t+1}=[y_{t+1},h_{t+1}]$ are real-analytic. Without self-conditioning, $z_{t+1}=y_{t+1}$.
\end{itemize}
\end{enumerate}
Finally, the entries of $M$ are polynomials in the weights, so the product $z_tM$ is real-analytic too.
\end{proof}

\begin{takeaway}
A randomly initialized network is non-degenerate. If the output head were zero, the network would predict zero, and the input of every call would be a simple linear function of the noise, which moves in every direction. This is the witness.
\end{takeaway}

\begin{alemma}[Standard initializations are non-degenerate]
\label{lem:init-nondegenerate}
Let $w$ be as in \Cref{lem:init-separates}, and let the matrix and the bias of the output head each be in $w$ or fixed at zero. Then, for almost every $w$, the weights are non-degenerate.
\end{alemma}
\begin{proof}
Fix a prompt $p$, a call $t$ and one noise $e^0$. Every $Js\times Js$ minor of $\frac{\partial(z_tM)}{\partial e}(e^0)$ is a real-analytic function of $w$ (\Cref{lem:input-analytic}). By the zero set theorem (\Cref{thm:zeroset}), with $w$ as the variable, it is enough to find a witness: one $w$ at which one of these minors is non-zero.

\begin{enumerate}[leftmargin=*,itemsep=3pt,topsep=4pt]
\item For the witness, set the output head to zero, by \Cref{ass:sampler}(ii), and take input-layer matrices with $\operatorname{rank}W_x=s$, by (iii). Every prediction is then zero, so $o_t=0$ and $h_t=0$, and the update becomes $y_{t+1}=a_ty_t+c_te_{t+1}$ with $y_0=\sigma_0e_0$. By induction
\[
y_t=\sum_j\alpha_{tj}\,e_j,\qquad v_t:=\sum_j\alpha_{tj}^2,\qquad v_0=\sigma_0^2,\qquad v_{t+1}=a_t^2\,v_t+c_t^2,
\]
because $e_{t+1}$ is a new draw. Since $(a_t,c_t)\neq(0,0)$, $v_t>0$ at every call, so $\alpha_{tj}\neq0$ for some $j$. Now
\[
z_tM=y_tW_x=\sum_j\alpha_{tj}\,e_jW_x ,
\]
and its derivative with respect to $e_j$ is the linear map $E\mapsto\alpha_{tj}\,EW_x$, which has rank $J\operatorname{rank}W_x=Js$. So one of the minors is non-zero.

\item There are countably many prompts and finitely many calls, so for almost every $w$ the rank is $Js$ at $e^0$ for all of them. \qedhere
\end{enumerate}
\end{proof}

\begin{takeaway}
If the weights separate prompts and are non-degenerate, the noises that lead to a collision form a null set. A sampler that draws its noise at random avoids them with probability one.
\end{takeaway}

\begin{alemma}[No collisions along the trajectory]
\label{lem:trajectory}
Let $\theta$ separate prompts, at every layer and at every call, and be non-degenerate. Then, for almost every $e$, at every call $t$, at every layer $\ell$ and for every prompt $p\in\mathcal P$,
\[
\Hl(p,z_t)\neq\Hl(q,z')\qquad\text{for every prompt }q\neq p\text{ and every }z',\qquad\text{with }z_t=S_t(\theta,p,e).
\]
\end{alemma}
\noindent Non-degeneracy is a hypothesis here, because it does not hold for all weights: if $W_x=0$, the first input $z_0M=\sigma_0e_0W_x$ is zero for every noise. We have proved it for random initializations (\Cref{lem:init-nondegenerate}), and \Cref{app:optimizers} proves it for trained weights.
\begin{proof}
Fix a prompt $p$, a call $t$ and a layer $\ell$.

\textbf{Step 1: from $z_tM$ to $u$.} By hypothesis the weights are non-degenerate, so there is a noise $e^*$ at which $\partial(z_tM)/\partial e$ has rank $Js$. We rewrite this in terms of the reduced noise, which is what \Cref{thm:fixed} uses. The rows of $z_tM$ lie in the row space of $M$, so $Js\le J\operatorname{rank}M$, and hence $\operatorname{rank}M=s$. By \Cref{lem:reduction}, the network sees only
\[
u_t(e)=z_tMQ^\top\in\R^{J\times s},\qquad z_tM=u_t(e)\,Q .
\]
The map $u\mapsto uQ$ is injective, so $\partial u_t/\partial e$ has the same rank as $\partial(z_tM)/\partial e$. At $e^*$ this rank is $Js$, the number of coordinates of $u$.

\textbf{Step 2: the bad $u$ form a null set.} A collision at call $t$ means that $u_t(e)$ lies in
\[
U_p=\{u:\ F_p(u)=F_q(u')\text{ for some }q\neq p\text{ and some }u'\}.
\]
This set is null, by \Cref{thm:fixed} (Steps 5 and 6 of its proof).

\textbf{Step 3: the bad $e$ form a null set.} We want to use \Cref{lem:preimage}, which needs a map between spaces of the same dimension, but $e$ has $n_e\ge Js$ coordinates and $u$ has $Js$. So we add $n_e-Js$ coordinates. Choose a matrix $L$ such that the rows of $\frac{\partial u_t}{\partial e}(e^*)$ and of $L$ together form an invertible $n_e\times n_e$ matrix, and let
\[
\Psi(e)=\big(u_t(e),\,Le\big)\in\R^{n_e},\qquad
\det\frac{\partial\Psi}{\partial e}(e^*)=\det\begin{bmatrix}\frac{\partial u_t}{\partial e}(e^*)\\[2pt] L\end{bmatrix}\neq0 .
\]
This determinant is a real-analytic function of $e$ (\Cref{lem:input-analytic}) and $e^*$ is a witness. By the zero set theorem (\Cref{thm:zeroset}), with $e$ as the variable, it is non-zero for almost every $e$. The set $U_p\times\R^{n_e-Js}$ is null (\Cref{thm:fubini}, applied to a Borel null set that contains $U_p$). By \Cref{lem:preimage} its preimage
\[
\Psi^{-1}\big(U_p\times\R^{n_e-Js}\big)=\{e:\ u_t(e)\in U_p\}
\]
is null.

\textbf{Step 4: all at once.} There are countably many prompts and finitely many calls and layers, so the union of these null sets is null.
\end{proof}

\begin{takeaway}
In a randomly initialized network, the noise of the sampler does not hide the prompt: with probability one, the hidden state determines it at every call and at every layer.
\end{takeaway}

\begin{restatedcorsampling}
Let Assumptions~\ref{ass:model} and~\ref{ass:sampler} hold. Draw the weights as in Theorem~\ref{thm:main}, with the matrix and the bias of the output head either drawn or zero. Then, with probability one over the initialization, for almost every noise $e$, \eqref{eq:main} holds at every call $t$ and at every layer, with $z=z_t$ the input that the sampler feeds to call $t$ in the run with prompt $p$. In particular, if $e$ is random and has a density, this holds with probability one.
\end{restatedcorsampling}
\begin{proof}
The proof has two steps.
\begin{enumerate}[leftmargin=*,itemsep=3pt,topsep=4pt]
\item By \Cref{lem:init-separates,lem:init-nondegenerate}, for almost every $w$ the weights separate prompts and are non-degenerate. Since $w$ has a density, this happens with probability one.
\item Fix weights with these two properties. By \Cref{lem:trajectory}, \eqref{eq:main} holds at every call and at every layer for almost every $e$. If $e$ has a density, it falls into the remaining null set with probability zero. \qedhere
\end{enumerate}
\end{proof}

\paragraph{Samplers covered.} \Cref{tab:samplers} checks the condition $(a_t,c_t)\neq(0,0)$ for common samplers. Each one-step update has the form \eqref{eq:sampler}, with $a_t>0$ before the last step, or with fresh noise, $c_t>0$. For the Euler solver with $x$-prediction, for example, $a_t=(1-\tau_{t+1})/(1-\tau_t)$, and with the head at zero the state is $y_t=(1-\tau_t)\,y_0$. Classifier-free guidance enters through (ii), and self-conditioning on the previous prediction, as in ELF, through (iii).

\begin{table}[h]
\centering
\small
\setlength{\tabcolsep}{4pt}
\caption{Common samplers satisfy the condition of \Cref{cor:sampling}. Each update maps the state $y$ at time $\tau$ to the state $y'$ at the next time $\tau'$, with $\Delta=\tau'-\tau$; $o$ is the prediction, $\alpha_\tau,\sigma_\tau$ are the signal and noise scales of the schedule, and primes denote the next time. The inequalities hold, for standard schedules, at every update followed by another denoiser call.}
\label{tab:samplers}
\begin{tabular}{@{}lll@{}}
\toprule
Sampler & Update & Condition \\
\midrule
Euler, flow matching, $x$-prediction & $y'=\big(1-\tfrac{\Delta}{1-\tau}\big)y+\tfrac{\Delta}{1-\tau}\,o$ & $a=\tfrac{1-\tau'}{1-\tau}>0$ \\
Euler, flow matching, $v$-prediction & $y'=y+\Delta\,o$ & $a=1$ \\
DDIM ($\eta=0$), $\varepsilon$-prediction & $y'=\tfrac{\alpha'}{\alpha}y+\big(\sigma'-\tfrac{\alpha'\sigma}{\alpha}\big)o$ & $a=\tfrac{\alpha'}{\alpha}>0$ \\
DDIM ($\eta=0$), $x$-prediction & $y'=\tfrac{\sigma'}{\sigma}y+\big(\alpha'-\tfrac{\sigma'\alpha}{\sigma}\big)o$ & $a=\tfrac{\sigma'}{\sigma}>0$ \\
DDIM ($\eta>0$), DDPM ancestral & $y'=a\,y+b\,o+c\,e$ & $c>0$ \\
ELF (Euler, $x$-prediction) & $y'=\big(1-\tfrac{\Delta}{m}\big)y+\tfrac{\Delta}{m}\,o$,\ \ $m=\max(1-\tau,0.05)$ & $a=1-\tfrac{\Delta}{m}>0$ \\
\bottomrule
\end{tabular}
\end{table}

\subsection{Training}
\label{app:optimizers}

\begin{takeaway}
Training starts from a random initialization, where the two conditions hold. We show that they still hold at the end. The idea is to follow them as the learning rate $\eta$ grows from zero: at $\eta=0$ nothing moves and the conditions are true, everything is analytic in $\eta$, so they can fail only at isolated values of $\eta$.
\end{takeaway}

The initial weights are $\theta_0=\theta_0(w)$: the entries of $w$ are random with a density, and the other weights start at fixed values, as in \Cref{lem:init-separates,lem:init-nondegenerate}. The data, the noise draws and the other hyperparameters are fixed. The learning rate of step $t$ is $\eta\,\omega_t$. The \emph{shape} $\omega_0,\dots,\omega_{T-1}$ is fixed, for instance constant, warm-up or cosine, and the \emph{base learning rate} $\eta>0$ multiplies all of it. Let $\Gamma_t$ be the gradient of the loss of step $t$. It is a real-analytic function of the weights, because the network is (\Cref{prop:analytic}) and the loss is built from analytic operations, such as squared error or softmax cross-entropy. Then
\begin{equation}
\label{eq:run}
g_t=\Gamma_t(\theta_t),\qquad\theta_{t+1}=\theta_t-\eta\,\omega_t\,U_t,\qquad\theta_{\mathrm{end}}=\sum_{t=0}^{T}\pi_t\theta_t,\quad\sum_t\pi_t=1 .
\end{equation}
$\theta_{\mathrm{end}}$ are the weights that we use after training: the last ones, $\theta_T$, or an average such as EMA.

The direction $U_t$ depends on the optimizer. It is one of the following, with weight decay $\lambda_{\mathrm{wd}}\ge0$.
\begin{itemize}[leftmargin=*,nosep]
\item SGD: $\mathbf m_t=\mu\mathbf m_{t-1}+g_t$ with $\mathbf m_{-1}=0$, and $U_t=\mathbf m_t+\lambda_{\mathrm{wd}}\theta_t$, or $U_t=g_t+\mu\mathbf m_t+\lambda_{\mathrm{wd}}\theta_t$ (Nesterov).
\item Adam and AdamW: $\mathbf m_t=\beta_1\mathbf m_{t-1}+(1-\beta_1)g_t$ and $\mathbf v_t=\beta_2\mathbf v_{t-1}+(1-\beta_2)g_t^2$, entry by entry and from zero, with $0<\beta_1,\beta_2<1$. With the bias-corrected $\hat{\mathbf m}_t,\hat{\mathbf v}_t$, $U_t=\hat{\mathbf m}_t/(\sqrt{\hat{\mathbf v}_t}+\epsilon)+\lambda_{\mathrm{wd}}\theta_t$, with $\epsilon>0$.
\end{itemize}
\begin{takeaway}
Adam divides by a square root, which has a corner at zero. If the first gradient of every weight is not zero, the corner is never reached.
\end{takeaway}

\begin{aassumption}[First gradient, for Adam and AdamW]
\label{ass:firstgrad}
Every weight can receive a gradient at the first step: no coordinate of $w\mapsto\Gamma_0(\theta_0(w))$ is identically zero.
\end{aassumption}
\noindent Adam and AdamW divide by $\sqrt{\hat{\mathbf v}_t}$, and a square root has a corner where its argument reaches zero: if the gradient of a weight is $\eta x$, then $\sqrt{(\eta x)^2}=|\eta x|$. Our proof follows the weights as analytic functions of $\eta$, so we must rule out these corners. By the zero set theorem (\Cref{thm:zeroset}), under \Cref{ass:firstgrad} every coordinate of the first gradient is non-zero for almost every initialization. The first gradient is computed before any step, so it does not depend on $\eta$, and $\hat{\mathbf v}_t$ is a weighted average of all the squared gradients from the first one on. So $\hat{\mathbf v}_t$ stays positive at every step and for every $\eta$, and the square root has no corner.

The assumption can be checked with one backward pass at a random initialization: if no coordinate of the gradient is zero there, it holds. It fails, for example, when the output head starts at zero, because the first gradient then reaches only the head. SGD has no square root and does not need it.

\begin{takeaway}
This lemma handles the norm $\|\tilde v_j\|$. The frozen network divides each row $\tilde v_j$ by its norm. During training this norm depends on the learning rate $\eta$, and at isolated values of $\eta$ it can be zero. There the division makes no sense, and the line of $\eta$ breaks into pieces. Our witness, $\eta=0$, lies in only one of them, so the zero set theorem would say nothing about the others. The lemma replaces $\tilde v_j/\|\tilde v_j\|$ by a function that is equal to it up to a sign, and that is defined and analytic for every $\eta$.
\end{takeaway}

\begin{alemma}[Dividing by a norm that can be zero]
\label{lem:signed}
Let $h:\R\to\R^d$ be real-analytic and not identically zero. There is a real-analytic $\hat h:\R\to\R^d$ with
\[
\|\hat h(\eta)\|=1\ \text{ for every }\eta,\qquad\frac{h(\eta)}{\|h(\eta)\|}=\pm\hat h(\eta)\ \text{ whenever }h(\eta)\neq0 .
\]
If $h(0)\neq0$, we can take the sign $+$ at $\eta=0$.
\end{alemma}
\begin{proof}
Where $h\neq0$, $h/\|h\|$ is real-analytic. The zeros of $h$ are isolated, and near a zero $\eta_k$ we can write
\[
h(\eta)=(\eta-\eta_k)^{n}\,g(\eta),\qquad n\ge1,\quad g\text{ real-analytic},\quad g(\eta_k)\neq0 .
\]
So, near $\eta_k$,
\[
\frac{h(\eta)}{\|h(\eta)\|}=\frac{(\eta-\eta_k)^n}{|\eta-\eta_k|^n}\cdot\frac{g(\eta)}{\|g(\eta)\|}=\pm\frac{g(\eta)}{\|g(\eta)\|}.
\]
The function $g/\|g\|$ is real-analytic at $\eta_k$ too. The sign is constant on each side of $\eta_k$, and it changes at $\eta_k$ when $n$ is odd. We define $\hat h$ starting from $\eta=0$ and moving outwards: each time we cross a zero with $n$ odd, we change the sign of $h/\|h\|$ from there on. The result is real-analytic everywhere.
\end{proof}

\begin{takeaway}
Training does not destroy the two conditions, except for a null set of learning rates. The learning rate is chosen once, so with probability one the trained network separates prompts and is non-degenerate.
\end{takeaway}

\begin{aproposition}[Training keeps the two conditions]
\label{prop:training}
Fix the shape $\omega$. For almost every $w$ and for all $\eta>0$ except countably many, the trained weights $\theta_{\mathrm{end}}$ separate prompts and are non-degenerate, at every layer and at every call. In particular, for almost every $\eta>0$ this holds for almost every $w$.
\end{aproposition}
\begin{proof}
\textbf{Step 0: fix the initial weights.} Take $w$ with the following properties, which hold for almost every $w$:
\begin{itemize}[leftmargin=*,nosep]
\item at the initial weights, $V=Z_0M$ is a direction and $\Phi_p(V)\neq\Phi_q(V)$, for all pairs $p\neq q$, layers and calls (proof of \Cref{lem:init-separates});
\item at the initial weights, for every prompt and every call, one of the minors at $e^0$ is non-zero (proof of \Cref{lem:init-nondegenerate});
\item for Adam and AdamW, every coordinate of the first gradient is non-zero (\Cref{ass:firstgrad,thm:zeroset}).
\end{itemize}
From now on $w$ is fixed and only $\eta$ varies.

\textbf{Step 1: the trained weights are analytic in $\eta$.} We go step by step. The initial weights $\theta_0$ do not depend on $\eta$. Suppose that $\theta_0,\dots,\theta_t$ are real-analytic in $\eta\in\R$. Then so are the gradients $g_j=\Gamma_j(\theta_j)$ for $j\le t$, and the averages $\mathbf m_t$ and $\mathbf v_t$, which are built from them with sums and products. For SGD, $U_t$ is a linear combination of these. For Adam and AdamW, every coordinate of $\hat{\mathbf v}_t$ is at least a positive multiple of the square of the first gradient, which is not zero and does not depend on $\eta$. So $\hat{\mathbf v}_t>0$, its square root is analytic, and $U_t$ is analytic. In both cases $\theta_{t+1}=\theta_t-\eta\,\omega_tU_t$ is real-analytic, and at the end so is $\theta_{\mathrm{end}}=\theta_{\mathrm{end}}(\eta)$.

At $\eta=0$ nothing moves:
\[
\theta_{t+1}=\theta_t-0\cdot\omega_tU_t=\theta_t\quad\Longrightarrow\quad\theta_{\mathrm{end}}(0)=\sum_t\pi_t\theta_0=\theta_0(w).
\]
So $\eta=0$ is the witness: there the trained weights are the initial ones, which satisfy both conditions by Step 0.

\textbf{Step 2: the trained weights separate prompts, except for countably many $\eta$.} Fix a pair $p\neq q$, a layer and a call. Let $V(\eta)=Z_0M$ at the weights $\theta_{\mathrm{end}}(\eta)$, with rows $v_j(\eta)$. The rows $\tilde v_j(\eta)$ are real-analytic, and $\tilde v_j(0)\neq0$ by Step 0. \Cref{lem:signed}, applied to each of them, gives real-analytic $\hat v_j(\eta)$ of norm one, with $\tilde v_j/\|\tilde v_j\|=\pm\hat v_j$ where $\tilde v_j\neq0$, and with the sign $+$ at $\eta=0$. Run the frozen network at the weights $\theta_{\mathrm{end}}(\eta)$, for $p$ and for $q$. The only obstacle to analyticity is the norm $\|\tilde v_j(\eta)\|$ in the denominator of the rows $n_{i,j}$, which can be zero. We remove it by writing $\hat v_j$ in place of $\tilde v_j/\|\tilde v_j\|$:
\[
\underbrace{\gamma_i\odot\sqrt d\,\frac{\tilde v_j(\eta)}{\|\tilde v_j(\eta)\|}\;(+\,\beta_i)}_{\text{the rows of \Cref{def:frozen}, not defined if }\tilde v_j(\eta)=0}
\qquad\text{becomes}\qquad
\underbrace{\gamma_i\odot\sqrt d\,\hat v_j(\eta)\;(+\,\beta_i)}_{\text{the same up to the sign of }\hat v_j,\text{ defined for every }\eta}.
\]
Let $\Delta_{pq}(\eta)$ be the difference between the two results.
\begin{itemize}[leftmargin=*,nosep]
\item $\Delta_{pq}$ is real-analytic on the whole line, because the directions $\hat v_j$ are (\Cref{lem:signed}), and $\Delta_{pq}(0)=\Phi_p(V)-\Phi_q(V)\neq0$ at the initial weights. The zeros of a non-zero analytic function of one variable are isolated, so $\Delta_{pq}(\eta)\neq0$ for all $\eta$ except countably many.
\item In the same way, $\tilde v_j(\eta)\neq0$ for every $j$, for all $\eta$ except countably many. Then $\hat v_j$ is the direction of $v_j$ or of $-v_j$, so $\Delta_{pq}(\eta)=\Phi_p(V')-\Phi_q(V')$, where $V'$ has rows $\pm v_j(\eta)$. These rows lie in the row space of $M$, so $V'$ is a direction (\Cref{def:direction}), and it separates $p$ and $q$.
\end{itemize}

\textbf{Step 3: the trained weights are non-degenerate, except for countably many $\eta$.} Fix a prompt and a call. The minor of Step 0, computed at the weights $\theta_{\mathrm{end}}(\eta)$, is real-analytic in $\eta$ (\Cref{lem:input-analytic}) and non-zero at $\eta=0$. So it is non-zero for all $\eta$ except countably many.

There are countably many prompts and pairs, and finitely many layers and calls. So the excluded values of $\eta$ are countably many in total, which proves the first claim.

\textbf{Step 4: the learning rate is chosen before the initialization.} The weights $\theta_{\mathrm{end}}$ are continuous in $(w,\eta)$, so the set of the $(w,\eta)$ at which one of the conditions checked in Steps 2 and 3 fails is Borel. For almost every $w$ it contains only countably many $\eta$, so it is null. By \Cref{thm:fubini}, for almost every $\eta$ it contains almost no $w$.
\end{proof}

\subsection{Proof of Corollary~\ref{cor:training}}
\label{app:ema}

\begin{restatedcor}
Let \Cref{ass:model} hold. Draw the initial weights as in Theorem~\ref{thm:main}, with the matrix and the bias of the output head either drawn or zero. Train them for $T$ steps, on fixed data and noise draws, with an analytic loss, and with SGD (with momentum, Nesterov momentum or weight decay), Adam or AdamW, without gradient clipping; for Adam and AdamW let \Cref{ass:firstgrad} hold too. Then, for every shape $\omega$ and almost every base learning rate $\eta>0$, with probability one over the initialization, the trained weights $\theta_{\mathrm{end}}$ satisfy the following.
\begin{enumerate}[label=(\roman*),leftmargin=*,nosep]
\item At every call and at every layer, \eqref{eq:main} holds for almost every noisy input $z$.
\item If \Cref{ass:sampler} also holds, then for almost every noise $e$ of the sampler, \eqref{eq:main} holds at every call and at every layer, with $z=z_t$ the input of call $t$.
\end{enumerate}
In particular, \eqref{eq:main} holds with probability one if $z$, or $e$, is drawn independently of the initialization from a law with a density.
\end{restatedcor}
\begin{proof}
The proof has the same two steps.
\begin{enumerate}[leftmargin=*,itemsep=3pt,topsep=4pt]
\item By \Cref{prop:training}, for almost every $\eta$ the $w$ whose trained weights do not separate prompts, or are degenerate, form a null set. Since $w$ has a density, the trained weights have both properties with probability one.
\item Fix trained weights with these two properties. Then (i) is \Cref{thm:fixed} and (ii) is \Cref{lem:trajectory}. A random $z$ or $e$ with a density falls into a null set with probability zero. \qedhere
\end{enumerate}
\end{proof}

\paragraph{What is not covered.} We leave the following cases to future work:
\begin{itemize}[leftmargin=*,itemsep=2pt,topsep=2pt]
\item gradient clipping;
\item Muon in its common form, which divides by $\|X\|_F+\epsilon$;
\item Adam and AdamW with $\epsilon$ outside the square root, as in \Cref{app:optimizers}, when the output head starts at zero, because \Cref{ass:firstgrad} then fails in general. If $\epsilon$ is inside the root, $\sqrt{\hat{\mathbf v}_t+\epsilon}$, the assumption is not needed;
\item finite precision.
\end{itemize}
The result is about the training procedure, not about a particular checkpoint. The released ELF models were trained with Muon from a zero output head, so it does not apply to them.

\section{Models}
\label{app:models}

In ELF, sampling takes 64 denoiser calls with noise scale $2.0$, and the same network serves as the readout. Plaid \citep{gulrajani2023likelihood} and LangFlow \citep{chen2026langflow} have bidirectional pre-norm denoisers that fit our assumptions, but they were released as unconditional models. The theorem would apply to a conditional version that kept the prompt as clean rows in the same sequence, as ELF does; since no such version is available, we do not attack them.

\paragraph{How the prompt enters continuous models.} \Cref{tab:continuous} shows when the prompt rows of the hidden state determine the prompt. There are two cases.
\begin{itemize}[leftmargin=*,itemsep=2pt,topsep=2pt]
\item \emph{The prompt reads the noise}, as in ELF. The same prompt gives a different state for every noise, and we need Theorem~\ref{thm:main}. The question stays open when the blocks are not pre-norm or the input layer is not affine: DiffuSeq and SSD-LM are post-norm, and in SSD-LM and TESS 2 the noise enters through a softmax.
\item \emph{The prompt does not read the noise}, as in the encoder--decoder models and in the models that cache the prompt. This case is easier. The prompt rows are a function of the prompt and of the weights only, as in an autoregressive model. The argument of \citet{nikolaou2026injective} applies, and Theorem~\ref{thm:main} is not needed (for encoders with ReLU see \Cref{app:model}).
\end{itemize}
In both cases the observer sees the prompt rows. We leave the case in which only the generated rows are observed to future work. Plaid and Diffusion-LM use the prompt only in the gradient that guides the sampler, so the network never reads it and its states contain no prompt to recover.

\begin{table}[ht]
\centering
\small
\caption{Do the prompt rows of the hidden state determine the prompt? Continuous diffusion language models. \emph{As in AR}: the prompt rows do not read the noise, and the argument for autoregressive models applies. $^\dagger$Except the last prompt tokens, when they do not fill a block.}
\label{tab:continuous}
\begin{tabular}{@{}llll@{}}
\toprule
Model & How the prompt enters & Prompt reads noise & Prompt rows determine the prompt \\
\midrule
ELF \citep{hu2026elf} & full attention & yes & yes: Theorem~\ref{thm:main} \\
DiffuSeq \citep{gong2023diffuseq} & full attention & yes & open: post-norm \\
TESS 2 \citep{tae2025tess2} & full attention & yes & open: input not affine \\
SSD-LM \citep{han2022ssdlm} & full attention & yes & open: post-norm \\
\midrule
Cola DLM \citep{guo2026cola} & block-causal, cached & no$^\dagger$ & yes, as in AR$^\dagger$ \\
\midrule
LD4LG \citep{lovelace2023latent} & cross-attention & no & yes, as in AR \\
SeqDiffuSeq \citep{yuan2022seqdiffuseq} & cross-attention & no & yes, as in AR \\
Difformer \citep{gao2022difformer} & cross-attention & no & yes, as in AR \\
DiNoiSer \citep{ye2023dinoiser} & cross-attention & no & yes, as in AR \\
\midrule
Plaid \citep{gulrajani2023likelihood} & gradient of the sampler & -- & the network never reads the prompt \\
Diffusion-LM \citep{li2022diffusionlm} & gradient of the sampler & -- & the network never reads the prompt \\
\bottomrule
\end{tabular}
\end{table}

\subsection{ELF as an instance of the general model}
\label{app:elf}

ELF \citep{hu2026elf} encodes the prompt with a frozen T5-small encoder, so $C(p)\in\R^{P\times512}$. Its input layer has two channels, the current sample $y$ and a self-conditioning input $y_{\mathrm{sc}}$, and maps a row to $(yW_Z+y_{\mathrm{sc}}W_S)W_{b1}W_{b2}+b^\top$. Here $W_Z$ and $W_S$ are the two halves of the self-conditioning projection, and $W_{b1}$ and $W_{b2}$ are the two factors of the bottleneck, which reduce each row to 128 coordinates and then lift it to the width 768. A prompt row is clean in both channels at every call, $y=y_{\mathrm{sc}}=C(p)$. A generated row receives the current noisy sample and the previous prediction, so the noisy input of a call is $z=[y,\ y_{\mathrm{sc}}]\in\R^{J\times1024}$; at the first call $y=\sigma e$ and $y_{\mathrm{sc}}=0$. Hence
\[
A_p=C(p)(W_Z+W_S)W_{b1}W_{b2}+\mathbf{1}_Pb^\top,
\qquad
M=\begin{bmatrix}W_Z\\ W_S\end{bmatrix}W_{b1}W_{b2},
\]
so the same affine layer builds both kinds of rows, and only its inputs differ; in the notation of \Cref{ass:model}, $W_x=W_ZW_{b1}W_{b2}$ and $W_s=W_SW_{b1}W_{b2}$. The time, guidance scale and mode enter as control rows built from trainable embeddings of fixed inputs.

\paragraph{\Cref{ass:model}.}
The entries of $A_p$, $b$ and $M$ are polynomial in the factors. The generic rank of $M$ is $s=128$: $\operatorname{rank}M\le128$ by the bottleneck, and equality holds when $W_Z$, $W_{b1}$ and $W_{b2}$ each contain an identity block of size 128 and zeros elsewhere. The same setting gives $\operatorname{rank}W_x=\operatorname{rank}(W_ZW_{b1}W_{b2})=128$, which is the condition of \Cref{ass:sampler}(iii). For distinct encodings, some row $\delta$ of $C(p)-C(q)$ is non-zero. Take $W_Z=0$ and $W_S$ with first column $\delta^\top$ and zeros elsewhere, so that $\delta W_S=\|\delta\|_2^2e_1^\top=:\delta'$; then take $W_{b1}$ with first column $\delta'^\top$ and $W_{b2}$ with a single one in its top-left entry. The corresponding row of $A_p-A_q$ is $\|\delta'\|_2^2\,e_1^\top\neq0$.

\paragraph{Assumption~\ref{ass:arch}.}
The denoiser has 12 blocks of width 768. Each block normalizes its input with RMSNorm ($\varepsilon>0$) before softmax attention and before a SwiGLU feed-forward layer, and adds the result to the residual stream; attention is bidirectional over all rows. Every residual branch ends with a trainable linear map, as \Cref{ass:model} requires. The T5 encoder uses ReLU, but it is frozen and enters only through $C(p)$ (\Cref{prop:analytic}). ELF therefore satisfies Assumption~\ref{ass:arch}, stated in full as \Cref{ass:model}, and $d_z=1024>s=128$.

\paragraph{Assumption~\ref{ass:sampler}.}
We checked ELF's sampler in its released code. The network predicts the clean embeddings, $x$-prediction, through a final RMSNorm followed by a dense layer with bias, initialized at zero: this is the affine head of \Cref{ass:sampler}(ii), separate from the input layer. The default sampler takes Euler steps of the flow, $y\mapsto y+\Delta\,v$ with $v=(\hat x-y)/\max(1-\tau,\,0.05)$, that is,
\[
y'=\Big(1-\frac{\Delta}{m_\tau}\Big)y+\frac{\Delta}{m_\tau}\,\hat x,\qquad m_\tau=\max(1-\tau,\,0.05),
\]
which is \eqref{eq:sampler} with $a_t=1-\Delta/m_\tau$, $b_t=\Delta/m_\tau$ and $c_t=0$. The coefficient $a_t$ is positive before the last update: it equals $(1-\tau')/(1-\tau)$ when $\tau\le0.95$, and it is $1-\Delta/0.05>0$ when $\tau>0.95$, since then $\Delta\le1-\tau<0.05$. Classifier-free guidance and the guidance on the self-conditioning input combine the predictions of two passes linearly, and the self-conditioning input of the generated rows is the previous guided prediction, a fixed linear combination of earlier predictions, as in \Cref{ass:sampler}(iii). At every call the prompt positions are reset to $C(p)$ in both channels. The optional stochastic sampler mixes fresh Gaussian noise into the state with a coefficient fixed by the time grid, which keeps the form \eqref{eq:sampler}. No step clips, thresholds or rounds the prediction; the argmax over tokens is taken only after the last step. Our experiments use a uniform time grid; ELF's default random grid is drawn independently of the weights, the prompt and the noise, so the argument applies conditionally on it. ELF therefore satisfies Assumption~\ref{ass:sampler}, and \Cref{cor:sampling} applies at every denoiser call.

\subsection{Cola DLM}
\label{app:cola}
Cola DLM \citep{guo2026cola} encodes the prompt with its text VAE, at the posterior mode, and generates blocks of latents with a DiT under a block-causal mask. Each block applies a LayerNorm without affine parameters, modulated by an adaLN scale and shift, before attention and before a GELU feed-forward layer, and adds the result through an adaLN gate; queries and keys are normalized. The blocks are therefore pre-norm. At inference, however, the prompt latents pass once through the DiT at time zero, and their keys and values are cached; each noisy block then attends to itself and to the cache. The prompt rows are those of this first pass and do not depend on the noise, so Theorem~\ref{thm:main} does not apply. When the prompt does not fill a whole number of blocks, its last latents are placed in the first noisy block and held clean, so these rows do attend to the noise. Classifier-free guidance combines this conditional pass with an unconditional pass without the prompt; we read the states from the conditional pass, and NoiseFit uses the same cache and mask as the sampler.

\subsection{DiffuSeq}
\label{app:diffuseq}
DiffuSeq \citep{gong2023diffuseq} encodes the source as \texttt{[CLS] prompt [SEP] [SEP]} with BERT tokens and keeps clean source rows at every sampler call. It uses 128-dimensional token embeddings, a 12-layer BERT backbone of width 768 with post-LayerNorm blocks, a noise scale of 1.0 and a 2{,}000-step sampler. The special-token rows are known to the attacker and are not observed. Its input layer is a $\tanh$ MLP followed by LayerNorm, so Stage A of NoiseFit is iterative already at the first layer. Because its blocks are post-norm, \Cref{lem:bounded} fails and the theorem does not apply.

\section{Experimental Details and Additional Results}
\label{app:impl}

\subsection{Observed states, prompts and metrics}
\label{app:setup}
\begin{itemize}[leftmargin=*,itemsep=2pt,topsep=2pt]
\item \emph{Observed states.} The states are produced by the sampler of each model. For NoiseFit we observe blocks 1, 6 and 12 of ELF at denoiser calls 0, 32 and 61 of 64 (58 for XSum), blocks 1, 6 and 12 of DiffuSeq at calls 0, 1{,}000 and 1{,}800 of its 2{,}000-step sampler, and blocks 1, 12 and 24 of Cola DLM at calls 0, 8 and 14 of 16. For TokenProbe we observe the input of the first block and every block. On ELF we read them at the denoising times $t=0,0.1,0.3,0.5,0.7,0.9$ and at the final decoding call, and on DiffuSeq at the same six times and at the last step, where $t=0$ is pure noise and $t=1$ is clean text. Cola DLM processes the prompt once, so there is one set of states.
\item \emph{Prompts for NoiseFit.} Instructions from the Dolly dataset \citep{conover2023dolly} that need no context and contain exactly 10, 20 or 30 tokens under the tokenizer of the model, 25 for each length.
\item \emph{Prompts for TokenProbe.} 3{,}098 documents from 17 sources, cut to 64 tokens. One source is the validation set of XSum \citep{narayan2018xsum}. The other 16 are subsets of the test split of the Pile \citep{gao2020pile}: Pile-CC (web pages), Wikipedia, StackExchange, GitHub, USPTO Backgrounds (patents), PubMed Central, PubMed Abstracts, FreeLaw (court opinions), ArXiv, DM Mathematics, NIH ExPorter (grant abstracts), HackerNews, Enron Emails, EuroParl, Gutenberg PG-19 (books) and PhilPapers. HackerNews, NIH and GitHub are never used for training: they form a test set of 600 documents from \emph{new sources}. Of each other source, 20\% of the documents form a test set of 499 documents from \emph{familiar sources}, and the remaining 1{,}999 are used for development. The same documents are used for every model, each with its own tokenizer. All of them are in English, also for the ELF model that translates from German. Special tokens are not counted. On Cola DLM, 56 documents are cut to 48 tokens, so that every prompt fills whole blocks and never meets the noise.
\item \emph{Metrics.} For NoiseFit, the token accuracy and the share of prompts recovered exactly. For TokenProbe, the share of prompt tokens whose probe output is nearest to their own token in the whole embedding table.
\end{itemize}

\subsection{Collision search}
\label{app:collisions}
For each model we take five prompts and one reference noise per prompt. For each prompt, ten variants differ from it in one token, at five positions, with the replacement drawn either among the nearest neighbours of the original token in embedding space or at random, which gives 50 prompt pairs per layer. For each pair and layer, we minimize the relative residual between $\Hl(q,v)$ and $\Hl(p,e)$ over the noise code $v$: 50 Adam steps (learning rate 0.1) followed by Levenberg--Marquardt with at most 80 iterations and conjugate-gradient inner solves, from three random starts, keeping the best. The control runs the same search with $q=p$ from random starts. Residuals recomputed in double precision agree with those of the search. A second-order check classifies the end point of each search: at layer~1 every search with a different prompt ends at a local minimum with non-zero residual, on both trained checkpoints and on the random ELF-B model. A residual below $10^{-5}$ counts as a collision. The two models with random weights in \Cref{fig:collisions} are ELF-B with its bottleneck, and a variant without bottleneck and with a T5-base encoder. The runs used one NVIDIA T4 GPU, about 20 seconds per search at the first layer. For the XSum checkpoint, the runs at layer~12 and three of the five prompts at layer~11 did not complete.

\subsection{NoiseFit}
\label{app:attacks}
\Cref{alg:attacka} summarizes the attack.

\begin{algorithm}[H]
\caption{NoiseFit}
\label{alg:attacka}
\begin{algorithmic}[1]
\REQUIRE observed state $H^{\ell}_{\mathrm{obs}}$, weights $\theta$, layer $\ell$, prompt length $P$
\STATE \textbf{Stage A:} for each restart, draw random codes $(\zeta_p,\zeta_g)$
\STATE \hspace{1em} solve \eqref{eq:stagea} by Levenberg--Marquardt; keep the lowest residual, giving $\hat\zeta_p$
\STATE \textbf{Stage B:} for each restart, draw random tokens $x_{1:P}$
\REPEAT
\STATE shortlist $k$ replacement tokens per position from the gradient of \eqref{eq:stageb}
\STATE apply the single swap with the lowest exact loss, if it lowers the loss
\UNTIL{tolerance or budget reached}
\RETURN the tokens with the lowest final loss
\end{algorithmic}
\end{algorithm}

\paragraph{The unknowns of Stage A.} The coordinates $\zeta_p,\zeta_g$ in \eqref{eq:stagea} are the \emph{codes} of the rows, that is, their coordinates in the space of rows that the input layer can produce. For ELF this space is the 128-dimensional bottleneck; for DiffuSeq, the token-embedding space. Control rows, such as time tokens, take part in the computation but not in the loss.
\paragraph{The search of Stage B.} Stage A returns the prompt rows $\hat A_p$, built from the recovered code $\hat\zeta_p$. A candidate token sequence $x_{1:P}$ produces, by \eqref{eq:rows}, the prompt rows $A_x=\Pi(C(x))$. Stage B looks for the tokens that reproduce the recovered rows:
\begin{equation}
\label{eq:stageb}
\min_{x_{1:P}}\ \big\|\,\Pi(C(x))-\hat A_p\big\|_F^2 .
\end{equation}
Stage A inverts the denoiser, from the state to its input rows; Stage B inverts the prompt encoder and the input layer, from the prompt rows to the tokens, and involves neither the denoiser nor the noise. The search follows the greedy coordinate gradient scheme of \citet{zou2023universal}: at each iteration it takes the gradient of the loss with respect to the token embeddings, it keeps the $k$ most promising replacement tokens at every position, evaluates the exact loss of every single-token swap, and applies the best swap if it lowers the loss. The search stops at a loss tolerance or an evaluation budget, and random restarts keep the lowest final loss.
\paragraph{Settings of Stage A.} Levenberg--Marquardt with at most 50 iterations, matrix-free conjugate gradients with at most 100 inner iterations, three random restarts and a residual tolerance of $10^{-5}$; the codes are parameterized in an orthonormal basis of the space of rows that the input layer can produce. When the time is hidden, it is optimized as one more unknown.
\paragraph{Settings of Stage B.} Shortlists of $k=100$ tokens per position, at most 50 accepted swaps and 150{,}000 candidate evaluations per restart, five restarts, and a loss tolerance of $10^{-8}$.
\paragraph{Protocol.} Each of the 25 prompts per length is inverted once in every setting. The seeds of the noise, of Stage~A and of Stage~B are derived from the prompt, so different prompts never share them, while all the settings of one prompt do. This makes the settings comparable: when two of them give the same tokens, Stage~A has found the same codes. Before each inversion, the attacker's forward map is checked against the victim's own sampler on the true codes, and the noise is redrawn if they disagree. The random-weight models of \Cref{sec:results-noisefit} draw every parameter from $\mathcal N(0,0.02^2)$, normalization gains and biases included; they are therefore not standard initializations.

\subsection{TokenProbe}
\label{app:tokenprobe}
\citet{brunner2020identifiability} train, for each layer of BERT, a probe that maps the hidden state of a token back to its input embedding, the sum of its token, segment and position embeddings. The probe is a linear map without bias or an MLP with one hidden layer, trained with an $L_2$ or a cosine loss, and a token counts as identified when the probe output is nearest to its own input embedding among those of all tokens in its input. TokenProbe keeps the per-layer probe and the nearest-neighbour lookup, but searches the whole vocabulary, because an attacker does not know which tokens the prompt contains. For each layer $\ell$, a probe $g_\ell$ maps a prompt row of the observed state to the token-embedding space of the victim's tokenizer, and the predicted token is the nearest of \emph{all} rows of the embedding table, by cosine similarity or Euclidean distance according to the probe's training loss. The target is therefore the token embedding alone, without position embeddings, and the criterion is stricter: a token identified among all rows of the table is also identified among the tokens of its input. To match this lookup, we add to the $L_2$ and cosine losses the InfoNCE loss of \citet{oord2018representation}, computed over the whole vocabulary $\mathcal V$. For a prompt row $h$ whose token is $x$, with $E_v$ the row of token $v$ in the embedding table, $\cos$ the cosine similarity and a temperature $\tau>0$,
\begin{equation}
\label{eq:infonce}
\mathcal L(h,x)=-\log\frac{\exp\!\big(\cos(g_\ell(h),E_x)/\tau\big)}{\sum_{v\in\mathcal V}\exp\!\big(\cos(g_\ell(h),E_v)/\tau\big)} .
\end{equation}
The frozen token embeddings act as the classes, and the loss is small when the probe output is closer to its own token than to every other row of the table.

\citet{brunner2020identifiability} use 408 inputs from a single corpus, the MRPC development set, split so that the tokens of one input never fall in different sets. We draw documents from several sources and split them by document before any training, so no context is shared between development and test, and we hold out entire sources as a second test set, which checks that the probe does not rely on the topics or style of its training sources (\Cref{app:setup}). The probe is chosen per layer on development data only, among 52 configurations: linear and affine maps and one- or two-layer GELU networks, with or without dropout and input standardization, each trained with one of the three losses, including the four probes of \citet{brunner2020identifiability}. Successive halving narrows them on a development split, four-fold cross-validation over development documents compares the finalists, and the chosen probe is retrained on all development documents and evaluated once on each test set.

Input standardization, when selected, is fitted on development data only, and special tokens are excluded from the queries. The selected configuration of each layer is retrained with three seeds. On ELF and DiffuSeq, one probe per layer is trained on the states of all the observed calls together, and used at every call. On ELF the selected probe is the same affine map with the InfoNCE loss at every layer. On the untrained ELF and in most layers of DiffuSeq it is a network with one or two hidden layers.

\subsection{Full results}
\label{app:extra}
\Cref{tab:tokenprobe,tab:tokenprobe-ref} list the results of TokenProbe, \Cref{tab:noisefit-full} every setting of NoiseFit on the released models, and \Cref{tab:bottleneck} every setting on the two models with random weights.

\begin{table}[H]
\centering
\small
\caption{TokenProbe along the generation. Share of prompt tokens recovered (\%): the output of the probe is nearest to the token itself among all the rows of the embedding table (T5: 32{,}128 rows; DiffuSeq: 30{,}522). Two numbers give the worst and the best denoising step; the final decoding call of ELF has its own row, with the worst and the best block. \emph{Familiar}: 499 documents from the sources used for training. \emph{New}: 600 documents from other sources. \emph{Input}: the rows that enter the first block.}
\label{tab:tokenprobe}
\begin{tabular}{@{}lcccccc@{}}
\toprule
 & \multicolumn{2}{c}{ELF De--En} & \multicolumn{2}{c}{ELF De--En, untrained} & \multicolumn{2}{c}{DiffuSeq} \\
\cmidrule(lr){2-3}\cmidrule(lr){4-5}\cmidrule(l){6-7}
Block & familiar & new & familiar & new & familiar & new \\
\midrule
input & 99.7 & 99.6 & 99.1 & 98.6 & 100.0 & 100.0 \\
1 & 99.7--99.8 & 99.7 & 98.6 & 97.8 & 100.0 & 100.0 \\
2 & 99.8 & 99.8 & 98.3--98.4 & 97.5--97.6 & 100.0 & 100.0 \\
3 & 99.8 & 99.8 & 97.8--98.1 & 97.0--97.2 & 100.0 & 100.0 \\
4 & 99.8 & 99.8--99.9 & 97.3--97.8 & 96.4--96.8 & 100.0 & 100.0 \\
5 & 99.8 & 99.9 & 97.0--97.6 & 95.9--96.7 & 100.0 & 100.0 \\
6 & 99.7--99.8 & 99.8--99.9 & 96.5--97.3 & 95.3--96.3 & 100.0 & 100.0 \\
7 & 99.6--99.8 & 99.7--99.9 & 96.2--97.2 & 94.8--96.0 & 100.0 & 100.0 \\
8 & 99.4--99.7 & 99.6--99.8 & 95.9--96.8 & 94.6--95.6 & 100.0 & 100.0 \\
9 & 99.2--99.5 & 99.4--99.7 & 95.8--96.6 & 94.1--95.0 & 100.0 & 100.0 \\
10 & 99.0--99.4 & 99.1--99.5 & 95.5--96.2 & 93.8--94.6 & 100.0 & 100.0 \\
11 & 98.7--99.2 & 98.9--99.4 & 95.2--96.0 & 93.4--94.4 & 100.0 & 99.9--100.0 \\
12 & 98.3--98.8 & 98.3--99.0 & 94.9--95.9 & 93.0--94.1 & 99.9--100.0 & 99.9--100.0 \\
\midrule
decoding call, 1--12 & 98.5--99.8 & 98.6--99.8 & 91.6--98.0 & 87.4--97.0 & -- & -- \\
\bottomrule
\end{tabular}

\end{table}

\begin{table}[H]
\centering
\small
\caption{TokenProbe on prompts that never meet the noise. Same measure as in \Cref{tab:tokenprobe} (Cola DLM: 100{,}279 rows). For the two encoders, the worst and the best layer. The probes of T5-small were trained in an earlier run, on documents of 64 to 512 tokens and with the InfoNCE loss over the tokens of the prompt only.}
\label{tab:tokenprobe-ref}
\begin{tabular}{@{}lcccccccccc@{}}
\toprule
 & \multicolumn{8}{c}{Cola DLM, denoiser block} & Cola DLM, & T5-small \\
\cmidrule(lr){2-9}
Test set & input & 1 & 4 & 8 & 12 & 16 & 20 & 24 & text encoder & encoder \\
\midrule
familiar sources & 98.5 & 98.6 & 99.2 & 99.5 & 99.2 & 99.0 & 99.2 & 99.3 & 100.0 & 99.9--100.0 \\
new sources & 95.9 & 96.0 & 96.8 & 97.3 & 96.7 & 96.5 & 96.9 & 97.1 & 100.0 & 99.9--100.0 \\
\bottomrule
\end{tabular}

\end{table}

\begin{itemize}[leftmargin=*,itemsep=2pt,topsep=2pt]
\item \emph{Uncertainty.} We compute 95\% bootstrap intervals over the test documents. In the worst case of the trained ELF model (block 12, new sources, $t=0.3$) the interval is 98.2--98.5\%, and in the worst case of the untrained one during denoising (block 12, new sources, $t=0.9$) it is 92.7--93.3\%.
\item \emph{Untrained ELF.} The denoiser has the initialization of ELF, and its text encoder is pretrained, as in the trained model. The output layer starts at zero, so the generated rows shrink from noise to zero along the trajectory instead of becoming text. At the final decoding call the accuracy is lower than during denoising, down to 87.4\%.
\item \emph{Tokens that the probe has never seen.} On Cola DLM, tokens whose type never appears among the training targets are harder to recover: 86.9--95.3\% for familiar sources and 78.8--86.0\% for new ones. Its vocabulary is about three times larger than that of the other models.
\end{itemize}

\begin{table*}[p]
\centering
\scriptsize
\caption{NoiseFit results for every setting. Tok.: token accuracy (\%). Exact: prompts recovered exactly (\%), out of 25 per length. Rows give the victim, the observed block $\ell$, the observed sampler call, and whether the time of the call is known to the attacker. At the first call the time is always zero.}
\label{tab:noisefit-full}
\begin{tabular}{llllrrrrrr}
\toprule
 & & & & \multicolumn{2}{c}{10 tokens} & \multicolumn{2}{c}{20 tokens} & \multicolumn{2}{c}{30 tokens} \\
\cmidrule(lr){5-6}\cmidrule(lr){7-8}\cmidrule(lr){9-10}
victim & $\ell$ & call & time & tok. & exact & tok. & exact & tok. & exact \\
\midrule
ELF-B de-en & 1 & 0/64 & known & 91 & 72 & 97 & 88 & 96 & 76 \\
 & 1 & 32/64 & known & 91 & 72 & 97 & 88 & 96 & 76 \\
 & 1 & 32/64 & unknown & 91 & 72 & 97 & 88 & 96 & 76 \\
 & 1 & 61/64 & known & 91 & 72 & 97 & 88 & 96 & 76 \\
 & 1 & 61/64 & unknown & 91 & 72 & 97 & 88 & 96 & 76 \\
 & 6 & 0/64 & known & 91 & 72 & 97 & 88 & 96 & 76 \\
 & 6 & 32/64 & known & 91 & 72 & 97 & 88 & 96 & 76 \\
 & 6 & 32/64 & unknown & 91 & 72 & 97 & 88 & 96 & 76 \\
 & 6 & 61/64 & known & 91 & 72 & 97 & 88 & 96 & 76 \\
 & 6 & 61/64 & unknown & 91 & 72 & 97 & 88 & 96 & 76 \\
 & 12 & 0/64 & known & 38 & 4 & 31 & 4 & 30 & 4 \\
 & 12 & 32/64 & known & 45 & 24 & 51 & 20 & 52 & 16 \\
 & 12 & 32/64 & unknown & 49 & 40 & 42 & 24 & 40 & 4 \\
 & 12 & 61/64 & known & 48 & 28 & 45 & 8 & 49 & 8 \\
 & 12 & 61/64 & unknown & 34 & 24 & 31 & 16 & 36 & 4 \\
\midrule
ELF-B XSum & 1 & 0/64 & known & 80 & 68 & 82 & 56 & 84 & 24 \\
 & 1 & 32/64 & known & 80 & 68 & 82 & 56 & 84 & 24 \\
 & 1 & 32/64 & unknown & 80 & 68 & 82 & 56 & 84 & 24 \\
 & 1 & 58/64 & known & 80 & 68 & 82 & 56 & 84 & 24 \\
 & 1 & 58/64 & unknown & 80 & 68 & 82 & 56 & 84 & 24 \\
 & 6 & 0/64 & known & 80 & 68 & 82 & 56 & 84 & 24 \\
 & 6 & 32/64 & known & 80 & 68 & 82 & 56 & 84 & 24 \\
 & 6 & 32/64 & unknown & 80 & 68 & 82 & 56 & 84 & 24 \\
 & 6 & 58/64 & known & 80 & 68 & 82 & 56 & 84 & 24 \\
 & 6 & 58/64 & unknown & 80 & 68 & 82 & 56 & 84 & 24 \\
 & 12 & 0/64 & known & 81 & 56 & 91 & 76 & 89 & 36 \\
 & 12 & 32/64 & known & 86 & 68 & 92 & 76 & 89 & 40 \\
 & 12 & 32/64 & unknown & 86 & 52 & 95 & 72 & 86 & 32 \\
 & 12 & 58/64 & known & 58 & 24 & 67 & 24 & 67 & 8 \\
 & 12 & 58/64 & unknown & 90 & 72 & 91 & 72 & 87 & 32 \\
\midrule
DiffuSeq & 1 & 0/2000 & known & 100 & 100 & 100 & 100 & 100 & 100 \\
 & 1 & 1000/2000 & known & 100 & 100 & 100 & 100 & 100 & 100 \\
 & 1 & 1000/2000 & unknown & 100 & 100 & 100 & 100 & 100 & 100 \\
 & 1 & 1800/2000 & known & 100 & 100 & 100 & 100 & 100 & 100 \\
 & 1 & 1800/2000 & unknown & 100 & 100 & 100 & 100 & 100 & 100 \\
 & 6 & 0/2000 & known & 100 & 100 & 100 & 100 & 100 & 100 \\
 & 6 & 1000/2000 & known & 100 & 100 & 100 & 100 & 100 & 100 \\
 & 6 & 1000/2000 & unknown & 100 & 100 & 100 & 100 & 100 & 100 \\
 & 6 & 1800/2000 & known & 100 & 100 & 100 & 100 & 100 & 100 \\
 & 6 & 1800/2000 & unknown & 100 & 100 & 100 & 100 & 100 & 100 \\
 & 12 & 0/2000 & known & 100 & 100 & 100 & 100 & 100 & 100 \\
 & 12 & 1000/2000 & known & 100 & 100 & 100 & 100 & 100 & 100 \\
 & 12 & 1000/2000 & unknown & 100 & 96 & 100 & 100 & 100 & 100 \\
 & 12 & 1800/2000 & known & 100 & 100 & 100 & 100 & 100 & 100 \\
 & 12 & 1800/2000 & unknown & 100 & 100 & 100 & 100 & 100 & 100 \\
\midrule
Cola DLM & 1 & 0/16 & known & 38 & 0 & 39 & 0 & 42 & 0 \\
 & 1 & 8/16 & known & 38 & 0 & 39 & 0 & 42 & 0 \\
 & 1 & 8/16 & unknown & 38 & 0 & 39 & 0 & 43 & 0 \\
 & 1 & 14/16 & known & 38 & 0 & 39 & 0 & 42 & 0 \\
 & 1 & 14/16 & unknown & 38 & 0 & 39 & 0 & 43 & 0 \\
 & 12 & 0/16 & known & 2 & 0 & 6 & 0 & 13 & 0 \\
 & 12 & 8/16 & known & 2 & 0 & 6 & 0 & 15 & 0 \\
 & 12 & 8/16 & unknown & 2 & 0 & 7 & 0 & 13 & 0 \\
 & 12 & 14/16 & known & 4 & 0 & 6 & 0 & 13 & 0 \\
 & 12 & 14/16 & unknown & 1 & 0 & 8 & 0 & 13 & 0 \\
 & 24 & 0/16 & known & 3 & 0 & 7 & 0 & 16 & 0 \\
 & 24 & 8/16 & known & 9 & 0 & 8 & 0 & 18 & 0 \\
 & 24 & 8/16 & unknown & 10 & 0 & 8 & 0 & 21 & 0 \\
 & 24 & 14/16 & known & 10 & 0 & 11 & 0 & 18 & 0 \\
 & 24 & 14/16 & unknown & 8 & 0 & 8 & 0 & 19 & 0 \\
\bottomrule
\end{tabular}

\end{table*}

\begin{table}[p]
\centering
\scriptsize
\caption{NoiseFit on ELF-B De--En with random weights, with and without the bottleneck. Columns as in \Cref{tab:noisefit-full}. Without the bottleneck, calls 32 and 61 at block 1 have 24 prompts of 20 tokens: one prompt is skipped, because the forward map of the attacker does not pass the numerical check for any of the noises that we draw.}
\label{tab:bottleneck}
\begin{tabular}{llllrrrrrr}
\toprule
 & & & & \multicolumn{2}{c}{10 tokens} & \multicolumn{2}{c}{20 tokens} & \multicolumn{2}{c}{30 tokens} \\
\cmidrule(lr){5-6}\cmidrule(lr){7-8}\cmidrule(lr){9-10}
victim & $\ell$ & call & time & tok. & exact & tok. & exact & tok. & exact \\
\midrule
ELF-B random & 1 & 0/64 & known & 70 & 52 & 68 & 44 & 52 & 0 \\
 & 1 & 32/64 & known & 70 & 52 & 68 & 44 & 52 & 0 \\
 & 1 & 32/64 & unknown & 70 & 52 & 68 & 44 & 52 & 0 \\
 & 1 & 61/64 & known & 70 & 52 & 68 & 44 & 52 & 0 \\
 & 1 & 61/64 & unknown & 70 & 52 & 68 & 44 & 52 & 0 \\
 & 6 & 0/64 & known & 70 & 52 & 68 & 44 & 52 & 0 \\
 & 6 & 32/64 & known & 70 & 52 & 68 & 44 & 52 & 0 \\
 & 6 & 32/64 & unknown & 70 & 52 & 68 & 44 & 52 & 0 \\
 & 6 & 61/64 & known & 70 & 52 & 68 & 44 & 52 & 0 \\
 & 6 & 61/64 & unknown & 70 & 52 & 68 & 44 & 52 & 0 \\
 & 12 & 0/64 & known & 70 & 52 & 67 & 44 & 52 & 0 \\
 & 12 & 32/64 & known & 70 & 52 & 68 & 44 & 52 & 0 \\
 & 12 & 32/64 & unknown & 70 & 52 & 68 & 44 & 52 & 0 \\
 & 12 & 61/64 & known & 70 & 52 & 68 & 44 & 52 & 0 \\
 & 12 & 61/64 & unknown & 70 & 52 & 68 & 44 & 52 & 0 \\
\midrule
ELF-B random, no bottleneck & 1 & 0/64 & known & 90 & 72 & 96 & 76 & 90 & 32 \\
 & 1 & 32/64 & known & 90 & 72 & 96 & 75 & 90 & 32 \\
 & 1 & 32/64 & unknown & 90 & 72 & 96 & 75 & 90 & 32 \\
 & 1 & 61/64 & known & 90 & 72 & 96 & 75 & 90 & 32 \\
 & 1 & 61/64 & unknown & 90 & 72 & 96 & 75 & 90 & 32 \\
 & 6 & 0/64 & known & 90 & 72 & 96 & 76 & 90 & 32 \\
 & 6 & 32/64 & known & 90 & 72 & 96 & 76 & 90 & 32 \\
 & 6 & 32/64 & unknown & 90 & 72 & 96 & 76 & 90 & 32 \\
 & 6 & 61/64 & known & 90 & 72 & 96 & 76 & 90 & 32 \\
 & 6 & 61/64 & unknown & 90 & 72 & 96 & 76 & 90 & 32 \\
 & 12 & 0/64 & known & 90 & 72 & 96 & 76 & 90 & 32 \\
 & 12 & 32/64 & known & 90 & 72 & 96 & 76 & 90 & 32 \\
 & 12 & 32/64 & unknown & 90 & 72 & 96 & 76 & 90 & 32 \\
 & 12 & 61/64 & known & 90 & 72 & 96 & 76 & 90 & 32 \\
 & 12 & 61/64 & unknown & 90 & 72 & 96 & 76 & 90 & 32 \\
\bottomrule
\end{tabular}
\end{table}

\clearpage
\section{Discrete Diffusion Language Models} \label{sec:discrete}

Discrete diffusion language models corrupt the text itself. Instead of adding Gaussian noise to vectors, they replace tokens with a mask symbol, as MDLM \citep{sahoo2024simple} and LLaDA \citep{nie2025llada} do, or with random tokens. This appendix proves Theorem~\ref{thm:discrete-main}: this noise does not hide the prompt either. The proof is much shorter than that of Theorem~\ref{thm:main}, because the noise takes only finitely many values.

\subsection{The model}
\label{app:discrete-model}

\begin{takeaway}
In a discrete model the noise is a sequence of tokens. For a given length there are only finitely many of them.
\end{takeaway}

\begin{adefinition}[Discrete diffusion language model]
\label{def:discrete}
Let $\mathcal V$ be a finite vocabulary, and let $\mathcal S$ be the finite set of symbols that a generated position can hold:
\begin{itemize}[leftmargin=*,nosep]
\item in \emph{masked} diffusion, $\mathcal S=\mathcal V\cup\{\texttt{[MASK]}\}$;
\item in \emph{uniform} diffusion, $\mathcal S=\mathcal V$, and the noise replaces a token with a random one.
\end{itemize}
A \emph{discrete diffusion language model} generates $J$ tokens with several calls to a denoiser. The input of a call is the sequence $(p,z)$. The prompt $p\in\mathcal V^P$ is the same at every call. The \emph{canvas} $z\in\mathcal S^J$ is the noise: at the first call it contains only masks or random tokens, and later it contains partly generated text. A trainable matrix $E$ gives one row $E(c)\in\R^d$ to every symbol $c$, and the denoiser processes
\[
X_0(p,z)=\begin{bmatrix}E(p_1)\\[-2pt]\vdots\\[-2pt]E(p_P)\\ E(z_1)\\[-2pt]\vdots\\[-2pt]E(z_J)\end{bmatrix}
\begin{array}{l}\left.\rule{0pt}{22pt}\right\}\ \text{prompt rows}\\[6pt]\left.\rule{0pt}{22pt}\right\}\ \text{generated rows.}\end{array}
\]
We write $H^\ell_{\mathrm{pr}}(p,z)$ and $H^\ell_{\mathrm{gen}}(p,z)$ for the prompt rows and the generated rows after $\ell$ blocks.
\end{adefinition}

D3PM \citep{austin2021structured} studies both kinds of noise. For prompts of $P$ tokens there are $|\mathcal V|^P\,|\mathcal S|^J$ inputs: a very large number, but finite.

\Cref{tab:discrete} shows how the prompt enters the models that we checked. There are three designs. In the first, all the rows attend to each other, so the prompt rows read the noise. In the second, the prompt is under a causal or block-causal mask and is cached: the generated rows read it, but it does not read them. In the third, the prompt stays in a separate encoder and is read by cross-attention. In all three the generated rows read the whole prompt.

\begin{table}[H]
\centering
\small
\caption{How the prompt enters discrete diffusion language models. In all of them the generated rows read the whole prompt. MDLM \citep{sahoo2024simple} is released without a prompt. \emph{Cached} means that the prompt is processed before the canvas. $^\dagger$The last prompt tokens share a block with the canvas when they do not fill one, and then they read it.}
\label{tab:discrete}
\setlength{\tabcolsep}{5pt}
\begin{tabular}{@{}llll@{}}
\toprule
Model & Noise & How the prompt enters & Prompt reads noise \\
\midrule
LLaDA \citep{nie2025llada} & masks & full attention & yes \\
Dream \citep{ye2025dream} & masks & full attention & yes \\
DiffusionBERT \citep{he2022diffusionbert} & masks & full attention & yes \\
SEDD \citep{lou2024discrete} & masks or random & full attention & yes \\
\midrule
BD3-LM \citep{arriola2025block} & masks & block-causal, cached & no$^\dagger$ \\
SDAR \citep{cheng2025sdar} & masks & block-causal, cached & no$^\dagger$ \\
DiffusionGemma \citep{diffusiongemma2026} & random & causal, cached & no \\
\midrule
RDM \citep{zheng2023rdm} & masks or random & cross-attention & no \\
Diffusion-NAT \citep{zhou2023diffusionnat} & masks & cross-attention & no \\
\bottomrule
\end{tabular}
\end{table}

\begin{aassumption}[Discrete model]
\label{ass:discrete}
\leavevmode
\begin{enumerate}[label=(\roman*),leftmargin=*,nosep]
\item The blocks are pre-norm or post-norm. A step of a block, attention or feed-forward, is
\[
X\mapsto X+g\odot f\big(\mathrm{Norm}(X)\big)\quad\text{(pre-norm)}\qquad\text{or}\qquad X\mapsto\mathrm{Norm}\big(X+g\odot f(X)\big)\quad\text{(post-norm)}.
\]
The functions $f$ and $\mathrm{Norm}$, the gates $g$ and the modulations are as in items 1 and 2 of \Cref{ass:model}, except that a mask may restrict which rows each row attends to. The mask depends only on the positions, as in causal and block-causal models. Queries and keys may be normalized with RMSNorm, as in SDAR.
\item In the first block, every prompt row is read by at least one generated row. We use this only for the generated rows, in part (b) of \Cref{thm:discrete}.
\item Attention knows the positions. Either it uses rotary embeddings, with one angle $\psi$ per position such that $\psi/2\pi$ is irrational, or a trainable position vector is added to every row of $X_0$. The usual rotary embeddings have $\psi=1$ for their first pair of coordinates.
\item The width is $d\ge5$, and every head has width at least two.
\end{enumerate}
\end{aassumption}

\subsection{The noise does not hide the prompt}
\label{app:discrete-proof}

\begin{takeaway}
Two given inputs collide only for a null set of weights. Here the inputs are finitely many, so there are finitely many null sets to avoid. With Gaussian noise there is one null set for every value of the noise, which is why Theorem~\ref{thm:main} needs a different proof.
\end{takeaway}

\begin{atheorem}[Injectivity with discrete noise]
\label{thm:discrete}
Let \Cref{ass:discrete} hold. Draw the embedding matrix $E$ and the final matrix of every branch from a law with a density. Every other weight is either drawn as well or fixed at its usual initial value, for instance zero for the biases and one for the normalization gains. Then, with probability one over this initialization, the following holds at every call.
\begin{enumerate}[label=(\alph*),leftmargin=*,nosep]
\item The prompt rows determine the prompt. At every layer $\ell\ge0$,
\[
H^\ell_{\mathrm{pr}}(p,z)\neq H^\ell_{\mathrm{pr}}(q,z')\qquad\text{for all prompts }p\neq q\text{ and all canvases }z,z'.
\]
\item The generated rows determine the prompt and the canvas. Suppose that the matrices $W_Q,W_K,W_V$ of the first block are drawn too, and so are the position vectors, if the model has them, and that the gate of its attention, if there is one, is not fixed at zero. Then, at every layer $\ell\ge1$,
\[
H^\ell_{\mathrm{gen}}(p,z)\neq H^\ell_{\mathrm{gen}}(q,z')\qquad\text{for all }(p,z)\neq(q,z').
\]
\end{enumerate}
\end{atheorem}

There are two differences from Theorem~\ref{thm:main}. The theorem holds for every canvas and not only for almost every one, and it holds for post-norm blocks too.

\begin{proof}
\textbf{Step 1: a witness is enough.} Fix a call, a layer and two different inputs. Let $w$ collect the weights that are drawn, and let $D(w)$ be the difference between the two states, restricted to the prompt rows in (a) and to the generated rows in (b). The two inputs are fixed sequences, so only $w$ varies. The rows of $X_0$ are rows of $E$, so $D$ is real-analytic by the proof of \Cref{prop:analytic}. By \Cref{thm:zeroset}, if one entry of $D$ is non-zero at one $w$, the witness, then it is non-zero for almost every $w$. There are finitely many pairs of inputs, layers and calls, so for almost every $w$ this holds for all of them at once. Since $w$ has a density, it holds with probability one. It remains to find a witness for every pair.

In all the witnesses the biases are zero, the normalization gains are one and the modulation, if there is one, is the identity. All vectors are rows, as in $X_0$. We use the following notation.
\begin{itemize}[leftmargin=*,itemsep=2pt,topsep=2pt]
\item $\pi_k\in\R^d$ is the position vector added to row $k$ of $X_0$. With rotary embeddings, $\pi_k=0$.
\item $W_O$ is the final matrix of a branch. In attention every head has its own $W_O\in\R^{d_h\times d}$, where $d_h$ is the width of the head.
\item $u_1,\dots,u_4\in\R^d$ are orthonormal, and orthogonal to $\mathbf 1$ if the model uses LayerNorm. They exist because $d\ge5$. On a row $x$ in their span, both normalizations change the length but not the direction:
\begin{equation}
\label{eq:norm-span}
\mathrm{Norm}(x)=\frac{x}{\sqrt{\|x\|^2/d+\varepsilon}} .
\end{equation}
\end{itemize}

\textbf{Step 2: witness for (a).} Since $p\neq q$, there is a position $i$ with $p_i\neq q_i$. Take
\[
E(p_i)=u_1-\pi_i,\qquad E(q_i)=u_2-\pi_i,\qquad W_O=0\ \text{ in every branch.}
\]
The branches add nothing, and row $i$ of $X_0$ is $u_1$ for the first input and $u_2$ for the second. After $\ell$ blocks these two rows are $\kappa_\ell u_1$ and $\kappa_\ell u_2$, with the same number $\kappa_\ell>0$:
\begin{itemize}[leftmargin=*,itemsep=2pt,topsep=2pt]
\item if the blocks are pre-norm, the state is $X_0$ at every layer, so $\kappa_\ell=1$;
\item if the blocks are post-norm, each step only normalizes, and by \eqref{eq:norm-span} it replaces $\kappa$ with $\kappa/\sqrt{\kappa^2/d+\varepsilon}$, starting from $\kappa_0=1$.
\end{itemize}
So the two states differ by $\kappa_\ell(u_1-u_2)\neq0$ on row $i$.

\textbf{Step 3: witness for (b), different canvases.} Let $z\neq z'$. There is a position $j$ with $z_j\neq z'_j$. Step 2 works for this generated row, which is row $P+j$ of $X_0$, with
\[
E(z_j)=u_1-\pi_{P+j},\qquad E(z'_j)=u_2-\pi_{P+j},\qquad W_O=0\ \text{ in every branch.}
\]

\textbf{Step 4: witness for (b), same canvas.} Let $z=z'$ and $p\neq q$. Choose $i$ with $p_i\neq q_i$, and let $a=p_i$. From here on we number the rows of $X_0$ from $1$ to $P+J$, and we choose a generated row $j>P$ that reads row $i$. The generated rows of $X_0$ are now equal, so the difference has to come from attention. We build one head that asks a single question: is $a$ the token at position $i$?
\begin{enumerate}[leftmargin=*,itemsep=3pt,topsep=4pt]
\item \emph{The rows of $X_0$.} Take
\[
E(a)=u_1,\qquad E(c)=u_2\ \text{ for every }c\neq a,
\]
and, if the model has position vectors, $\pi_i=u_3$ and $\pi_k=u_4$ for every $k\neq i$. All the rows of $X_0$ have the same squared length $\rho^2$, which is $1$ with rotary embeddings and $2$ with position vectors. So the head reads $\kappa X_0$, with
\[
\kappa=\frac{1}{\sqrt{\rho^2/d+\varepsilon}}\ \text{ (pre-norm)}\qquad\text{or}\qquad\kappa=1\ \text{ (post-norm)}.
\]
\item \emph{The head.} Set $W_O=0$ in every branch and in every head, except for one head of the first attention. Let $e_1,e_2\in\R^{d_h}$ be the first two rows of the identity matrix. With rotary embeddings, they are the pair of coordinates that rotates by $\psi$. Let $g\in\R^d$ be the gate, with non-zero entries, and $g=\mathbf 1$ if there is none. We write $\oslash$ for the division entry by entry. For a number $A>0$, take
\begin{center}
\renewcommand{\arraystretch}{1.35}
\begin{tabular}{@{}lll@{}}
\toprule
 & Rotary embeddings & Position vectors \\
\midrule
$W_V$ & $\kappa^{-1}\,u_1^\top e_1$ & $\kappa^{-1}\,u_1^\top e_1$ \\
$W_K$ & $\kappa^{-1}\,(u_1+u_2)^\top e_1$ & $\kappa^{-1}\,u_3^\top e_1$ \\
$W_Q$ & $A\,\kappa^{-1}\,(u_1+u_2)^\top(\cos\varphi\,e_1+\sin\varphi\,e_2)$, \ $\varphi=(i-j)\psi$ & $A\,\kappa^{-1}\,(u_3+u_4)^\top e_1$ \\
$W_O$ & $e_1^\top(u_3\oslash g)$ & $e_1^\top(u_3\oslash g)$ \\
\bottomrule
\end{tabular}
\end{center}
\item \emph{What the head computes.} The value of row $k$ is $e_1$ if its token is $a$, and $0$ otherwise. The score that row $j$ gives to row $k$ looks only at the position:
\[
s_k=\lambda c_k,\qquad c_i=1,\qquad c_k<1\ \text{ for } k\neq i .
\]
Step 5 computes $c_k$ and shows that $\lambda$ can take every value in some interval $(0,\bar\lambda)$. The matrix $W_O$ and the gate send $e_1$ to $u_3$. Let $x_k$ be the token of row $k$ for the input $(p,z)$. Then attention adds $m_pu_3$ to row $j$, with
\[
m_p=\frac{\sum_{k:\,x_k=a}e^{\lambda c_k}}{\sum_{k}e^{\lambda c_k}},
\]
where $k$ runs over the rows that row $j$ reads. For the input $(q,z)$ it adds $m_qu_3$, with the same formula.
\item \emph{The two outputs are different.} The canvas gives the same contribution to $m_p$ and to $m_q$, so only the prompt rows are left:
\[
m_p-m_q=\mu(\lambda)=\frac{\sum_{k\le P}\sigma_k\,e^{\lambda c_k}}{\sum_{k}e^{\lambda c_k}},\qquad
\sigma_k=\begin{cases}\phantom{-}1&\text{if }p_k=a\neq q_k,\\-1&\text{if }p_k\neq a=q_k,\\\phantom{-}0&\text{otherwise,}\end{cases}
\]
and $\sigma_i=1$. The numerator is a real-analytic function of $\lambda\in\R$. It is not zero everywhere, because for large $\lambda$ the term $e^{\lambda}$ of $k=i$ is larger than the sum of all the others. So its zeros are isolated, and we can choose $\lambda$ in $(0,\bar\lambda)$ with $\mu(\lambda)\neq0$.
\item \emph{The difference stays.} Let $r=E(z_{j-P})+\pi_j$ be row $j$ of $X_0$, equal for the two inputs. It is a combination of $u_1,u_2,u_4$, so it is orthogonal to $u_3$. After the head, the rows $j$ of the two inputs are
\[
r+m_pu_3\qquad\text{and}\qquad r+m_qu_3,\qquad\text{with }m_p\neq m_q,
\]
and no later branch adds anything.
\begin{itemize}[leftmargin=*,nosep]
\item If the blocks are pre-norm, these are the rows $j$ of the state at every layer $\ell\ge1$. They differ by $\mu(\lambda)\,u_3\neq0$.
\item If the blocks are post-norm, the rows of the state are $\beta_p(r+m_pu_3)$ and $\beta_q(r+m_qu_3)$, with $\beta_p,\beta_q>0$. If they were equal, the part along $r$ would give $\beta_p=\beta_q$, and then the part along $u_3$ would give $m_p=m_q$, which is false.
\end{itemize}
\end{enumerate}

\textbf{Step 5: the scores of Step 4.} We write queries and keys in the coordinates $e_1,e_2$. The other coordinates are zero.
\begin{itemize}[leftmargin=*,itemsep=3pt,topsep=4pt]
\item \emph{Rotary embeddings.} Every row has the key $(1,0)$ and the query $A(\cos\varphi,\sin\varphi)$. The rotation adds the angle $k\psi$ to the key of row $k$ and $j\psi$ to the query of row $j$. Their product is
\[
A\big(\cos(j\psi+\varphi)\cos(k\psi)+\sin(j\psi+\varphi)\sin(k\psi)\big)=A\cos\big((j-k)\psi+\varphi\big)=A\cos\big((i-k)\psi\big),
\]
so $c_k=\cos\big((i-k)\psi\big)$. We have $c_i=1$, and $c_k<1$ for $k\neq i$, because $\psi/2\pi$ is irrational and $(i-k)\psi$ is not a multiple of $2\pi$.
\item \emph{Position vectors.} Every row has the query $(A,0)$. The key is $(1,0)$ for row $i$ and $(0,0)$ for the others. So $c_i=1$ and $c_k=0$ for $k\neq i$.
\end{itemize}
In both cases the scores are $\lambda c_k$, with
\[
\lambda=\frac{A}{\sqrt{d_h}}\qquad\text{or}\qquad
\lambda=\frac{A}{\sqrt{d_h}\,\sqrt{A^2/d_h+\varepsilon}\,\sqrt{1/d_h+\varepsilon}},
\]
where the second formula is for models that normalize queries and keys with RMSNorm. Both are continuous in $A$ and go to $0$ with it, so $\lambda$ takes every value in an interval $(0,\bar\lambda)$.
\end{proof}

\paragraph{What each hypothesis does.}
\begin{itemize}[leftmargin=*,itemsep=2pt,topsep=2pt]
\item A clean prompt does not prove (a) by itself. Under full attention the prompt rows read the canvas from the first block on and change with it, and for some weights two prompts do collide. The proof needs that these weights form a null set, and that the pairs of inputs are finitely many.
\item The mask does not matter for (a), because its witness does not use attention. If the prompt rows do not read the canvas, as in the second and third groups of \Cref{tab:discrete}, they do not depend on the noise at all, and (a) says that a model without noise is injective. In these models only (b) is about noise.
\item The reading condition matters for (b). If a prompt row is read by no other row, its token leaves no trace in the generated rows, and (b) is false. If the condition holds for the first time in a later block $\ell_0$, for instance with local attention, the same proof gives (b) for every $\ell\ge\ell_0$.
\item Part (b) is false at layer $0$: before the first block the generated rows contain only the canvas.
\item Part (b) is false without positions. If attention over all rows does not know the positions, two prompts with the same tokens in a different order give the same generated rows, for all weights.
\end{itemize}

\paragraph{Why pre-norm is not needed here.}
In Theorem~\ref{thm:main} pre-norm has one job: it stops the matching noises from running off to infinity (\Cref{lem:bounded}). Discrete noise takes finitely many values, so nothing can run off, and the proof only needs a witness. Older models such as DiffusionBERT, which are post-norm, are therefore covered too.

\paragraph{Cross-attention.}
The proof also covers models in which the prompt is in a separate encoder with trainable position vectors, as in Diffusion-NAT. The head of Step 4 is then a head of the first cross-attention.

\subsection{Sampling and training}
\label{app:discrete-training}

Sampling needs no separate result. \Cref{thm:discrete} holds for every canvas, so it holds for those that a sampler produces, whatever the schedule and the rule that chooses which tokens to reveal. The analogue of Corollary~\ref{cor:training} is also immediate.

\begin{takeaway}
Training does not create collisions, except for a null set of learning rates. The argument is that of \Cref{app:optimizers}, but without the frozen network.
\end{takeaway}

\begin{aproposition}[Training with discrete noise]
\label{prop:discrete-training}
Draw the initial weights as in \Cref{thm:discrete}, and train them as in \Cref{app:optimizers}, with SGD or, under \Cref{ass:firstgrad}, with Adam or AdamW. Then, for every shape $\omega$ and almost every base learning rate $\eta>0$, with probability one over the initialization, the trained weights $\theta_{\mathrm{end}}$ satisfy (a). They also satisfy (b), if the initial weights are as (b) requires.
\end{aproposition}
\begin{proof}
Fix a call, a layer and two different inputs, and let $D$ be the difference between the two states, as in the proof of \Cref{thm:discrete}.
\begin{enumerate}[leftmargin=*,itemsep=3pt,topsep=4pt]
\item The trained weights are real-analytic functions of $\eta$ (Step 1 of the proof of \Cref{prop:training}), so $D(\theta_{\mathrm{end}}(\eta))$ is real-analytic in $\eta$.
\item At $\eta=0$ the trained weights are the initial ones, and there $D\neq0$ for almost every $w$, by \Cref{thm:discrete}. So $\eta=0$ is the witness.
\item The zeros of a non-zero analytic function of one variable are isolated, so $D(\theta_{\mathrm{end}}(\eta))\neq0$ for all $\eta$ except countably many. There are finitely many pairs of inputs, layers and calls, so the excluded values are countably many in total.
\item The learning rate is chosen before the initialization. Step 4 of the proof of \Cref{prop:training} exchanges the order of $w$ and $\eta$. \qedhere
\end{enumerate}
\end{proof}

For Adam and AdamW, \Cref{ass:firstgrad} asks that every weight can receive a gradient at the first step. If the output matrix is not tied to $E$, this requires that every token of the vocabulary appears in the first batch.

\end{document}